\pdfoutput=1
\documentclass[letterpaper]{article} %
\usepackage{aaai2027} %
\usepackage[hyphens]{url} %
\usepackage{graphicx} %
\usepackage{natbib} %
\usepackage{caption} %
\usepackage{amsmath,amsfonts}
\usepackage{algorithm}
\usepackage{algorithmic}
\usepackage{array}
\usepackage{booktabs}
\usepackage{multirow}
\usepackage{makecell}
\usepackage{pifont}
\usepackage{subfig}
\usepackage{textcomp}
\usepackage{xcolor}
\usepackage{supertabular}
\usepackage{needspace}
\usepackage{listings}

\newlength{\dcw}%

\graphicspath{{Figures/}}
\newcommand{\tool}[1]{\texttt{#1}}
\newcommand{\cmark}{\ding{51}}
\newcommand{\xmark}{\ding{55}}
\newcommand{\pmark}{\ensuremath{\circ}}

\newif\ifmarkrev
\markrevfalse
\ifmarkrev
  \newcommand{\rev}[1]{\textcolor{red}{#1}}
  \newenvironment{revpar}{\color{red}}{}
\else
  \newcommand{\rev}[1]{#1}
  \newenvironment{revpar}{}{}
\fi

\nocopyright %

\title{TWMI-Bench: Benchmarking Active Visual Agents across Multiple Images}
\author{
    \rev{Xiaoyu Liu\textsuperscript{\rm 1,\rm 2,\rm 3},
    Yongdong Luo\textsuperscript{\rm 3,\rm 4},
    Yuhao Chen\textsuperscript{\rm 3},
    YiFan Zhang\textsuperscript{\rm 5},
    Minghua Wu\textsuperscript{\rm 4},}\\
    \rev{Xiawu Zheng\textsuperscript{\rm 4},
    Yibo Hu\textsuperscript{\rm 3},
    Meiguang Jin\textsuperscript{\rm 3},
    Chaoyou Fu\textsuperscript{\rm 1,\rm 2}}%
    \ifx\footnote\relax\else\setcounter{footnote}{1}\fi\corresponding
}
\affiliations{
    \rev{\textsuperscript{\rm 1}State Key Laboratory for Novel Software Technology, Nanjing University, Nanjing 210023, China}\\
    \rev{\textsuperscript{\rm 2}School of Intelligence Science and Technology, Nanjing University, Suzhou 215163, China}\\
    \rev{\textsuperscript{\rm 3}Taobao \& Tmall Group of Alibaba}\\
    \rev{\textsuperscript{\rm 4}Xiamen University}\\
    \rev{\textsuperscript{\rm 5}Institute of Automation, Chinese Academy of Sciences}\\
    \rev{xiaoyu.liu@smail.nju.edu.cn, cyfu@nju.edu.cn}
}

\begin{document}

\maketitle

\begin{abstract}
Multimodal large language models are evolving from passive visual perceivers into active visual agents that transform images with tools or code, a paradigm known as Think-with-Images (TWI). However, existing evaluations largely center on a single focal image, use small fixed tool inventories, and provide rigid process supervision, leaving coordinated visual operations across images largely untested. We introduce \textsc{TWMI-Bench}, a benchmark for Think-with-Multiple-Images (TWMI). It contains 1{,}349 human-verified tasks across eight capability categories, stratified by three difficulty levels and strong versus weak inter-image dependencies. We evaluate ten representative MLLMs under four protocols: Direct, Tool, Tool Search, and Code. The tool-based protocols expose 61 single- and multi-image visual tools. Beyond final-answer accuracy, our flexible process-level evaluation measures trajectory intent, step correctness, and tool-use efficiency while accommodating equivalent operations and valid execution orders. Results reveal a substantial capability gap: the strongest model reaches only 62.86\% accuracy, while specialized TWI models remain below 29\%. Tool access is not uniformly beneficial, improving GPT-5.4 Thinking by 11.16 percentage points but reducing Thyme by 4.92 points. Moreover, most models severely underuse multi-image tools relative to expert trajectories, and higher-quality trajectories consistently align with better final-answer accuracy. Together, these findings show that effective TWMI depends not on tool access alone, but on an agent's ability to select and coordinate appropriate visual operations across images. \rev{Code is available at \url{https://github.com/lxysl/TWMI-Bench}.}
\end{abstract}

\section{Introduction}

Recent advances in multimodal large language models (MLLMs) have extended visual question answering from basic perception to knowledge-intensive, expert-level reasoning~\cite{fu2023mme,yue2024mmmu,guo2026phaselora}. Yet their visual interface remains largely passive: high-resolution inputs are compressed into finite visual-token budgets and observed only once, so small text, distant objects, and subtle pixel-level differences can be lost~\cite{wu2024vstar}. \emph{Think-with-Images} (TWI) offers an active alternative by treating images as an operable reasoning workspace~(\citealp{gupta2023visprog,suris2023vipergpt,yang2023mmreact,hu2024visualsketchpad,zheng2025deepeyes,su2025openthinkimg,su2025twisurvey,hou2025codev}; \rev{\citealp{gao2024clova}}). Instead of accepting the initial view as final, a model uses tools or code to transform and re-examine visual evidence throughout reasoning. This shift turns MLLMs from passive perceivers into active visual agents and raises a broader question: can they coordinate such operations when the evidence needed for an answer is distributed across multiple images?

\begin{figure*}[!t]
\centering
\includegraphics[width=\textwidth]{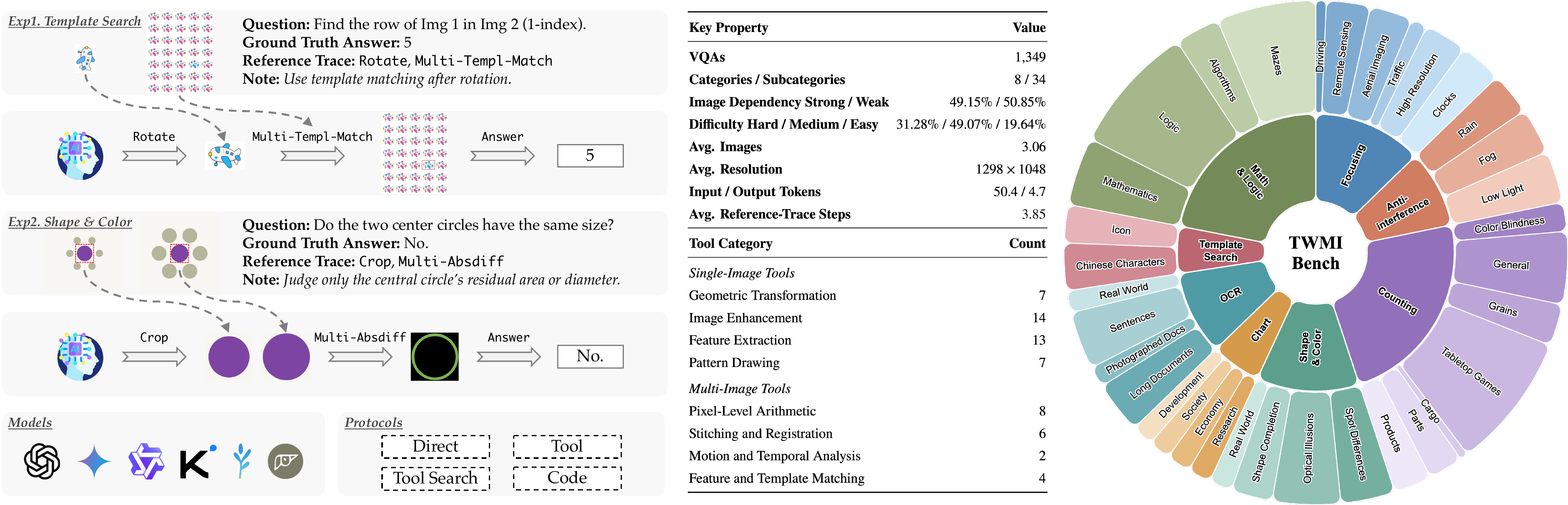}
\caption{Overview of \textsc{TWMI-Bench}. The left panel shows examples with strong inter-image dependencies, for which the model must invoke multi-image tools to answer accurately. The middle and right panels summarize benchmark and tool statistics.}
\label{fig:teaser}
\end{figure*}

Existing benchmarks, however, leave three aspects of this setting untested (Table~\ref{tab:benchmark_comparison}).
\textbf{(i)} Most TWI evaluations center on manipulating a single focal image~\cite{wu2024vstar,li2025tirbench,guo2025visualtoolbench,zhu2026vtcbench,wei2026agenticmme}. Multi-image benchmarks such as \rev{BLINK, MileBench,} MuirBench\rev{,} and MMIU assess passive cross-image understanding~(\rev{\citealp{fu2024blink,song2024milebench}}; \citealp{wang2024muirbench,meng2024mmiu}), while agentic benchmarks that admit multiple images, such as \rev{GTA,} Agent-X\rev{,} and AgentVista~(\rev{\citealp{wang2024gta}}; \citealp{ashraf2025agentx,su2026agentvista}), treat them as loosely related context, rather than controlling operational dependencies between images. As a result, the ability to let evidence recovered from one image determine how another is processed remains untested. We term this setting \emph{Think-with-Multiple-Images} (TWMI); Figure~\ref{fig:teaser} shows examples that require coordinated operations across images.
\textbf{(ii)} Existing benchmarks either subsume image manipulation under general-purpose code or expose small, fixed tool inventories, leaving the ability to retrieve an appropriate operation from a large library largely unevaluated, despite tool retrieval being a known bottleneck~\cite{shi2025toolret,huang2025vista}.
\textbf{(iii)} Process-level evaluation is typically anchored to a single reference trajectory or checklist~\cite{ashraf2025agentx,wei2026agenticmme,zhu2026vtcbench,li2025mmbrowsecomp,zhang2026adaptmmbench}. Such supervision cannot fully accommodate equivalent tools or valid variations in image and operation order, and may therefore penalize different but equally valid solutions.
Together, these gaps call for evaluating inter-image dependencies, large-scale tool selection, and multiple valid~trajectories.

\begin{table*}[t]
\centering
\scriptsize
\setlength{\tabcolsep}{0.8pt}
\begin{tabular}{@{}>{\raggedright\arraybackslash}p{0.22\textwidth}>{\centering\arraybackslash}p{0.045\textwidth}>{\centering\arraybackslash}p{0.04\textwidth}>{\centering\arraybackslash}p{0.21\textwidth}*{6}{>{\centering\arraybackslash}p{0.073\textwidth}}@{}}
\toprule
\textbf{Benchmark} &
\makecell{\textbf{\#}\\\textbf{VQAs}} &
\makecell{\textbf{\#}\\\textbf{Tools}} &
\mbox{\textbf{Supported Protocols}} &
\makecell{\textbf{Multi-image}\\\textbf{VQA}} &
\makecell{\textbf{Inter-Image}\\\textbf{Dependency}} &
\makecell{\textbf{Tool-set}\\\textbf{Scaling}} &
\makecell{\textbf{Multi-}\\\textbf{protocol}} &
\makecell{\textbf{Process}\\\textbf{Eval.}} &
\makecell{\textbf{Flexible}\\\textbf{Traj.}} \\
\midrule
V*~\cite{wu2024vstar}                   & 191            & -           & \mbox{Direct} & \xmark & \xmark & \xmark & \xmark & \pmark & \xmark \\
HR-Bench~\cite{wang2024hrbench}         & 200            & -           & \mbox{Direct} & \xmark & \xmark & \xmark & \xmark & \xmark & \xmark \\
Agent-X~\cite{ashraf2025agentx}         & 828            & 14          & \mbox{Tool} & \cmark & \pmark & \pmark & \xmark & \cmark & \xmark \\
VisualToolBench~\cite{guo2025visualtoolbench} & 1,204      & 6           & \mbox{Tool} & \xmark & \xmark & \xmark & \pmark & \pmark & \xmark \\
TIR-Bench~\cite{li2025tirbench}         & 1,215          & -           & \mbox{Direct / Code} & \pmark & \xmark & \xmark & \xmark & \xmark & \xmark \\
AgentVista~\cite{su2026agentvista}      & 209            & 4           & \mbox{Tool} & \cmark & \pmark & \xmark & \xmark & \xmark & \xmark \\
VTC-Bench~\cite{zhu2026vtcbench}        & 680            & 32          & \mbox{Direct / Tool / Code} & \xmark & \xmark & \cmark & \pmark & \cmark & \xmark \\
Agentic-MME~\cite{wei2026agenticmme}    & 418            & 17          & \mbox{Direct / Tool / Code} & \pmark & \xmark & \pmark & \pmark & \cmark & \pmark \\
\textbf{TWMI-Bench (Ours)} & \textbf{1,349} & \textbf{61} & \mbox{\textbf{Direct / Tool / Tool Search / Code}} & \cmark & \cmark & \cmark & \cmark & \cmark & \cmark \\
\bottomrule
\end{tabular}
\caption{Comparison with representative multimodal-agent and TWI benchmarks. \cmark: supported; \pmark: partially supported; \xmark: not supported or not a central evaluation dimension.}
\label{tab:benchmark_comparison}
\end{table*}

To meet these requirements, we introduce \textsc{TWMI-Bench} (Figure~\ref{fig:teaser}), a benchmark of 1{,}349 human-verified multi-image tasks spanning eight capability categories and three difficulty levels. Each task is further labeled with either a strong inter-image dependency, requiring joint or ordered operations across images, or a weak dependency, permitting independent processing before aggregation.
Its hybrid construction pipeline combines curated collection, controlled reversible perturbations that necessitate visual processing, and rule-based generation with exact labels. We evaluate ten MLLMs under Direct, Tool, Tool Search, and Code protocols, with 61 single- and multi-image visual tools available to the tool-based~\mbox{protocols}. Each task also includes an expert reference trajectory and flexible annotations describing alternative valid solutions. Alongside final-answer accuracy, an MLLM judge measures trajectory intent, step correctness, and efficiency through the Intent Score (IS), Step Correctness Score (SCS), and Step Efficiency Score (SES).

Our evaluation reveals a substantial capability gap. The strongest system reaches only 62.86\% accuracy, while the TWI specialists Thyme and DeepEyesV2~\cite{zhang2025thyme,hong2025deepeyesv2} remain below 29\%. Tool access helps only when a model can orchestrate it effectively: it benefits the strongest model but harms Thyme, and most models make fewer than 100 multi-image tool calls compared with \rev{888} in expert trajectories. Moreover, trajectory quality is strongly correlated with final-answer accuracy. Selecting and coordinating the right operations, rather than merely exposing more tools, is therefore central to effective~TWMI.

Our contributions are summarized as follows:
\begin{itemize}
    \item To the best of our knowledge, we introduce the first benchmark dedicated to TWMI, comprising 1{,}349 human-verified tasks with controlled inter-image dependencies and fine-grained diagnostic axes.
    \item We develop a four-protocol evaluation framework over 61 visual tools, together with flexible trajectory metrics that recognize alternative valid solutions and are validated against human judgments and task success.
    \item Our systematic evaluation shows that tool access alone is insufficient: current models severely underuse multi-image operations and benefit most from coherent visual-processing trajectories.
\end{itemize}

 \section{Benchmark Construction}

\textsc{TWMI-Bench} is built through a hybrid pipeline designed to ensure genuine inter-image dependencies, broad capability coverage, and reliable labels. It combines (i)~\textbf{curated collection} from existing datasets and the open web, (ii)~\textbf{controlled perturbation} using reversible visual transforms that necessitate image processing, and (iii)~\textbf{rule-based procedural generation} that produces images together with exact ground-truth labels.

\subsection{Data Collection}
\label{sec:data_collection}

Our image sources fall into two complementary categories.
The first is \textbf{curated sourcing} from open-source datasets and the Internet, targeting imagery that naturally demands multi-image visual tool use: high-resolution or degraded real-world scenes and structured content such as charts, mathematical diagrams, and dense counting images.
All collected images undergo a quality filtering stage in which annotators assess visual clarity, suitability for multi-image task formulation, and absence of problematic content.
For existing multi-image sources, we use them directly or re-partition them into separate inputs; for certain single-image sources, we apply targeted transformations such as splitting a composite image into its constituent panels, adjusting brightness or contrast, and applying geometric transforms to make visual processing necessary.
The second is \textbf{programmatic generation} for task categories whose structured nature lends itself to automated construction.
We employ rule-based algorithms to generate images and labels simultaneously: including mazes, spot-the-difference, and template search tasks.
This strategy contributes approximately 30\% of the instances, providing exact labels while enabling fine-grained difficulty control through parameters such as maze size and noise intensity.

\subsection{Annotation Process}
\label{sec:annotation}

To achieve both high annotation quality and sufficient scale, we adopt a tripartite annotation strategy matched to the structural characteristics of each task type.
For source images that come with existing structured labels (e.g., bounding boxes and counts), we employ LLMs to compose cross-image questions from the labels; after which annotators verify and refine the resulting VQAs.
For unlabeled sources or cases requiring harder or newly constructed questions to mitigate data contamination, expert annotators construct VQA pairs from scratch.
For programmatically generated data, VQA pairs are constructed directly from the rule-based templates, converting structured answers into natural-language questions.
Three graduate-level researchers and three dedicated annotators perform construction and verification, with the researchers handling complex high-dependency cases and reviewing model-assisted annotations. Every instance is independently checked by a second annotator for answer correctness, question unambiguity, and genuine inter-image dependency; disagreements are resolved by majority consensus among the researchers.

\subsection{Task Taxonomy}
\label{sec:taxonomy}

We organize \textsc{TWMI-Bench} along three complementary dimensions to enable fine-grained diagnostic analysis. The first dimension is \textbf{capability category}, comprising 34 subcategories grouped into eight top-level categories: \emph{Focusing}, \emph{Anti-Interference}, \emph{Counting}, \emph{Shape \& Color}, \emph{Chart}, \emph{OCR}, \emph{Template Search}, and \emph{Math \& Logic}. Each targets a distinct visual reasoning capability that benefits from or requires active visual operations in multi-image settings; detailed definitions and data sources are provided in Supplementary Section B. The second dimension is \textbf{inter-image dependency type}, which characterizes how visual evidence and operations must be coordinated across the input images. Strong-dependency tasks require joint multi-image operations, such as pixel-level subtraction, stitching, or template matching, or require images to be processed in a task-dependent order. Weak-dependency tasks allow each image to be processed independently before the extracted evidence is aggregated through reasoning. This distinction directly probes whether models can coordinate cross-image operations. The third dimension is \textbf{difficulty level}. Experts assign each instance an Easy, Medium, or Hard label through a composite assessment of the number and complexity of required visual operations, the subtlety of the evidence, the complexity of cross-image reasoning, and the resolution and degradation of the inputs. All difficulty labels are cross-validated during annotation.

\subsection{Dataset Statistics}

As summarized in Figure~\ref{fig:teaser}, \textsc{TWMI-Bench} spans eight capability categories and 34 subcategories, with a near-even strong/weak dependency split; Medium and Hard tasks account for \rev{80.36\%} of the benchmark.
The tasks draw on 4{,}123 images, with 2--12 images per instance and resolutions up to $8775 \times 7680$.
Reference trajectories span 1--15 steps; \rev{70.1\%} contain two to five steps, with a long tail of eight or more, indicating non-trivial multi-step visual processing.
\section{Experiments}

\subsection{Experimental Setup}

\noindent\textbf{Evaluated Models.}
We evaluate ten representative MLLMs: \rev{six} proprietary general-purpose models (GPT-5.4 Thinking, GPT-5.4, o4-mini, Gemini 3.1 Pro, \rev{Gemini 3.1 Flash-Lite, and Qwen3.6-Plus}), \rev{two} open-weight general-purpose models (Qwen3.5-397B-A17B and Kimi K2.5), and two open-source TWI specialists (Thyme and DeepEyesV2). Together, they cover diverse levels of reasoning ability, openness, and specialization for visual tool use.

\noindent\textbf{Evaluation Protocols.}
Each model is evaluated under four protocols. \textbf{Direct} answers from the original images without tools; \textbf{Tool} requires calls from the full visual-tool library; \textbf{Tool Search} initially exposes ten common tools and a search function for retrieving and invoking tools from the remaining library; and \textbf{Code} generates and executes image-processing programs before answering. The tool inventory is summarized in Figure~\ref{fig:teaser} and detailed in Supplementary Section F. Tool-capable models receive equivalent tool descriptions via tool-use schema or system prompts, while code is executed in a sandbox with standardized image input and output.

\begin{table*}[!t]
\centering
\setlength{\tabcolsep}{1.5pt}
\small
\setlength{\extrarowheight}{-1pt}
\hyphenpenalty=10000\relax
\exhyphenpenalty=50\relax
\begin{tabular}{@{}>{\raggedright\arraybackslash}p{\dimexpr0.15\textwidth+1pt\relax}>{\raggedright\arraybackslash}p{\dimexpr0.09\textwidth+1pt\relax}*{9}{>{\centering\arraybackslash}m{\dimexpr0.075\textwidth+1pt\relax}}@{}}
\toprule
\raisebox{-3.35pt}[0pt][0pt]{\textbf{Model}} & \raisebox{-3.35pt}[0pt][0pt]{\textbf{Protocol}} & \raisebox{-3.35pt}[0pt][0pt]{\textbf{Focusing}} & \makecell{{\scriptsize\textbf{Anti-}}\\{\scriptsize\textbf{Interference}}} & \raisebox{-3.35pt}[0pt][0pt]{\textbf{Counting}} & \makecell{{\scriptsize\textbf{Shape}}\\{\scriptsize\textbf{\& Color}}} & \raisebox{-3.35pt}[0pt][0pt]{\textbf{Chart}} & \raisebox{-3.35pt}[0pt][0pt]{\textbf{OCR}} & \makecell{{\scriptsize\textbf{Template}}\\{\scriptsize\textbf{Search}}} & \makecell{{\scriptsize\textbf{Math}}\\{\scriptsize\textbf{\& Logic}}} & \raisebox{-3.35pt}[0pt][0pt]{\textbf{Overall}} \\
\midrule
\multicolumn{11}{@{}l}{\textit{Closed-Source General-Purpose Models}} \\
\midrule
\multirow{4}{*}{\textbf{GPT-5.4 Thinking}}
 & Direct       & 34.88 & 40.98 & 56.09 & 46.30 & 54.43 & 46.15 & 35.62 & 70.49 & 51.08 \\
 & Tool         & \textbf{51.74} & \textbf{51.64} & 62.38 & 66.05 & 53.85 & 55.04 & 71.62 & \textbf{74.90} & 62.24 \\
 & Tool Search  & 47.65 & 50.82 & \textbf{64.42} & \textbf{66.67} & 50.63 & \textbf{58.46} & \textbf{83.78} & 73.96 & \textbf{62.86} \\
 & Code         & 36.63 & 45.08 & 61.54 & 61.11 & \textbf{55.70} & 45.04 & 62.16 & 68.60 & 56.43 \\
\addlinespace[2pt]
\multirow{4}{*}{\textbf{GPT-5.4}}
 & Direct       & 29.07 & 34.43 & \textbf{48.40} & 41.98 & \textbf{35.44} & 30.30 & 20.27 & \textbf{40.88} & 38.18 \\
 & Tool         & \textbf{40.70} & \textbf{36.89} & 45.51 & 45.68 & 26.58 & 28.79 & \textbf{40.54} & 33.78 & \textbf{38.55} \\
 & Tool Search  & 38.95 & 33.61 & 46.79 & 41.98 & 32.91 & 28.79 & \textbf{40.54} & 32.09 & 37.88 \\
 & Code         & 38.95 & 31.97 & 38.78 & \textbf{46.91} & 22.78 & \textbf{32.58} & 21.62 & 29.73 & 34.69 \\
\addlinespace[2pt]
\multirow{4}{*}{\textbf{Gemini 3.1 Pro}}
 & Direct       & 35.47 & 39.67 & \textbf{67.31} & 45.96 & 39.24 & 59.09 & 56.76 & 55.41 & 52.56 \\
 & Tool         & 42.35 & 46.72 & 64.29 & 56.79 & \textbf{58.23} & \textbf{68.18} & 63.51 & 58.02 & \textbf{57.61} \\
 & Tool Search  & \textbf{45.35} & \textbf{49.18} & 64.74 & 57.93 & 40.51 & 64.80 & \textbf{67.12} & 52.03 & 55.89 \\
 & Code         & 38.95 & 40.98 & 62.38 & \textbf{61.11} & \textbf{58.23} & 63.36 & 64.86 & \textbf{61.49} & 57.09 \\
\addlinespace[2pt]
\multirow{4}{*}{\textbf{\makecell[l]{Gemini 3.1\\Flash-Lite}}}
 & Direct       & 28.49 & 23.77 & 53.05 & 37.65 & 33.33 & 45.04 & 18.92 & 39.10 & 38.54 \\
 & Tool         & 29.65 & 26.23 & 47.42 & 35.63 & 34.18 & 47.33 & 29.73 & \textbf{40.68} & 38.57 \\
 & Tool Search  & 33.14 & 29.51 & 47.76 & \textbf{39.51} & 32.91 & 45.80 & \textbf{35.14} & 35.59 & 38.83 \\
 & Code         & \textbf{34.30} & \textbf{30.33} & \textbf{55.45} & \textbf{39.51} & \textbf{35.44} & \textbf{49.24} & 20.27 & 40.54 & \textbf{41.59} \\
\addlinespace[2pt]
\multirow{4}{*}{\textbf{o4-mini}}
 & Direct       & 29.82 & \textbf{35.54} & 55.82 & 33.33 & 32.00 & 36.72 & 4.05 & \textbf{49.82} & 40.26 \\
 & Tool         & \textbf{39.18} & 31.40 & \textbf{56.12} & \textbf{45.06} & 31.58 & \textbf{41.22} & 24.32 & 48.31 & \textbf{43.92} \\
 & Tool Search  & 35.47 & 28.33 & 54.76 & 42.24 & \textbf{36.84} & 36.15 & \textbf{28.38} & 47.64 & 42.40 \\
 & Code         & 32.75 & 27.27 & 45.24 & 40.99 & 33.78 & 34.35 & 25.68 & 42.71 & 38.08 \\
\addlinespace[2pt]
\multirow{4}{*}{\textbf{\rev{Qwen3.6-Plus}}}
 & Direct       & \textbf{46.78} & \textbf{48.36} & \textbf{61.86} & 40.12 & \textbf{54.43} & 56.82 & 29.73 & 55.41 & 52.00 \\
 & Tool         & 45.35 & 46.72 & 60.90 & 53.70 & 43.04 & \textbf{60.61} & 44.59 & 53.38 & 53.15 \\
 & Tool Search  & 44.77 & 45.08 & 61.22 & 48.15 & 45.57 & 58.33 & 35.14 & 53.04 & 51.67 \\
 & Code         & 41.86 & 45.08 & 61.22 & \textbf{62.35} & 42.31 & 58.02 & \textbf{77.03} & \textbf{61.99} & \textbf{57.04} \\
\midrule
\multicolumn{11}{@{}l}{\textit{Open-Source General-Purpose Models}} \\
\midrule
\multirow{4}{*}{\textbf{\makecell[l]{Qwen3.5-\\397B-A17B}}}
 & Direct       & 43.27 & 36.07 & 60.26 & 41.94 & \textbf{50.65} & 57.58 & 34.72 & \textbf{60.52} & 51.45 \\
 & Tool         & \textbf{48.26} & \textbf{48.36} & 58.65 & 54.04 & 39.24 & 54.55 & 39.19 & 54.05 & 52.23 \\
 & Tool Search  & 41.28 & 43.44 & \textbf{62.50} & 53.09 & 39.24 & \textbf{58.33} & 40.54 & 50.34 & 51.30 \\
 & Code         & 43.02 & 42.62 & 58.33 & \textbf{58.64} & 44.30 & 57.58 & \textbf{64.86} & 53.56 & \textbf{53.41} \\
\addlinespace[2pt]
\multirow{4}{*}{\textbf{Kimi K2.5}}
 & Direct       & 43.02 & 29.75 & 57.28 & 43.95 & \textbf{48.05} & 44.70 & 27.03 & \textbf{57.30} & 47.80 \\
 & Tool         & 42.94 & \textbf{33.06} & \textbf{61.31} & 49.69 & 45.90 & 51.56 & 37.84 & 49.43 & 49.26 \\
 & Tool Search  & \textbf{44.38} & 31.97 & 55.99 & 53.09 & 45.76 & 50.00 & 36.49 & 52.14 & 48.83 \\
 & Code         & 42.44 & 31.15 & 57.69 & \textbf{55.56} & 41.77 & \textbf{56.06} & \textbf{41.10} & 54.39 & \textbf{50.37} \\
\midrule
\multicolumn{11}{@{}l}{\textit{Open-Source Specialized Models}} \\
\midrule
\multirow{4}{*}{\textbf{Thyme}}
 & Direct       & 25.58 & 27.05 & 36.22 & 29.63 & \textbf{26.58} & 25.76 & 1.35 & 25.00 & 27.28 \\
 & Tool         & 20.93 & 21.49 & 25.64 & 30.25 & 17.72 & 25.95 & 2.70 & 20.34 & 22.36 \\
 & Tool Search  & 26.32 & 27.73 & \textbf{39.42} & 27.78 & 24.36 & 29.01 & \textbf{4.05} & 23.99 & 28.07 \\
 & Code         & \textbf{27.71} & \textbf{29.75} & 35.83 & \textbf{32.00} & 24.00 & \textbf{32.14} & 2.74 & \textbf{25.09} & \textbf{28.52} \\
\addlinespace[2pt]
\multirow{4}{*}{\textbf{DeepEyesV2}}
 & Direct       & 26.16 & \textbf{29.51} & 33.97 & \textbf{31.48} & 24.05 & \textbf{27.27} & 0.00 & 21.62 & 26.46 \\
 & Tool         & 30.81 & 20.17 & 37.87 & 26.28 & 28.38 & 20.31 & 0.00 & \textbf{26.71} & 27.13 \\
 & Tool Search  & 26.16 & 25.41 & 35.90 & 29.63 & \textbf{30.38} & 25.19 & 1.37 & 26.35 & 27.62 \\
 & Code         & \textbf{31.98} & 26.67 & \textbf{40.94} & 30.25 & 22.86 & 24.60 & \textbf{2.70} & 26.06 & \textbf{28.97} \\
\bottomrule
\end{tabular}%
\caption{Accuracy (\%) of all models across the eight task dimensions and overall, under four protocols.}
\label{tab:overall-accuracy-optimal-all}
\label{tab:dimension-accuracy-optimal-all}
\end{table*}

\noindent\textbf{Evaluation Metrics.}
Our primary metric is final answer accuracy, assessed with an LLM-as-a-Judge protocol. It remains the principal basis for comparing models and protocols, while process-level metrics serve as diagnostic measures of whether a model follows a purposeful visual-processing strategy.

Reliably scoring such trajectories, however, is inherently difficult. Equivalent tools may produce the same transformation (e.g., \tool{crop} and \tool{zoom-in}), independent operations may be reordered, and different tool combinations or task decompositions may all yield valid solutions. Such flexibility is especially common in TWMI, where image and operation order may depend on inter-image relations. A rigid metric that matches each trajectory against a single fixed reference would therefore penalize many equally valid solutions, which motivates a flexible, judgment-based evaluation that tolerates such alternatives.

To support this evaluation, each VQA instance includes an expert reference trajectory, the intent of each reference call, and trajectory-level annotations describing the overall rationale, equivalent tools, optional operations, and permissible image or tool reorderings. For ordinary VQA instances, we first query GPT-5.4 Thinking and Gemini 3.1 Pro and then have research annotators adjust and confirm each trajectory against its actual execution, whereas for procedurally generated or controlled-noise instances, references are instantiated from templates. These annotations let the judge distinguish harmless deviations from incorrect strategies.

We report three trajectory metrics. \textbf{Intent Score (IS)} evaluates the trajectory as a whole. Given the question, gold answer, reference trajectory, flexibility annotations, and, for tool-based protocols, a simplified tool catalog, the MLLM judge assigns a score from 0 to 3 according to the reasonableness of the model's intended strategy. \textbf{Step Correctness Score (SCS)} evaluates execution locally. For each tool call or code block, the judge examines the operation, arguments, input and output images, question, gold answer, and full trajectory, and assigns a binary judgment indicating whether the step fulfills its intended purpose; averaging these judgments yields the trajectory-level SCS. \textbf{Step Efficiency Score (SES)} captures how economically a model reaches its answer and is simply the number of steps it takes. IS and SCS are judge-assessed, whereas SES is counted directly; all metrics are averaged over instances. For Tool and Tool Search, the judge additionally receives simplified descriptions of the available tools, whereas Code uses free-form programs without predefined tool descriptions. IS and SCS are therefore comparable within, but not across, these protocol families. Formal definitions and complete judge inputs are provided in Supplementary Section D, and the trajectory judge is validated against human annotations in Supplementary Section E.

\noindent\textbf{Validity Checks.}
Before interpreting the process metrics, we verify both task and judge validity. Removing all images reduces Qwen3.5-397B-A17B's accuracy to 2.9\%, indicating little opportunity to exploit textual shortcuts. On 300 expert-annotated trajectories, the Qwen3.5-397B-A17B judge achieves the strongest IS agreement and the highest trajectory-level SCS correlation with humans ($r=0.832$), while remaining comparable to Gemini 3.1 Pro and GPT-5.4 Thinking at the step level. Full protocols and agreement statistics are provided in Supplementary Section E.

\subsection{Main Results}

Table~\ref{tab:overall-accuracy-optimal-all} shows that \textsc{TWMI-Bench} remains far from saturated: GPT-5.4 Thinking achieves the best accuracy of 62.86\% under Tool Search, while both TWI-specialized models remain below 29\%. Tool access is beneficial only selectively. It improves GPT-5.4 Thinking and Gemini 3.1 Pro by 11.16 and 5.05 percentage points, respectively, but offers little benefit to several other systems and lowers Thyme by 4.92 points. Code is broadly competitive with explicit tool calling and yields the best overall result for each of \rev{Qwen3.6-Plus, Qwen3.5-397B-A17B, and Kimi K2.5}. These uneven gains show that tool access alone is insufficient and motivate a closer examination of when tools help and how models use them.

\begin{table}[!t]
\centering
\setlength{\tabcolsep}{0.3pt}
\small
\setlength{\extrarowheight}{-1pt}
\settowidth{\dcw}{\textbf{Strong}}%
\addtolength{\dcw}{1.5pt}%
\begin{tabular*}{\columnwidth}{@{\extracolsep{\fill}}>{\raggedright\arraybackslash}p{\dimexpr0.18\columnwidth+1pt\relax}>{\raggedright\arraybackslash}p{\dimexpr0.18\columnwidth+1pt\relax}*{5}{>{\centering\arraybackslash}m{\dcw}}@{}}
\toprule
\multirow[c]{2}{*}[-2pt]{\textbf{Model}} & \multirow[c]{2}{*}[-2pt]{\textbf{Protocol}} & \multicolumn{3}{c}{\textbf{Difficulty}} & \multicolumn{2}{c}{\textbf{Dependency}} \\
\cmidrule(lr){3-5}\cmidrule(lr){6-7}
 & & \textbf{Easy} & \textbf{Med.} & \textbf{Hard} & \textbf{Strong} & \textbf{Weak} \\
\midrule
\multicolumn{7}{@{}l}{\textit{Closed-Source General-Purpose Models}} \\
\midrule
\multirow{4}{*}{\textbf{\makecell[l]{GPT-5.4\\Thinking}}} & Direct & \textbf{70.92} & \underline{50.78} & 39.10 & \textbf{51.80} & 50.44 \\
 & Tool & \textbf{78.99} & \underline{62.88} & 50.50 & \textbf{66.45} & 58.36 \\
 & Tool Search & \textbf{80.62} & \underline{63.55} & 50.37 & \textbf{65.93} & 60.03 \\
 & Code & \textbf{69.70} & \underline{57.85} & 45.82 & \textbf{58.03} & 54.89 \\
\addlinespace[2pt]
\multirow{4}{*}{\textbf{GPT-5.4}} & Direct & \textbf{55.47} & \underline{38.67} & 26.54 & 33.79 & \textbf{42.42} \\
 & Tool & \textbf{52.83} & \underline{38.67} & 29.38 & 35.44 & \textbf{41.55} \\
 & Tool Search & \textbf{52.83} & \underline{38.37} & 27.73 & 34.99 & \textbf{40.67} \\
 & Code & \textbf{47.92} & \underline{36.71} & 23.22 & 31.83 & \textbf{37.46} \\
\addlinespace[2pt]
\multirow{4}{*}{\textbf{\makecell[l]{Gemini 3.1\\Pro}}} & Direct & \textbf{70.19} & \underline{54.39} & 38.63 & 47.73 & \textbf{57.23} \\
 & Tool & \textbf{77.19} & \underline{60.27} & 41.19 & 54.56 & \textbf{60.56} \\
 & Tool Search & \textbf{74.52} & \underline{58.60} & 40.24 & 52.70 & \textbf{58.94} \\
 & Code & \textbf{72.83} & \underline{60.36} & 42.04 & 56.34 & \textbf{57.81} \\
\addlinespace[2pt]
\multirow{4}{*}{\textbf{\makecell[l]{Gemini 3.1\\Flash-Lite}}} & Direct & \textbf{54.17} & \underline{39.27} & 27.51 & 31.91 & \textbf{44.88} \\
 & Tool & \textbf{46.04} & \underline{43.23} & 26.60 & 35.66 & \textbf{41.37} \\
 & Tool Search & \textbf{47.55} & \underline{42.81} & 27.08 & 34.89 & \textbf{42.63} \\
 & Code & \textbf{51.32} & \underline{44.56} & 30.81 & 35.44 & \textbf{47.52} \\
\addlinespace[2pt]
\multirow{4}{*}{\textbf{o4-mini}} & Direct & \textbf{56.81} & \underline{41.63} & 27.70 & 35.04 & \textbf{45.37} \\
 & Tool & \textbf{61.78} & \underline{46.53} & 28.78 & 41.00 & \textbf{46.84} \\
 & Tool Search & \textbf{58.30} & \underline{44.91} & 28.61 & 39.79 & \textbf{45.02} \\
 & Code & \textbf{50.39} & \underline{42.66} & 23.32 & 36.83 & \textbf{39.31} \\
\addlinespace[2pt]
\multirow{4}{*}{\textbf{\makecell[l]{\rev{Qwen3.6}\\\rev{-Plus}}}} & Direct & \textbf{68.30} & \underline{54.38} & 38.00 & 47.96 & \textbf{55.91} \\
 & Tool & \textbf{68.68} & \underline{57.10} & 37.20 & 48.72 & \textbf{57.43} \\
 & Tool Search & \textbf{66.04} & \underline{56.34} & 35.31 & 46.91 & \textbf{56.27} \\
 & Code & \textbf{72.08} & \underline{61.36} & 40.67 & \textbf{58.66} & 55.47 \\
\midrule
\multicolumn{7}{@{}l}{\textit{Open-Source General-Purpose Models}} \\
\midrule
\multirow{4}{*}{\textbf{\makecell[l]{Qwen3.5\\-397B-\\A17B}}} & Direct & \textbf{68.75} & \underline{53.37} & 37.38 & 48.41 & \textbf{54.24} \\
 & Tool & \textbf{68.68} & \underline{56.88} & 34.60 & 49.40 & \textbf{54.96} \\
 & Tool Search & \textbf{62.64} & \underline{56.34} & 36.26 & 45.70 & \textbf{56.71} \\
 & Code & \textbf{69.81} & \underline{57.55} & 36.58 & 51.36 & \textbf{55.39} \\
\addlinespace[2pt]
\multirow{4}{*}{\textbf{Kimi K2.5}} & Direct & \textbf{65.74} & \underline{46.79} & 38.44 & 45.67 & \textbf{49.78} \\
 & Tool & \textbf{62.84} & \underline{52.61} & 34.86 & 44.86 & \textbf{53.39} \\
 & Tool Search & \textbf{68.36} & \underline{51.04} & 32.66 & \textbf{48.86} & 48.80 \\
 & Code & \textbf{65.28} & \underline{54.68} & 34.20 & 48.49 & \textbf{52.19} \\
\midrule
\multicolumn{7}{@{}l}{\textit{Open-Source Specialized Models}} \\
\midrule
\multirow{4}{*}{\textbf{Thyme}} & Direct & \textbf{35.47} & \underline{29.76} & 18.25 & 23.23 & \textbf{31.20} \\
 & Tool & \textbf{25.66} & \underline{24.13} & 17.54 & 20.30 & \textbf{24.34} \\
 & Tool Search & \textbf{35.61} & \underline{30.05} & 20.24 & 22.05 & \textbf{33.92} \\
 & Code & \textbf{38.67} & \underline{29.97} & 19.65 & 23.69 & \textbf{33.13} \\
\addlinespace[2pt]
\multirow{4}{*}{\textbf{\makecell[l]{DeepEyes\\V2}}} & Direct & \textbf{43.02} & \underline{28.70} & 12.56 & 21.72 & \textbf{31.05} \\
 & Tool & \textbf{39.31} & \underline{27.33} & 19.02 & 23.77 & \textbf{30.39} \\
 & Tool Search & \textbf{41.89} & \underline{27.38} & 19.00 & 24.77 & \textbf{30.36} \\
 & Code & \textbf{41.38} & \underline{28.93} & 20.67 & 24.23 & \textbf{33.81} \\
\bottomrule
\end{tabular*}
\caption{Accuracy (\%) by difficulty and inter-image dependency under four protocols.}
\label{tab:difficulty-dependency-accuracy}
\end{table}

\subsection{Fine-grained Results}

Performance varies substantially across task categories (Table~\ref{tab:dimension-accuracy-optimal-all}). Tools help most when precise visual operations are central, especially in Template Search and Shape \& Color, while providing smaller gains on the more semantically oriented Chart and OCR tasks. The clearest example is GPT-5.4 Thinking on Template Search, where accuracy rises from 35.62\% under Direct to 83.78\% under Tool Search, illustrating the value of retrieving task-appropriate operations.

Table~\ref{tab:difficulty-dependency-accuracy} shows that accuracy also decreases consistently from Easy to Hard. For most model--protocol pairs, weak-dependency tasks are easier than strong-dependency tasks because the latter require joint or ordered processing across images rather than independent perception followed by aggregation. GPT-5.4 Thinking is a notable exception: under Tool, it performs better on strong- than weak-dependency tasks (66.45\% versus 58.36\%), suggesting that sufficiently capable agents can exploit explicit cross-image operations. Together, these results identify coordinated multi-image manipulation as a central source of difficulty in TWMI.

\subsection{Trajectory Evaluation}

\begin{table}[!t]
\centering
\setlength{\tabcolsep}{0.3pt}
\footnotesize
\setlength{\extrarowheight}{-1pt}
\begin{tabular}{@{}>{\raggedright\arraybackslash}p{\dimexpr0.19\columnwidth+1pt\relax}>{\raggedright\arraybackslash}p{\dimexpr0.18\columnwidth+1pt\relax}*{3}{>{\centering\arraybackslash}m{\dimexpr0.20\columnwidth+1pt\relax}}@{}}
\toprule
\textbf{Model} & \textbf{Protocol} & \textbf{IS} & \textbf{SCS} & \textbf{SES} \\
\midrule
\multicolumn{5}{@{}l}{\textit{Closed-Source General-Purpose Models}} \\
\midrule
\multirow{3}{*}{\textbf{\makecell[l]{GPT-5.4\\Thinking}}} & Tool & $\mathbf{2.42}{\scriptstyle\pm}0.82$ & $\mathbf{0.91}{\scriptstyle\pm}0.16$ & $6.21{\scriptstyle\pm}4.20$ \\
 & Tool Search & $\mathbf{2.47}{\scriptstyle\pm}0.83$ & $\mathbf{0.91}{\scriptstyle\pm}0.18$ & $6.60{\scriptstyle\pm}6.25$ \\
 & Code & $\mathbf{2.62}{\scriptstyle\pm}0.72$ & $\mathbf{0.80}{\scriptstyle\pm}0.38$ & $-$ \\
\addlinespace[2pt]
\multirow{3}{*}{\textbf{GPT-5.4}} & Tool & $1.25{\scriptstyle\pm}1.16$ & $0.80{\scriptstyle\pm}0.32$ & $1.67{\scriptstyle\pm}2.06$ \\
 & Tool Search & $1.33{\scriptstyle\pm}1.24$ & $0.86{\scriptstyle\pm}0.27$ & $1.30{\scriptstyle\pm}1.75$ \\
 & Code & $1.70{\scriptstyle\pm}1.14$ & $0.55{\scriptstyle\pm}0.50$ & $-$ \\
\addlinespace[2pt]
\multirow{3}{*}{\textbf{\makecell[l]{Gemini 3.1\\Pro}}} & Tool & $1.64{\scriptstyle\pm}0.99$ & $0.74{\scriptstyle\pm}0.26$ & $7.13{\scriptstyle\pm}4.95$ \\
 & Tool Search & $1.74{\scriptstyle\pm}0.98$ & $0.69{\scriptstyle\pm}0.28$ & $11.93{\scriptstyle\pm}11.12$ \\
 & Code & $1.73{\scriptstyle\pm}1.29$ & $0.67{\scriptstyle\pm}0.43$ & $-$ \\
\addlinespace[2pt]
\multirow{3}{*}{\textbf{\makecell[l]{Gemini 3.1\\Flash-Lite}}} & Tool & $1.36{\scriptstyle\pm}0.84$ & $0.42{\scriptstyle\pm}0.33$ & $9.58{\scriptstyle\pm}3.58$ \\
 & Tool Search & $1.51{\scriptstyle\pm}0.81$ & $0.42{\scriptstyle\pm}0.34$ & $17.21{\scriptstyle\pm}9.65$ \\
 & Code & $0.88{\scriptstyle\pm}1.11$ & $0.54{\scriptstyle\pm}0.50$ & $-$ \\
\addlinespace[2pt]
\multirow{3}{*}{\textbf{o4-mini}} & Tool & $0.84{\scriptstyle\pm}0.98$ & $0.59{\scriptstyle\pm}0.38$ & $1.58{\scriptstyle\pm}2.18$ \\
 & Tool Search & $1.04{\scriptstyle\pm}1.07$ & $0.62{\scriptstyle\pm}0.37$ & $2.02{\scriptstyle\pm}2.46$ \\
 & Code & $1.66{\scriptstyle\pm}1.07$ & $0.64{\scriptstyle\pm}0.44$ & $-$ \\
\addlinespace[2pt]
\multirow{3}{*}{\textbf{\makecell[l]{\rev{Qwen3.6}\\\rev{-Plus}}}} & Tool & $1.71{\scriptstyle\pm}1.06$ & $0.75{\scriptstyle\pm}0.32$ & $4.97{\scriptstyle\pm}4.63$ \\
 & Tool Search & $1.67{\scriptstyle\pm}1.12$ & $0.77{\scriptstyle\pm}0.31$ & $4.08{\scriptstyle\pm}5.15$ \\
 & Code & $2.42{\scriptstyle\pm}0.88$ & $0.79{\scriptstyle\pm}0.34$ & $-$ \\
\midrule
\multicolumn{5}{@{}l}{\textit{Open-Source General-Purpose Models}} \\
\midrule
\multirow{3}{*}{\textbf{\makecell[l]{Qwen3.5-\\397B-A17B}}} & Tool & $1.86{\scriptstyle\pm}0.97$ & $0.75{\scriptstyle\pm}0.31$ & $6.47{\scriptstyle\pm}4.54$ \\
 & Tool Search & $1.93{\scriptstyle\pm}0.96$ & $0.77{\scriptstyle\pm}0.31$ & $6.57{\scriptstyle\pm}6.77$ \\
 & Code & $2.25{\scriptstyle\pm}1.00$ & $0.66{\scriptstyle\pm}0.38$ & $-$ \\
\addlinespace[2pt]
\multirow{3}{*}{\textbf{Kimi K2.5}} & Tool & $1.83{\scriptstyle\pm}1.05$ & $0.73{\scriptstyle\pm}0.30$ & $5.79{\scriptstyle\pm}4.89$ \\
 & Tool Search & $1.92{\scriptstyle\pm}1.05$ & $0.77{\scriptstyle\pm}0.30$ & $5.93{\scriptstyle\pm}6.42$ \\
 & Code & $2.13{\scriptstyle\pm}1.05$ & $0.69{\scriptstyle\pm}0.41$ & $-$ \\
\midrule
\multicolumn{5}{@{}l}{\textit{Open-Source Specialized Models}} \\
\midrule
\multirow{3}{*}{\textbf{Thyme}} & Tool & $0.11{\scriptstyle\pm}0.38$ & $0.19{\scriptstyle\pm}0.37$ & $0.91{\scriptstyle\pm}2.88$ \\
 & Tool Search & $0.27{\scriptstyle\pm}0.69$ & $0.40{\scriptstyle\pm}0.43$ & $2.46{\scriptstyle\pm}7.31$ \\
 & Code & $0.60{\scriptstyle\pm}0.93$ & $0.19{\scriptstyle\pm}0.39$ & $-$ \\
\addlinespace[2pt]
\multirow{3}{*}{\textbf{\makecell[l]{DeepEyes\\V2}}} & Tool & $0.32{\scriptstyle\pm}0.60$ & $0.32{\scriptstyle\pm}0.42$ & $0.86{\scriptstyle\pm}1.85$ \\
 & Tool Search & $0.61{\scriptstyle\pm}0.84$ & $0.59{\scriptstyle\pm}0.43$ & $1.08{\scriptstyle\pm}2.11$ \\
 & Code & $0.61{\scriptstyle\pm}0.82$ & $0.12{\scriptstyle\pm}0.32$ & $-$ \\
\bottomrule
\end{tabular}
\caption{Tool-call trajectory quality under three protocols: IS ($0$--$3$), SCS ($0$--$1$), and SES.}
\label{tab:trace-scores}
\end{table}

\begin{figure*}[!t]
\centering
\includegraphics[width=\textwidth]{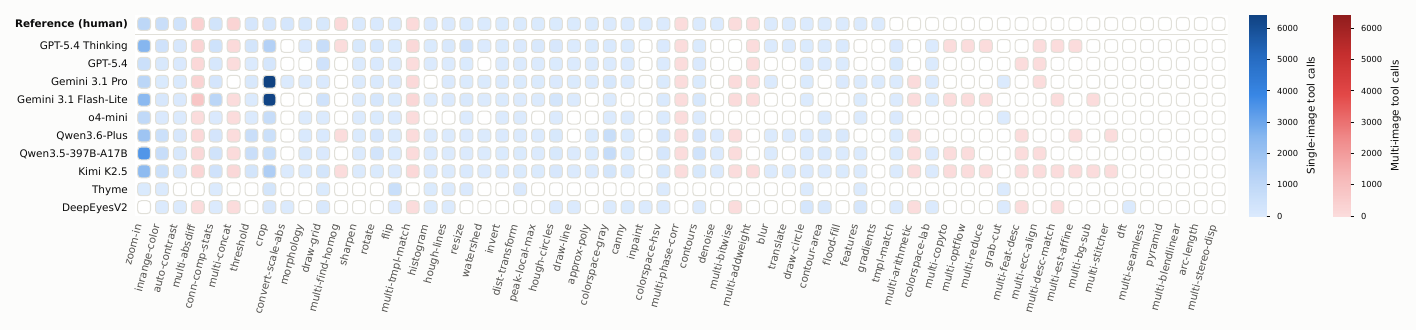}
\caption{Per-tool call counts for models and human references under the Tool protocol. Blue and red denote single- and multi-image tools; darker cells indicate more calls. Tools are ordered by reference frequency.}
\label{fig:tool-distribution}
\end{figure*}

The trajectory metrics in Table~\ref{tab:trace-scores} provide a diagnostic account of the uneven benefits of tool access. GPT-5.4 Thinking achieves the strongest intent and step-correctness scores, \rev{the Qwen and Kimi models} occupy a middle tier, and the TWI specialists remain weakest. GPT-5.4 presents an instructive contrast: its relatively high SCS but low IS indicates that individual calls can be executed correctly even when the overall strategy is incomplete, separating local execution from global~planning.

SES provides a complementary view: more calls do not necessarily yield better results. Gemini 3.1 Flash-Lite makes the most calls, especially under Tool Search, without corresponding accuracy gains, whereas GPT-5.4 Thinking achieves the strongest performance with a moderate number of well-targeted operations. Tool Search also often increases call counts because retrieval introduces additional overhead. Overall, purposeful planning and faithful execution matter more than call volume. Call quality alone, however, does not reveal whether models select operations suited to cross-image relations.

Tool selection reveals a second bottleneck (Figure~\ref{fig:tool-distribution}). Expert trajectories span diverse single- and multi-image operations, whereas models concentrate on a few generic single-image tools. Although GPT-5.4 Thinking and Kimi K2.5 use a broader multi-image repertoire than other systems, all models fall far short of experts: the reference trajectories contain \rev{888} multi-image calls, while most models make fewer than 100. Current models therefore struggle not only to execute tools effectively, but also to translate cross-image relations into appropriate visual operations.
\section{Analysis and Discussion}

\begin{figure*}[!t]
\centering
\subfloat[Model-level trajectory quality versus accuracy.\label{fig:trace-score-accuracy}]{%
\includegraphics[width=0.58\textwidth]{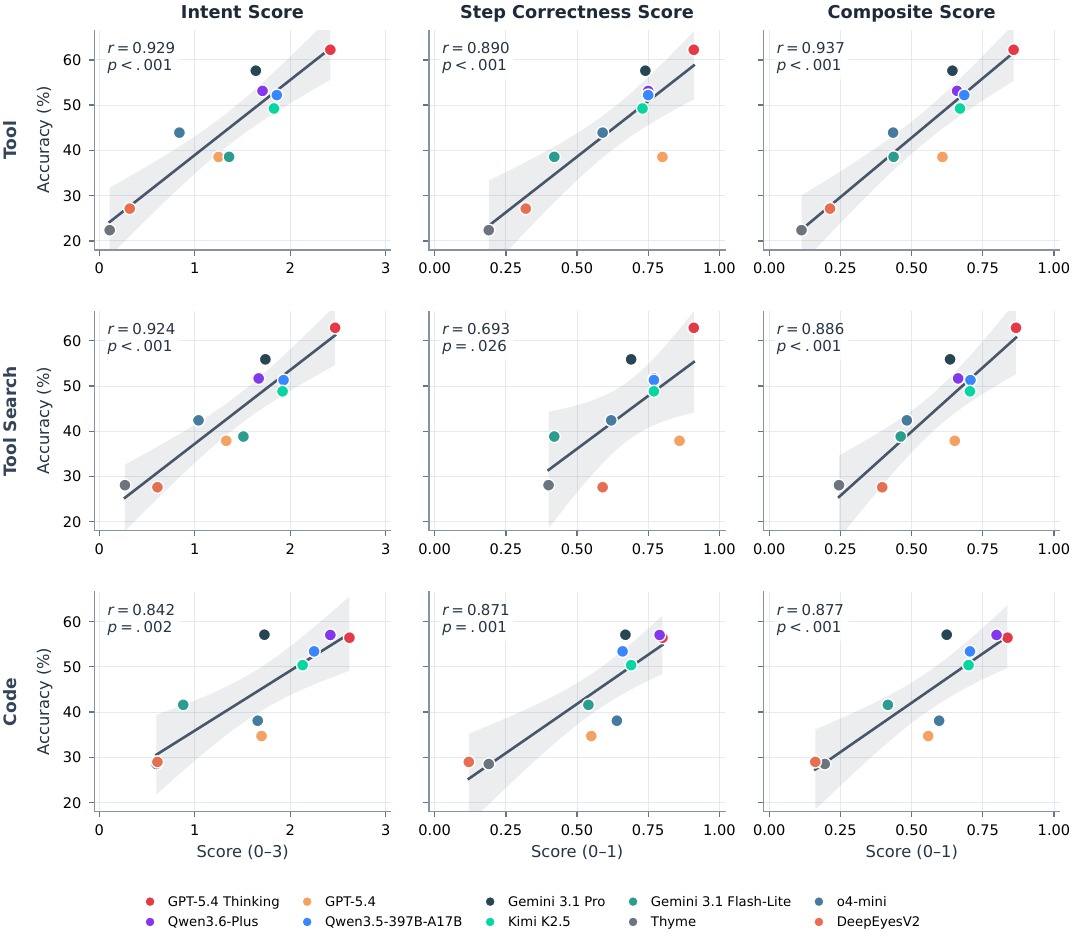}}
\hfill
\subfloat[Within-bin protocol versus Direct accuracy.\label{fig:per-model-score-scatter}]{%
\includegraphics[width=0.38\textwidth]{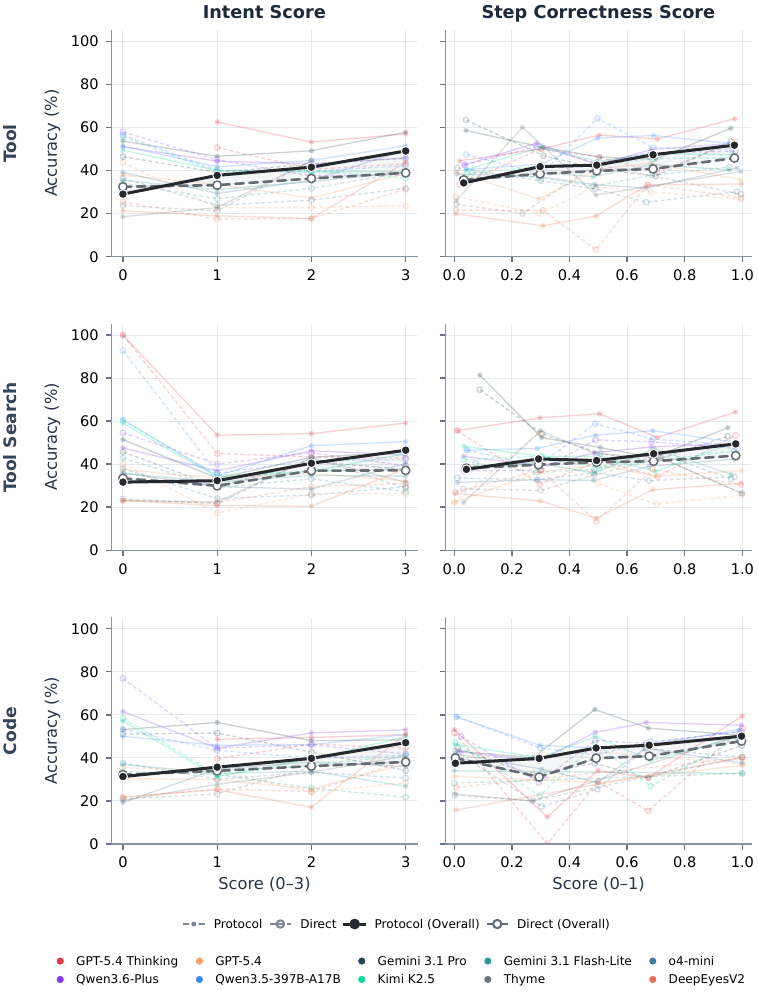}}
\caption{Trajectory quality and final-answer accuracy. (a) Model-level correlations with ordinary least-squares fits and 95\% confidence intervals. (b) Protocol and Direct accuracy across IS and SCS bins; bold lines aggregate all models.}
\label{fig:trajectory-quality-accuracy}
\end{figure*}

\subsection{Conditions for Effective Tool Use}

The model rankings further separate perception from tool orchestration. Gemini 3.1 Pro slightly leads GPT-5.4 Thinking under Direct (52.56\% versus 51.08\%) but is overtaken under Tool (57.61\% versus 62.24\%), with the gap widening further under Tool Search. Together with GPT-5.4 Thinking's stronger trajectory scores, this reversal shows that perceptual strength alone does not guarantee effective tool planning and~execution.

We next ask whether the trajectory metrics predict task success. The composite score, obtained by averaging normalized IS and SCS, correlates strongly with final-answer accuracy across Tool, Tool Search, and Code ($r=0.877$--$0.937$, all $p<0.001$, Figure~\ref{fig:trace-score-accuracy}). IS is more predictive under the tool-based protocols, whereas SCS is slightly more predictive under Code, suggesting that different action spaces shift the relative importance of planning and~execution.
The within-bin analysis reinforces this relationship (Figure~\ref{fig:per-model-score-scatter}). Under Tool, access is harmful when IS is 0 ($-3.4$ points relative to Direct) but becomes increasingly beneficial as intent improves, reaching $+10.2$ points at IS 3; SCS exhibits the same monotonic pattern. Tool access therefore improves accuracy only when a model can both select a plausible visual strategy and execute it faithfully.
Taken together, the strong correlation between trajectory scores and accuracy both validates our trajectory-scoring scheme and shows that high-quality visual processing, whether through tool calls or code execution, is central to arriving at correct answers under the Think-with-image paradigm.

\begin{figure}[!t]
\centering
\includegraphics[width=\columnwidth]{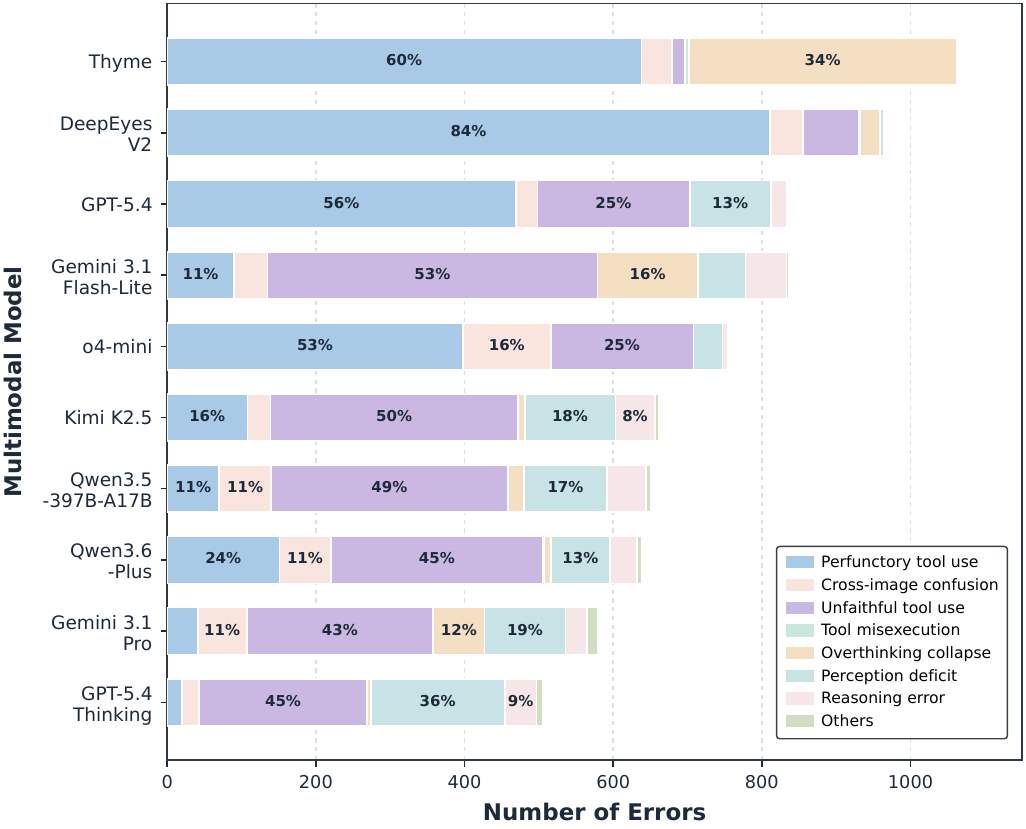}
\caption{Distribution of dominant error types among incorrect trajectories for each model under the Tool protocol.}
\label{fig:error-type-bars}
\end{figure}

\subsection{Tool-Orchestration Failure Modes}

Figure~\ref{fig:error-type-bars} categorizes all incorrect trajectories under the Tool protocol by their dominant error using complete interaction histories and intermediate visual outputs. Unfaithful tool use is the largest error source for high-performing general-purpose models, whereas GPT-5.4 and o4-mini more often make perfunctory calls. This latter pattern is even stronger for Thyme and DeepEyesV2, with Thyme also exhibiting frequent overthinking collapse. Errors attributable to the tool-calling interface itself are rare. Overall, failures arise primarily from forming and faithfully carrying out a task-directed visual-processing strategy rather than from the mechanics of issuing tool calls.
 \section{Conclusion}

We introduced \textsc{TWMI-Bench}, to our knowledge the first benchmark dedicated to active visual reasoning across multiple images. Its 1{,}349 human-verified tasks pair explicit inter-image dependencies, four evaluation protocols over 61 visual tools, and flexible trajectory evaluation. Experiments show that tool access helps only when models can form purposeful plans, execute them faithfully, and select operations that reflect cross-image relations; current systems remain particularly weak at using dedicated multi-image tools. By separating perception, planning, and execution failures, \textsc{TWMI-Bench} motivates better cross-image planning, task-aware tool selection, and more faithful use of transformed visual evidence. Future work should expand the benchmark toward broader models and tools, multiple expert trajectories, and temporal, interactive, and open-ended~settings.
\section*{Acknowledgments}
\rev{This work is funded by Fundamental and Interdisciplinary Disciplines Breakthrough Plan of the Ministry of Education of China (JYB2025XDXM902), National Natural Science Foundation of China (Grant No. 62506158 and No. 62441234), Basic Research Program of Jiangsu~(BK20251183).}
\bibliography{references}

\clearpage
\twocolumn[{\centering\Large\bfseries Supplementary Material\par\vspace{1.5em}}]
\appendix
\newcommand{\twmiToolSearchFirst}{}%
 \section{Related Works}

\textbf{Think-with-Images and multi-image evaluation.} Early multimodal benchmarks such as MME~\cite{fu2023mme} and MMMU~\cite{yue2024mmmu} grade static, passive perception. Think-with-Images instead treats images as an operable workspace: V*~\cite{wu2024vstar} and Visual Sketchpad~\cite{hu2024visualsketchpad} introduce guided visual search and drawn or programmatic visual intermediates, \rev{CLOVA~\cite{gao2024clova} uses visual tools in a closed loop and updates them from feedback,} and DeepEyes~\cite{zheng2025deepeyes}, OpenThinkIMG~\cite{su2025openthinkimg}, Thyme~\cite{zhang2025thyme}, and DeepEyesV2~\cite{hong2025deepeyesv2} learn to interleave reasoning with visual tool calls or code execution. Their reported evaluations, however, remain centered on a focal image. Multi-image benchmarks such as \rev{BLINK~\cite{fu2024blink}, MileBench~\cite{song2024milebench},} MuirBench~\cite{wang2024muirbench}\rev{,} and MMIU~\cite{meng2024mmiu} probe semantic, temporal, and spatial relations across images, yet they still grade passive one-shot responses: no input transformation is required, and evidence extracted from one image never controls the processing of another.

\textbf{Agentic multimodal benchmarks.} Recent benchmarks move toward active, process-aware evaluation: TIR-Bench~\cite{li2025tirbench} covers programmatic image processing, VisualToolBench~\cite{guo2025visualtoolbench} and VTC-Bench~\cite{zhu2026vtcbench} expose compositional visual tool interfaces, \rev{GTA~\cite{wang2024gta} evaluates general tool agents on real-world queries with one or two images,} Agent-X~\cite{ashraf2025agentx} and AgentVista~\cite{su2026agentvista} evaluate vision-centric agents over images, image collections, and videos, and Agentic-MME~\cite{wei2026agenticmme} and MM-BrowseComp~\cite{li2025mmbrowsecomp} verify intermediate behavior through checkpoints or irreducible checklists. Table~1 of the main paper provides a detailed dimension-by-dimension comparison. Existing benchmarks nevertheless still center on a focal image or treat multiple images as loosely related context; they expose at most 32 fixed tools, even though ToolRet~\cite{shi2025toolret} shows that retrieving the right operation from a large library is already a bottleneck; and their process supervision is anchored to one reference trajectory or checklist without recording acceptable substitutions, optional steps, or permissible reorderings. \textsc{TWMI-Bench} jointly evaluates these missing dimensions.

\section{Task Category Details}
\label{app:category_details}

This supplementary section provides detailed descriptions and construction specifics for each of the eight task categories in \textsc{TWMI-Bench}.

\begin{enumerate}
    \item \textbf{Focusing}: Tasks requiring the model to zoom into or crop specific regions of high-resolution images to resolve fine-grained details such as distant road signs, small text, or dense object clusters. Source datasets include MAPLM-QA~\cite{cao2024maplm}, HRVQA~\cite{li2023hrvqa}, RSHR-Bench~\cite{dang2025rshr}, HRBench-4K/8K~\cite{wang2024hrbench}, and the Serbian Road Traffic Dataset~\cite{unidatapro2025serbiantraffic} (key frames extracted from~video).

    \item \textbf{Anti-Interference}: Tasks where input images are degraded by rain, haze, or low-light conditions, requiring invocation of restoration tools before answering perceptual questions. Sources include 4K-Rain13K~\cite{chen2026uhdderaining}, 4KDehaze~\cite{zheng2021uhddehazing}, and UHD-4K~\cite{wang2023uhdlol}.

    \item \textbf{Counting}: Tasks requiring precise object counting across images, often involving dense or partially occluded objects. Sources include OmniCount~\cite{mondal2025omnicount}, MME-RealWorld~\cite{zhang2025mmerealworld}, color blindness test images, and web-collected scenes.

    \item \textbf{Shape \& Color}: Tasks involving visual comparison and perceptual judgment across images, encompassing spot-the-difference (generated via image synthesis with manually verified differences), optical illusion pairs (parametrically generated with balanced True/False labels), find-the-missing-part (web-sourced complementary pairs), and color perception tasks (from MME-RealWorld-Color~\cite{zhang2025mmerealworld}).

    \item \textbf{Chart}: Tasks requiring cross-chart reasoning, extracting and synthesizing quantitative information across multiple visualizations. VQA pairs are manually constructed at elevated difficulty from Multi-Chart-QA~\cite{zhu2025multichartqa}.

    \item \textbf{OCR}: Tasks involving text recognition in challenging conditions, including document pages (MMLongBench-Doc~\cite{ma2024mmlongbench}, DocPTBench~\cite{du2025docptbench}), handwritten text with controlled reversible noise perturbations, and scene text from MME-RealWorld-OCR~\cite{zhang2025mmerealworld}.

    \item \textbf{Template Search}: Tasks requiring spatial localization of a query sub-image within a larger reference image, including programmatically generated Chinese character grid search and web-sourced sub-image search problems with controlled noise perturbations.

    \item \textbf{Math \& Logic}: Tasks requiring mathematical computation or logical reasoning grounded in visual inputs, including geometry problems decomposed from single-image to multi-image format (VisionMath~\cite{ma2025visionmath}, VisualSphinx~\cite{feng2025visualsphinx}, VisualPuzzles~\cite{song2025visualpuzzles}, AlgoPuzzles~\cite{toh2025algopuzzles}) and procedurally generated multi-image maze navigation~tasks.
\end{enumerate}
\section{Task-Adaptive Tool Provisioning}

A fixed tool inventory exposes every task to the same 61 tools, even though an individual task typically requires only a small subset. We therefore study task-adaptive tool provisioning under the Tool protocol by replacing the full model-visible inventory with per-task subsets. We compare two strategies: \textbf{Invoked} retains only the tools that the model called for that task in the original evaluation, whereas \textbf{Invoked + Reference} augments this subset with tools used in the expert-annotated reference trace. As shown in Table~\ref{tab:dynamic-toolset-ablation}, retaining only the historically invoked tools reduces Qwen3.5-397B-A17B's accuracy from 52.23\% to 51.44\% and Qwen3.6-Plus's from 53.15\% to 51.74\%. Pruning the model-visible inventory based solely on prior invocations can therefore remove alternatives that the model might otherwise have switched to, narrowing its solution space.

By contrast, adding the expert-trace tools raises Qwen3.5-397B-A17B to 52.48\% and Qwen3.6-Plus to 54.04\%, slightly outperforming the full toolset for both models. What governs accuracy is therefore neither the number of available tools nor the corresponding context length, but whether the subset covers the tools the correct solution actually requires: once that coverage is met, discarding the remaining irrelevant tools removes selection noise and even brings a small gain. This finding highlights the value of the human-annotated traces, whose implied ``optimal toolset'' is more precise than the full inventory and offers direct guidance on how to provision tools for Think-with-image models.

\begin{table}[!t]
\centering
\setlength{\tabcolsep}{2pt}
\small
\begin{tabular}{@{}llcc@{}}
\toprule
\textbf{Model} & \textbf{Tool Set} & \textbf{Accuracy} & \textbf{$\Delta$ (pp)} \\
\midrule
\multirow{3}{*}{\textbf{Qwen3.5-397B-A17B}}
 & All                 & 52.23 & -- \\
 & Invoked             & 51.44 & $-0.79$ \\
 & Invoked + Reference & \textbf{52.48} & $\mathbf{+0.25}$ \\
\addlinespace[2pt]
\multirow{3}{*}{\textbf{Qwen3.6-Plus}}
 & All                 & 53.15 & -- \\
 & Invoked             & 51.74 & $-1.41$ \\
 & Invoked + Reference & \textbf{54.04} & $\mathbf{+0.89}$ \\
\bottomrule
\end{tabular}
\caption{Task-adaptive tool provisioning under the Tool protocol. Accuracy is final-answer accuracy (\%): \textbf{All} exposes the full 61-tool inventory; \textbf{Invoked} retains only the tools called in the original run; and \textbf{Invoked + Reference} additionally includes tools from the expert reference trace.}
\label{tab:dynamic-toolset-ablation}
\end{table}
\section{Formalization of Trajectory Metrics}
\label{sec:supp_trajectory_metric_formalization}

The main paper introduces Intent Score (IS), Step Correctness Score (SCS), and Step Efficiency Score (SES) through their intuitive definitions, and uses a Composite Score (CS) to summarize trajectory quality. This section provides the corresponding mathematical formalization and specifies the information supplied to the trajectory judge under each evaluation protocol. The formulation separates the quality of a trajectory's overall strategy from the correctness and efficiency of its individual execution steps.

For an instance $x=(q,\mathcal{I},a^\star,\tau^\star)$ with question $q$, input images $\mathcal{I}$, gold answer $a^\star$, and expert reference trajectory $\tau^\star$, a model produces a trajectory $\tau=(c_1,\dots,c_T)$ of $T$ steps. Each step $c_t$ is a tool call under the Tool and Tool Search protocols or a code-execution step under the Code protocol. We write $\mathcal{U}$ for the simplified descriptions of the available tools supplied to the MLLM judge $J$ under Tool and Tool Search. Code instead uses free-form programs, so no predefined tool descriptions are supplied and $\mathcal{U}$ is omitted from the judge's inputs.

The Intent Score measures whether the model, considered over its complete trajectory, follows a reasonable strategy for solving the task. Given the question, gold answer, expert reference trajectory, and, where applicable, the tool descriptions, the judge assigns an intent score on a $0$--$3$ scale:
\begin{equation}
  \mathrm{IS}(x) = J_{\mathrm{int}}\!\big(\tau \mid q,a^\star,\tau^\star,\mathcal{U}\big) \in \{0,1,2,3\}.
\end{equation}

The Step Correctness Score evaluates execution locally. For each step $c_t$, the judge examines the tool call and its arguments or the corresponding code block, its input and output images, the question, the gold answer, and the full trajectory. It then determines whether the step fulfills its intended purpose. Averaging these binary judgments over the trajectory gives
\begin{equation}
  \mathrm{SCS}(x) = \frac{1}{T}\sum_{t=1}^{T} J_{\mathrm{corr}}\!\big(c_t \mid q,a^\star,\tau,\mathcal{U}\big), \ J_{\mathrm{corr}}(\cdot)\in\{0,1\}.
\end{equation}

The Composite Score summarizes overall trajectory quality by assigning equal weight to strategic intent and step correctness. Because IS is measured on a $0$--$3$ scale whereas SCS lies on a $0$--$1$ scale, IS is first normalized by its maximum~value:
\begin{equation}
  \mathrm{CS}(x) = \frac{1}{2}\left(\frac{\mathrm{IS}(x)}{3} + \mathrm{SCS}(x)\right) \in [0,1].
\end{equation}
The model-level Composite Score used in the correlation analysis is the mean of $\mathrm{CS}(x)$ over the scored instances for each model--protocol pair. SES is not included because it measures call count rather than trajectory quality and has the opposite direction of preference.

Under Tool and Tool Search, the Step Efficiency Score is the number of tool-call steps used to reach an answer:
\begin{equation}
  \mathrm{SES}(x) = T.
\end{equation}
Lower SES values indicate more efficient execution. We do not report SES for Code because a free-form program does not decompose into a comparable sequence of predefined tool calls.

Thus, IS provides a trajectory-level judgment of strategic intent, SCS averages binary correctness over individual execution steps, CS combines their normalized values into a single trajectory-quality measure, and SES counts tool calls; each metric is reported as its mean over all instances. IS, SCS, and CS can be compared between Tool and Tool Search because both represent trajectories as calls to predefined visual tools. Code trajectories instead consist of free-form programs and are evaluated separately, so their IS, SCS, and CS values are not directly comparable with those of the tool-based~\mbox{protocols}.
\section{Benchmark Validity and Judge Reliability}
\label{sec:supp_benchmark_validity_judge_reliability}

To validate both the benchmark's dependence on visual evidence and the reliability of its automatic trajectory judge, we conduct two checks. First, to confirm that the tasks genuinely depend on the visual input rather than being answerable from linguistic priors, we remove all images and let the Qwen3.5-397B-A17B model answer from the text alone. Accuracy drops to about 2.9\%, showing that the benchmark admits almost no textual shortcut and that the vast majority of questions can only be solved by actually processing the images.

Second, because our trajectory-level metrics rely on an MLLM-as-a-judge, their reliability depends on how closely the judge aligns with human experts. We therefore sample 300 trajectories, collect expert annotations of the IS and the SCS, and compare the Qwen3.5-397B-A17B judge used in our main evaluation against two reference judges, Gemini 3.1 Pro and GPT-5.4 Thinking (Table~\ref{tab:judge-validation}). On the IS, Qwen aligns most closely with humans, ahead of both closed-source judges. At the step level the three judges are broadly comparable on the SCS. Averaging the per-step SCS within each trajectory and comparing this trajectory-level correctness against the human per-trajectory mean (SCS (Traj.)), Qwen stays close to the human scores in MAE and attains the highest trajectory-level correlation with human scores (Pearson $r=0.832$), indicating that its judgment of whole-trajectory quality tracks expert annotations. Given these results, together with its open-weight availability for large-scale trajectory evaluation, we adopt Qwen3.5-397B-A17B as the judge for our trajectory-level metrics.

\begin{table}[!t]
\centering
\setlength{\tabcolsep}{0.8pt}
\small
\begin{tabular}{@{}>{\raggedright\arraybackslash}m{0.22\columnwidth}*{7}{>{\centering\arraybackslash}m{0.10\columnwidth}}@{}}
\toprule
& \multicolumn{3}{c}{\textbf{IS}} & \multicolumn{2}{c}{\textbf{SCS}} & \multicolumn{2}{c}{\textbf{SCS (Traj.)}} \\
\cmidrule(lr){2-4}\cmidrule(lr){5-6}\cmidrule(l){7-8}
\textbf{Judge} & {\scriptsize\mbox{Exact $\uparrow$}} & {\scriptsize\mbox{$\kappa\uparrow$}} & {\scriptsize\mbox{MAE $\downarrow$}} & {\scriptsize\mbox{Exact $\uparrow$}} & {\scriptsize\mbox{$\kappa\uparrow$}} & {\scriptsize\mbox{MAE $\downarrow$}} & {\scriptsize\mbox{Pear. $\uparrow$}} \\
\midrule
\textbf{\makecell[l]{Qwen3.5-\\397B-A17B}} & \textbf{0.667} & \textbf{0.612} & \textbf{0.384} & 0.770 & 0.541 & 0.120 & \textbf{0.832} \\
\textbf{Gemini 3.1 Pro} & 0.500 & 0.305 & 0.530 & 0.778 & 0.549 & \textbf{0.119} & 0.820 \\
\textbf{GPT-5.4 Thinking} & 0.570 & 0.388 & 0.480 & \textbf{0.794} & \textbf{0.586} & 0.143 & 0.719 \\
\bottomrule
\end{tabular}
\caption{Agreement of the three automatic judges with human expert annotations. We report two metric families: the trajectory-level Intent Score (\textbf{IS}, ordinal $0$--$3$) and the tool-call Step Correctness Score (\textbf{SCS}, binary per step), the latter also reported as a trajectory-level aggregate (\textbf{Traj.}).}
\label{tab:judge-validation}
\end{table}
\newcommand{\twmiToolSearchDesign}{%
\subsection{Tool Search Design and Default Tool Set}
\label{app:tool_search_design}

The Tool Search protocol reduces the initially exposed action space while
retaining access to the complete inventory. At the beginning of each task, the
runner constructs an active-tool set containing \path{tool_search} and ten
default image-facing tools. The full callable schemas of these functions are
provided to the model immediately. Specialized tools remain inactive: their
names are discoverable through the search interface, but their complete parameter
schemas are withheld until they are returned by a search. An attempted call to an
inactive specialized tool is rejected and instructs the model to invoke
\path{tool_search} first.

The search interface accepts a required natural-language or keyword
\path{query}, an optional category filter in \{\path{single}, \path{multi},
\path{any}\}, and \path{max_results}, which defaults to five and is capped at
five. Retrieval is performed locally over the atomic tool schemas rather than by
an external search service or embedding index. For each tool, the searchable text
contains its name, description, and parameter schema. The query is tokenized and
expanded using aliases for common visual intents and phrases, such as counting,
edge detection, template matching, and image alignment. A weighted lexical score
prioritizes exact or normalized tool-name matches, followed by phrase and token
overlap; queries referring to two or multiple images additionally favor
multi-image tools. Positive-scoring tools are ranked by score, with the tool name
used as a deterministic tie-breaker.

Each returned item contains the tool name, single- or multi-image category, a
short description, required arguments, retrieval score, and complete callable
schema. Valid results are added to the session's active-tool set and remain
available in subsequent turns. The runner rebuilds the callable tool list before
every model request, preserving the default tools and appending all tools
discovered so far. The model also receives a compact textual summary of the newly
activated tools and is informed that their full schemas will be visible on the
next turn.

\begin{revpar}
\noindent\textbf{Retrieval quality.} Using the intents of reference steps as
queries, the gold tool appears among the top-5 results of \path{tool_search} for
70.5\% of steps (top-1: 42.2\%). Queries issued by general-purpose models
retrieve a gold tool in 53--73\% of cases, versus 26\% and 38\% for Thyme and~\mbox{DeepEyesV2}.
\end{revpar}
}

\section{Visual Tool Inventory}
\label{app:visual_tool_inventory}

The Tool and Tool Search protocols draw on 61 visual tools, comprising 41
single-image tools and 20 multi-image tools. Table~\ref{tab:visual_tool_inventory}
organizes the inventory using the tool taxonomy summarized in the main benchmark
statistics. The descriptions reproduce the simplified strings supplied to the
trajectory judge when evaluating IS and SCS; they summarize each operation rather
than its complete callable schema.

\ifdefined\twmiToolSearchFirst \twmiToolSearchDesign \fi
\par\vspace{8pt}

\begingroup
\makeatletter
\patchcmd{\ST@estimate@rowht}{\global\advance\ST@rowht by 1\p@}{}%
  {}{\PackageWarningNoLine{twmi}{could not patch supertabular row height}}
\patchcmd{\ST@cr}{\global\advance\ST@pageleft -0.1\ST@pboxht}{\global\advance\ST@pageleft -0.05\ST@pboxht}%
  {}{\PackageWarningNoLine{twmi}{could not patch supertabular}}
\makeatother
\scriptsize
\setlength{\tabcolsep}{3pt}
\renewcommand{\arraystretch}{1.05}
\tablefirsthead{%
  \toprule
  \textbf{Tool} & \textbf{Simplified Description} \\
  \midrule
}
\tablehead{%
  \multicolumn{2}{@{}l}{\tablename~\thetable\ (continued)} \\
  \toprule
  \textbf{Tool} & \textbf{Simplified Description} \\
  \midrule
}
\tabletail{%
  \midrule
  \multicolumn{2}{r}{\textit{Continued in the next column}} \\
}
\tablelasttail{\bottomrule}
\topcaption{The complete visual tool inventory, grouped by image scope and functional category, together with the simplified descriptions supplied to the trajectory judge.}
\label{tab:visual_tool_inventory}
\begin{supertabular}{@{}>{\raggedright\arraybackslash\baselineskip=7pt\relax}m{0.37\columnwidth}>{\raggedright\arraybackslash\baselineskip=7pt\relax}m{0.57\columnwidth}@{}}
\multicolumn{2}{@{}l}{\textit{Single-Image Tools (41)}} \\*
\midrule
\multicolumn{2}{@{}l}{\textit{Geometric Transformation (7)}} \\*
\path{resize} & Resizes the image to specified dimensions or scale \\
\path{rotate} & Rotates the image by a specified angle \\
\path{translate} & Translates (shifts) the image \\
\path{flip} & Flips the image horizontally or vertically \\
\path{pyramid} & Creates image pyramid (upscale/downscale) \\
\path{crop} & Crops a rectangular region from the image \\
\path{zoom_in} & Zooms into a specified rectangular region of the image with a scale factor \\
\addlinespace[0.25em]
\multicolumn{2}{@{}l}{\textit{Image Enhancement (14)}} \\*
\path{colorspace_gray} & Converts to grayscale \\
\path{colorspace_hsv} & Converts to HSV color space \\
\path{colorspace_lab} & Converts to LAB color space \\
\path{autocontrast} & Applies automatic contrast enhancement \\
\path{blur} & Applies Gaussian blur to reduce noise \\
\path{sharpen} & Sharpens the image to enhance edges \\
\path{threshold} & Applies binary/adaptive thresholding \\
\path{morphology} & Applies morphological operations (erode/dilate/open/close) \\
\path{histogram} & Enhances image contrast using global histogram equalization or CLAHE. \\
\path{denoise} & Applies non-local means denoising \\
\path{inpaint} & Inpaints (fills) masked regions \\
\path{inrange_color} & Filters pixels within a color range (mask) \\
\path{convertscaleabs} & Adjusts brightness/contrast via scale and offset \\
\path{invert} & Inverts the image colors \\
\addlinespace[0.25em]
\multicolumn{2}{@{}l}{\textit{Feature Extraction (13)}} \\*
\path{gradients} & Computes image gradients (Sobel/Laplacian) \\
\path{canny} & Detects edges using the Canny algorithm \\
\path{dft} & Computes DFT / frequency domain analysis \\
\path{template_match} & Finds template within image (single image) \\
\path{hough_lines} & Detects straight lines using Hough transform \\
\path{hough_circles} & Detects circles using Hough transform \\
\path{watershed} & Applies watershed segmentation \\
\path{distance_transform} & Computes distance transform \\
\path{peak_local_max} & Finds local maxima in the image \\
\path{grabcut} & Applies GrabCut foreground segmentation \\
\path{features} & Detects keypoints/features in the image \\
\path{floodfill} & Applies flood fill from a seed point \\
\path{connected_components_with_stats} & Labels connected components with area/centroid stats \\
\addlinespace[0.25em]
\multicolumn{2}{@{}l}{\textit{Pattern Drawing (7)}} \\*
\path{contours} & Finds and draws contours in the image \\
\path{draw_line} & Draws a line between two points \\
\path{contour_area} & Computes contour area \\
\path{arc_length} & Computes contour arc length \\
\path{approx_poly} & Approximates contour as polygon \\
\path{draw_circle} & Draws a circle at a specified location \\
\path{draw_grid} & Draws a grid overlay on the image \\
\addlinespace[0.35em]
\midrule
\multicolumn{2}{@{}l}{\textit{Multi-Image Tools (20)}} \\*
\midrule
\multicolumn{2}{@{}l}{\textit{Pixel-Level Arithmetic (8)}} \\*
\path{multi_arithmetic} & Performs arithmetic operations between images \\
\path{multi_absdiff} & Computes absolute difference between two images \\
\path{multi_reduce} & Reduces multiple images (mean/max/min) \\
\path{multi_bitwise} & Performs bitwise operations between images \\
\path{multi_copyto} & Copies masked region from one image to another \\
\path{multi_addweighted} & Blends two images with specified weights \\
\path{multi_blendlinear} & Blends images linearly with a mask \\
\path{multi_seamless_clone} & Seamlessly clones a region from one image to another \\
\addlinespace[0.25em]
\multicolumn{2}{@{}l}{\textit{Stitching and Registration (6)}} \\*
\path{multi_concat} & Concatenates multiple images side by side or vertically \\
\path{multi_find_homography} & Finds homography transformation between images \\
\path{multi_estimate_affine} & Estimates affine transformation between images \\
\path{multi_ecc_align} & Aligns images using ECC algorithm \\
\path{multi_phase_correlate} & Computes phase correlation between images \\
\path{multi_stitcher} & Stitches multiple images into a panorama \\
\addlinespace[0.25em]
\multicolumn{2}{@{}l}{\textit{Motion and Temporal Analysis (2)}} \\*
\path{multi_optical_flow} & Computes optical flow between two images \\
\path{multi_background_subtraction} & Subtracts background between frames \\
\addlinespace[0.25em]
\multicolumn{2}{@{}l}{\textit{Feature and Template Matching (4)}} \\*
\path{multi_template_match} & Finds a template image within a larger image \\
\path{multi_feature_describe} & Detects keypoints and computes local feature descriptors. \\
\path{multi_descriptor_match} & Matches descriptors between images \\
\path{multi_stereo_disparity} & Computes stereo disparity map \\
\end{supertabular}
\endgroup

\ifdefined\twmiToolSearchFirst\else \twmiToolSearchDesign \fi
\section{Error Taxonomy}
\label{app:error_taxonomy}

To make the Tool-protocol failure analysis in the main paper reproducible, we
define the eight dominant error types used by the error-analysis judge. Each
candidate failed trajectory is examined together with the question, gold answer,
expert reference trace, complete tool-use history, and all original and generated
images. The judge assigns exactly one label corresponding to the earliest or most
consequential bottleneck that prevents the trajectory from reaching the correct~answer.

\Needspace{1.45in}
\begin{enumerate}
    \item \textbf{Perfunctory Tool Use.} The model makes only token or irrelevant
    calls, such as querying image dimensions or applying a single arbitrary
    operation, and then answers without performing the visual processing actually
    required by the task. The resulting behavior is effectively passive guessing
    despite the mandatory-tool-use setting.

    \item \textbf{Wrong-Image / Cross-Image Confusion.} The model operates on the
    wrong image, confuses the provenance of a visual cue, mismatches evidence across
    images, or ignores an image necessary for solving the task. This category
    captures failures specific to coordinating evidence and operations in the
    multi-image setting.

    \item \textbf{Unfaithful Visual Tool Use.} The model invokes an appropriate
    type of visual tool, but the resulting artifact does not faithfully expose the
    required evidence. Typical cases include cropping the wrong region, applying
    an incorrect zoom, rotation, or flip, enhancing an image into unreadability,
    or performing an unsuitable concatenation or alignment.

    \item \textbf{Tool Misexecution.} The intended visual operation fails at the
    interface or execution level rather than because of the underlying reasoning.
    Examples include invalid arguments, runtime errors, empty or failed outputs,
    malformed code, and missing output files.

    \item \textbf{Overthinking Collapse.} The necessary evidence is already
    available or readily obtainable, but the model enters a redundant exploration
    loop. Repeated near-duplicate transformations, unnecessary re-verification,
    and excessive trial and error consume the interaction budget or derail the
    final answer.

    \item \textbf{Perception Deficit.} The relevant evidence is visible in a
    faithful intermediate image, or is already sufficiently clear in the original
    input, but the model still misreads it. Examples include incorrect text
    recognition, object identification, or counting.

    \item \textbf{Reasoning Error.} The model correctly perceives the relevant
    evidence but fails when converting it into the answer, for example through an
    arithmetic mistake, faulty logic, or incorrect multi-step aggregation across
    images.

    \item \textbf{Others.} The failure does not fit the preceding categories, or
    no single dominant bottleneck can be identified. This category includes cases
    such as incomplete answers, premature termination, and output-format failures.
\end{enumerate}

\noindent\textbf{Annotation rule.}
When multiple problems occur in the same trajectory, we assign the label of the
earliest or most consequential bottleneck. For example, a trajectory that crops
the wrong region and subsequently reasons incorrectly is labeled as Unfaithful
Visual Tool Use, whereas a trajectory that faithfully exposes the target evidence
but misreads it is labeled as Perception Deficit. The expert trace represents one
valid strategy rather than a mandatory operation sequence, so a different but
successful approach is not treated as an error.

\noindent\textbf{False-negative safeguard.}
The auxiliary label \texttt{not\_an\_error} is used only when the model's final
answer is in fact correct or semantically acceptable and the initial incorrect
verdict is attributable to exact-string or formatting mismatch. It is not included
among the eight failure categories reported in the error distribution.
\definecolor{twmiNavy}{HTML}{0F172A}
\definecolor{twmiBlue}{HTML}{1D4ED8}
\definecolor{twmiSlate}{HTML}{475569}
\definecolor{twmiLine}{HTML}{CBD5E1}
\definecolor{twmiPanel}{HTML}{F8FAFC}

\newbox\twmiHeadBox

\newcommand{\twmiPlainField}[2]{%
  \noindent\textbf{\color{twmiBlue}#1}\quad #2\par
}

\newcommand{\twmiIntroField}[2]{%
  \noindent\textbf{\color{black}#1}\quad #2\par
}

\newcommand{\twmiQuestionPanel}[2]{%
  \par\noindent
  \begingroup
  \setlength{\fboxsep}{5pt}%
  \fcolorbox{twmiLine}{twmiPanel}{%
    \parbox{\dimexpr\linewidth-2\fboxsep-2\fboxrule\relax}{%
      \twmiPlainField{Question}{#1}
      \vspace{2pt}
      \twmiPlainField{Gold Answer}{#2}
    }%
  }%
  \endgroup
  \par\vspace{8pt}%
}

\newcommand{\twmiMetaField}[2]{%
  \ifnum\pdfstrcmp{#1}{Image Dependency}=0
    \gdef\twmiPendingImageDependency{#2}%
  \else
    \gdef\twmiPendingDifficulty{#2}%
  \fi
}

\newcommand{\twmiField}[2]{%
  \ifnum\pdfstrcmp{#1}{Question}=0
    \gdef\twmiPendingQuestion{#2}%
  \else\ifnum\pdfstrcmp{#1}{Answer}=0
    \vspace{-6pt}%
    \par\egroup
    \box\twmiHeadBox
    \penalty\twmiSplitPenalty
    \twmiQuestionPanel{\twmiPendingQuestion}{#2}%
    \setbox\twmiHeadBox\vbox{%
      \twmiIntroField{Image Dependency}{\twmiPendingImageDependency}%
      \vspace{8pt}%
      \twmiIntroField{Difficulty}{\twmiPendingDifficulty}%
    }%
    \box\twmiHeadBox\par
  \else
    \twmiNeed{4\baselineskip}%
    \twmiPlainField{#1}{#2}%
  \fi\fi
}

\newcommand{\twmiOmissionNote}[1]{%
  \par\smallskip
  \noindent\centering{\color{twmiSlate}\textit{#1}}\par
}

\newcommand{\twmiImage}[3]{%
  \begin{minipage}[t]{#1}
    \vspace{0pt}\centering
    \begingroup
    \setlength{\fboxsep}{2pt}%
    \fcolorbox{twmiLine}{white}{%
      \includegraphics[width=\twmiImgScale\dimexpr\linewidth-2\fboxsep-2\fboxrule\relax,
                       height=\twmiImgScale\dimexpr#2\relax,keepaspectratio]{#3}%
    }%
    \endgroup
  \end{minipage}%
}

\newenvironment{twmiExampleCard}{%
  \par\smallskip\noindent
  \gdef\twmiPendingQuestion{}%
  \gdef\twmiPendingImageDependency{}%
  \gdef\twmiPendingDifficulty{}%
  \nopagebreak[4]
  {\color{twmiLine}\hrule height 0.6pt}
  \nopagebreak[4]\vspace{6pt}
  \setbox\twmiHeadBox\vbox\bgroup
}{%
  \par\nobreak\vspace{2pt}
  \nobreak{\color{twmiLine}\hrule height 0.6pt}
  \par\medskip
}

\newenvironment{twmiExampleBlock}{%
  \par\noindent
}{%
  \par\smallskip
}

\makeatletter
\edef\twmiSavedBreakParams{%
  \topskip=\the\topskip\relax \@secpenalty=\the\@secpenalty\relax
  \@beginparpenalty=\the\@beginparpenalty\relax \@endparpenalty=\the\@endparpenalty\relax
  \@itempenalty=\the\@itempenalty\relax}
\raggedbottom
\topskip=\dimexpr\topskip\relax plus 2.5in\relax
\@secpenalty=\z@ \@beginparpenalty=\z@ \@endparpenalty=\z@ \@itempenalty=\z@
\newcommand{\twmiNeed}[1]{%
  \par\penalty\z@
  \begingroup
    \dimen@ii\pagegoal \advance\dimen@ii-\pagetotal
    \ifdim\dimexpr#1\relax>\dimen@ii
      \ifdim\dimen@ii>\z@ \vfil \fi
      \break
    \fi
  \endgroup}
\newcommand{\twmiFitMin}{0.6}
\newcommand{\twmiImgScale}{1}
\newbox\twmiImgBlock
\newdimen\twmiBlockFull \newdimen\twmiBlockImg \newdimen\twmiBlockAvail
\newcommand{\twmiImages}[2][0pt]{%
  \def\twmiImgScale{1}%
  \setbox\twmiImgBlock\vbox{#2}%
  \ifdim\pagegoal<\maxdimen
    \twmiBlockAvail\dimexpr\pagegoal-\pagetotal-\pagedepth-#1-2pt\relax
    \twmiBlockFull\dimexpr\ht\twmiImgBlock+\dp\twmiImgBlock\relax
    \ifdim\twmiBlockFull>\twmiBlockAvail
      \def\twmiImgScale{0.5}%
      \setbox\twmiImgBlock\vbox{#2}%
      \twmiBlockImg\dimexpr2\twmiBlockFull-2\ht\twmiImgBlock-2\dp\twmiImgBlock\relax
      \advance\twmiBlockAvail-\dimexpr\twmiBlockFull-\twmiBlockImg\relax
      \def\twmiImgScale{1}%
      \ifdim\twmiBlockImg>\z@
        \ifdim\twmiBlockAvail<\twmiFitMin\twmiBlockImg\else
          \edef\twmiImgScale{\strip@pt\dimexpr1pt*\number\twmiBlockAvail/\number\twmiBlockImg\relax}%
        \fi
      \fi
      \setbox\twmiImgBlock\vbox{#2}%
    \fi
  \fi
  \box\twmiImgBlock
  \def\twmiImgScale{1}%
}
\makeatother
\newcommand{\twmiSplitPenalty}{0}
\section{More Examples by Task Category}
\label{app:representative_examples}

This section presents two representative examples for each \textsc{TWMI-Bench} task
category.  Every card includes the complete visual input, question and reference
answer, image dependency, difficulty, expert reference trace, and annotation~note.

\begin{twmiExampleBlock}
\subsection{Focusing}
\label{app:example_focusing}

\begin{twmiExampleCard}
  \twmiImages[12pt]{%
  \noindent\begin{minipage}{\linewidth}
  \noindent
  \twmiImage{0.49\linewidth}{2.05in}{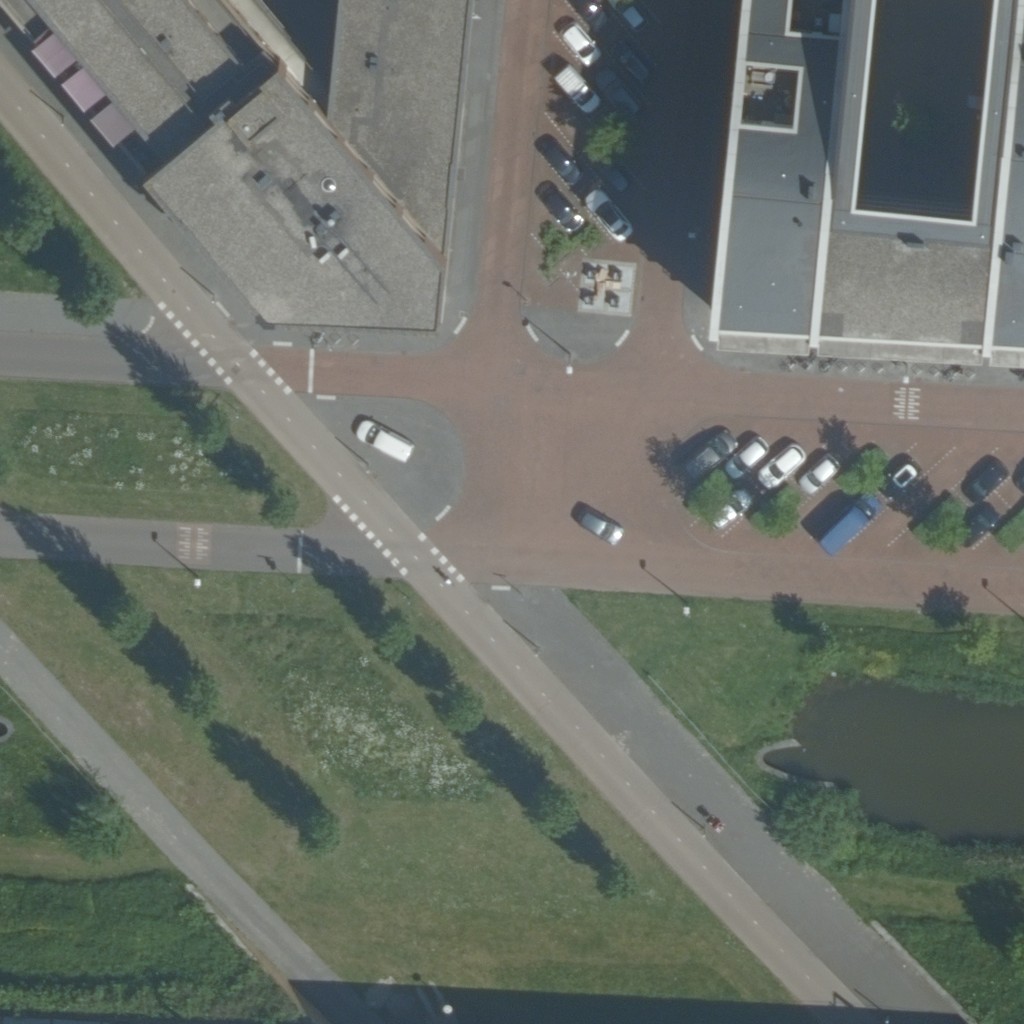}
  \hfill
  \twmiImage{0.49\linewidth}{2.05in}{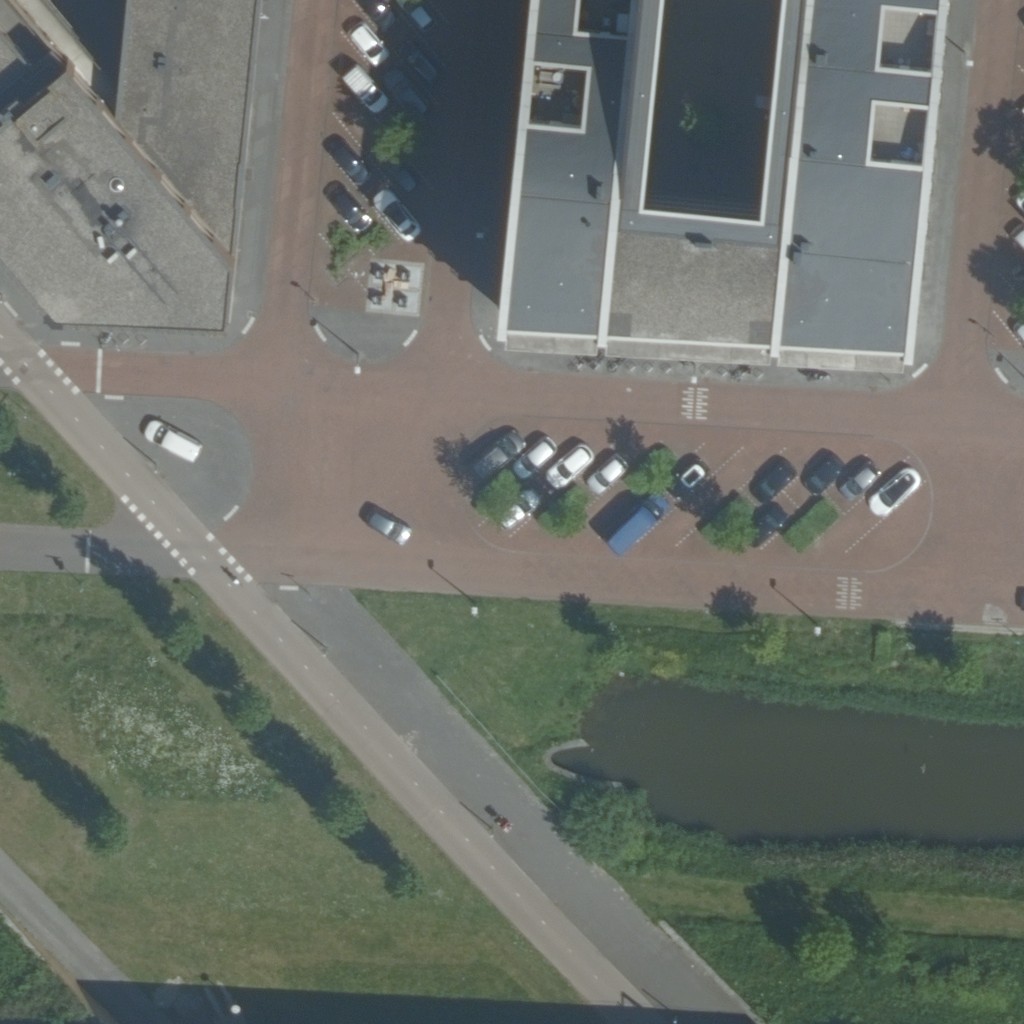}
  \par\smallskip
  \noindent\hfill Image 1\hfill\hfill Image 2\hfill\mbox{}\par
  \end{minipage}}

  \vspace{6pt}
  \twmiMetaField{Image Dependency}{Strong}
  \twmiMetaField{Difficulty}{Easy}
  \vspace{6pt}
  \twmiField{Question}{These are two spatially overlapping images. Which option
  is closest to the ratio of the overlapping area to \rev{the area of either
  image}? \quad A. 75\% \quad B. 79\% \quad C. 83\% \quad D. 86\%}
  \twmiField{Answer}{B}

  \vspace{8pt}
  \twmiField{Reference Trace}{}
  \begin{enumerate}
    \setlength{\itemsep}{2pt}
    \setlength{\topsep}{2pt}
    \item \texttt{multi\_phase\_correlate}: estimate the global translation
          between the slightly offset aerial views.
    \item \texttt{translate}: align one image to the coordinate system of the
          other so that buildings, roads, and parking spaces~\mbox{coincide}.
    \item \texttt{multi\_absdiff}: difference the registered images, turning
          overlap estimation into an area comparison between low- and
          high-response pixels.
  \end{enumerate}
  \twmiField{Note}{The three operations have a fixed order: estimate the shift,
  align the images, then compute their difference. A grid is unnecessary. If
  brightness drift leaves extensive false differences, threshold the difference
  image and use component statistics to quantify the bright and dark areas more
  precisely.}
\end{twmiExampleCard}

\begin{twmiExampleCard}
  \twmiImages[12pt]{%
  \noindent\begin{minipage}{\linewidth}
  \noindent
  \twmiImage{0.49\linewidth}{1.55in}{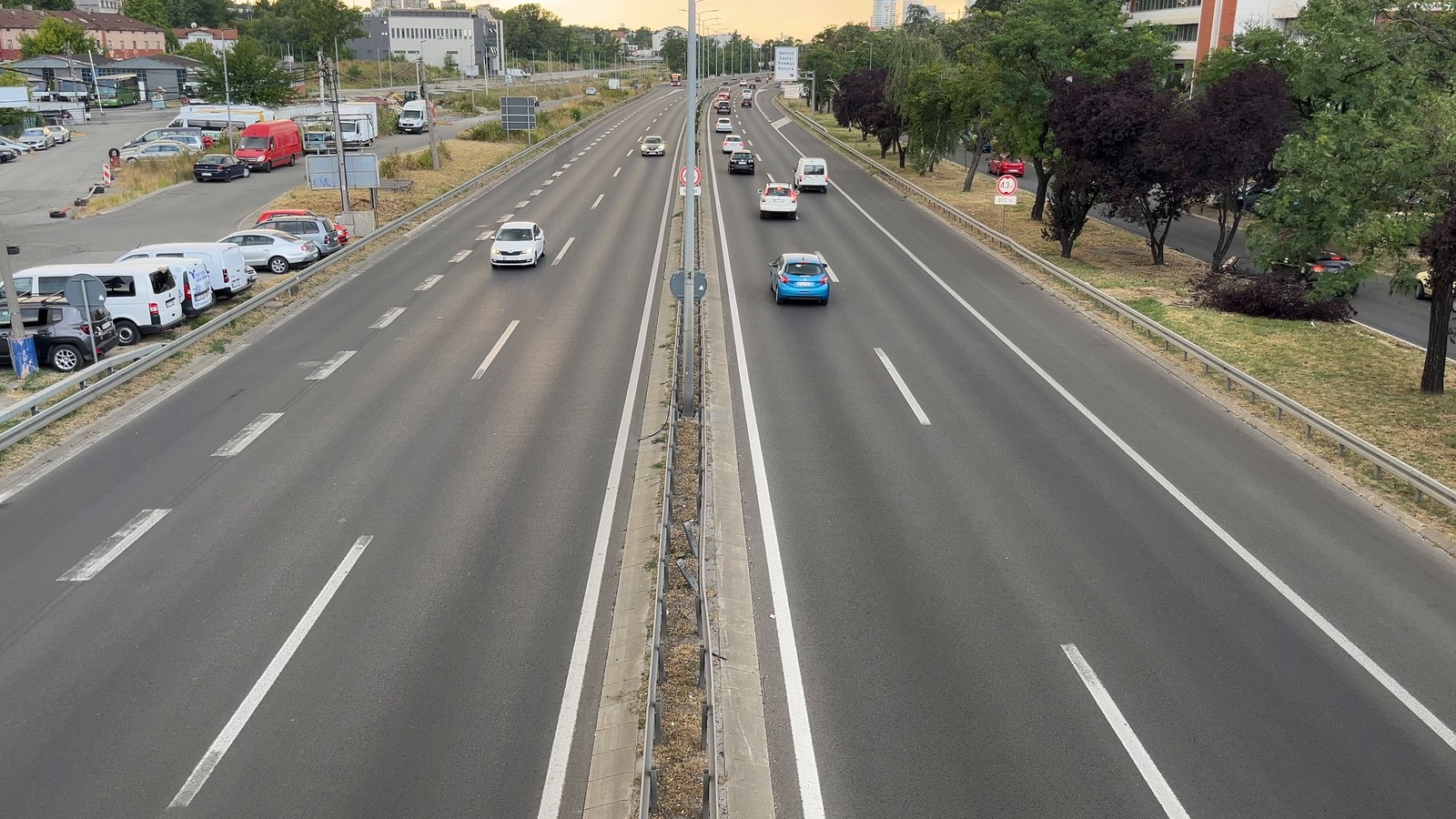}
  \hfill
  \twmiImage{0.49\linewidth}{1.55in}{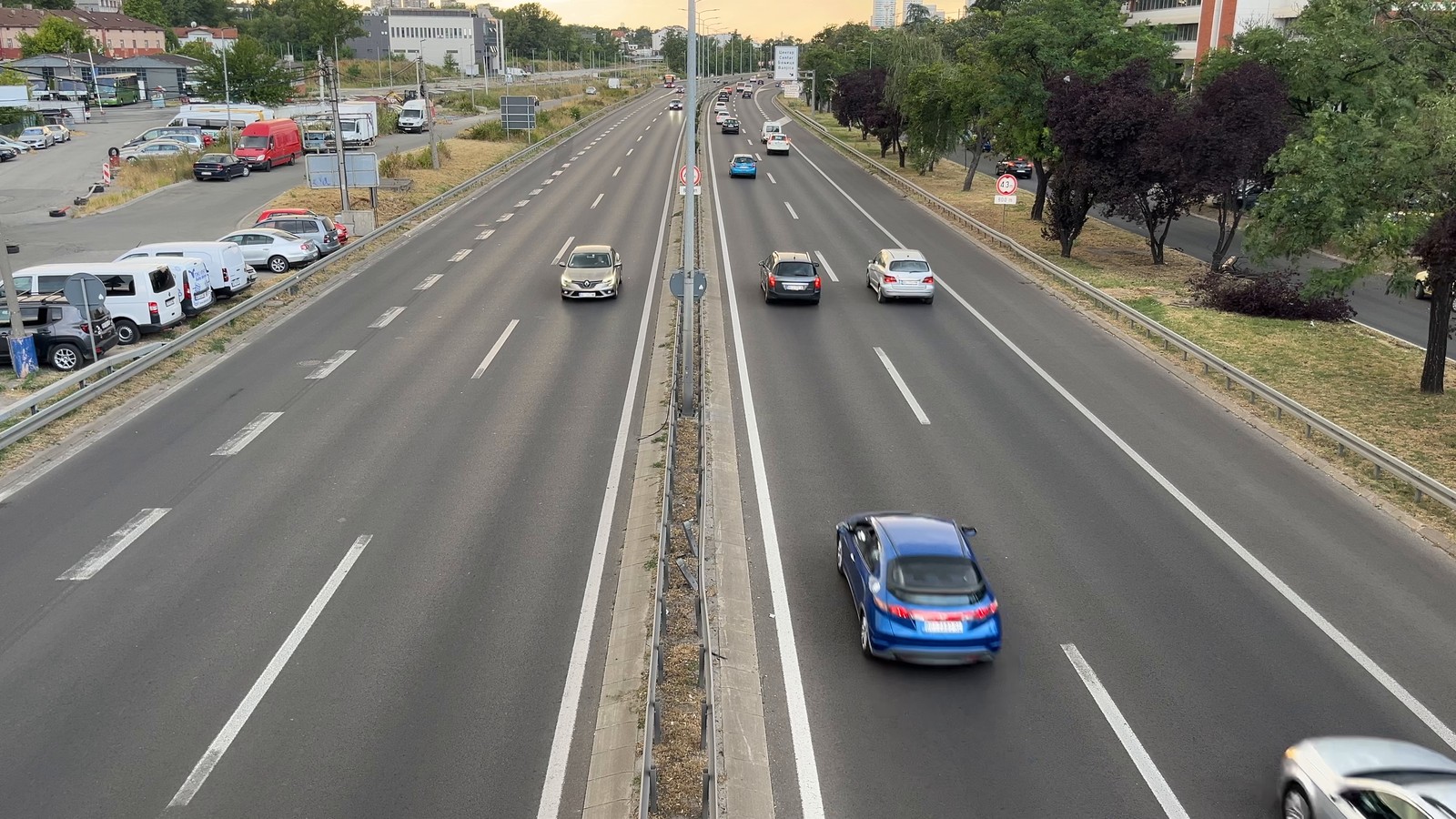}
  \par\smallskip
  \noindent\hfill Image 1\hfill\hfill Image 2\hfill\mbox{}\par
  \end{minipage}}

  \vspace{6pt}
  \twmiMetaField{Image Dependency}{Strong}
  \twmiMetaField{Difficulty}{Medium}
  \vspace{6pt}
  \twmiField{Question}{These are two temporally consecutive images. Compared
  with Image~1, how many cars have newly entered the frame on the main road in
  Image~2?}
  \twmiField{Answer}{4}

  \vspace{8pt}
  \twmiField{Reference Trace}{}
  \begin{enumerate}
    \setlength{\itemsep}{2pt}
    \setlength{\topsep}{2pt}
    \item \texttt{multi\_absdiff}: compute the absolute difference between the
          aligned consecutive frames to highlight regions where vehicle
          positions have changed.
    \item \texttt{crop}: crop high-response regions near the entrances to the
          main road and inspect them against the original images to identify
          vehicles present in Image~2 but absent from Image~1.
  \end{enumerate}
  \twmiField{Note}{The two operations should be performed in order. After
  cropping, visual verification against the original images is still required.
  \texttt{crop} may be replaced with \texttt{zoom\_in}.}
\end{twmiExampleCard}
\end{twmiExampleBlock}

\twmiNeed{1.6in}
\begin{twmiExampleBlock}
\subsection{Anti-Interference}
\label{app:example_anti_interference}

\begin{twmiExampleCard}
  \twmiImages[12pt]{%
  \noindent\begin{minipage}{\linewidth}
  \noindent
  \twmiImage{0.49\linewidth}{2.25in}{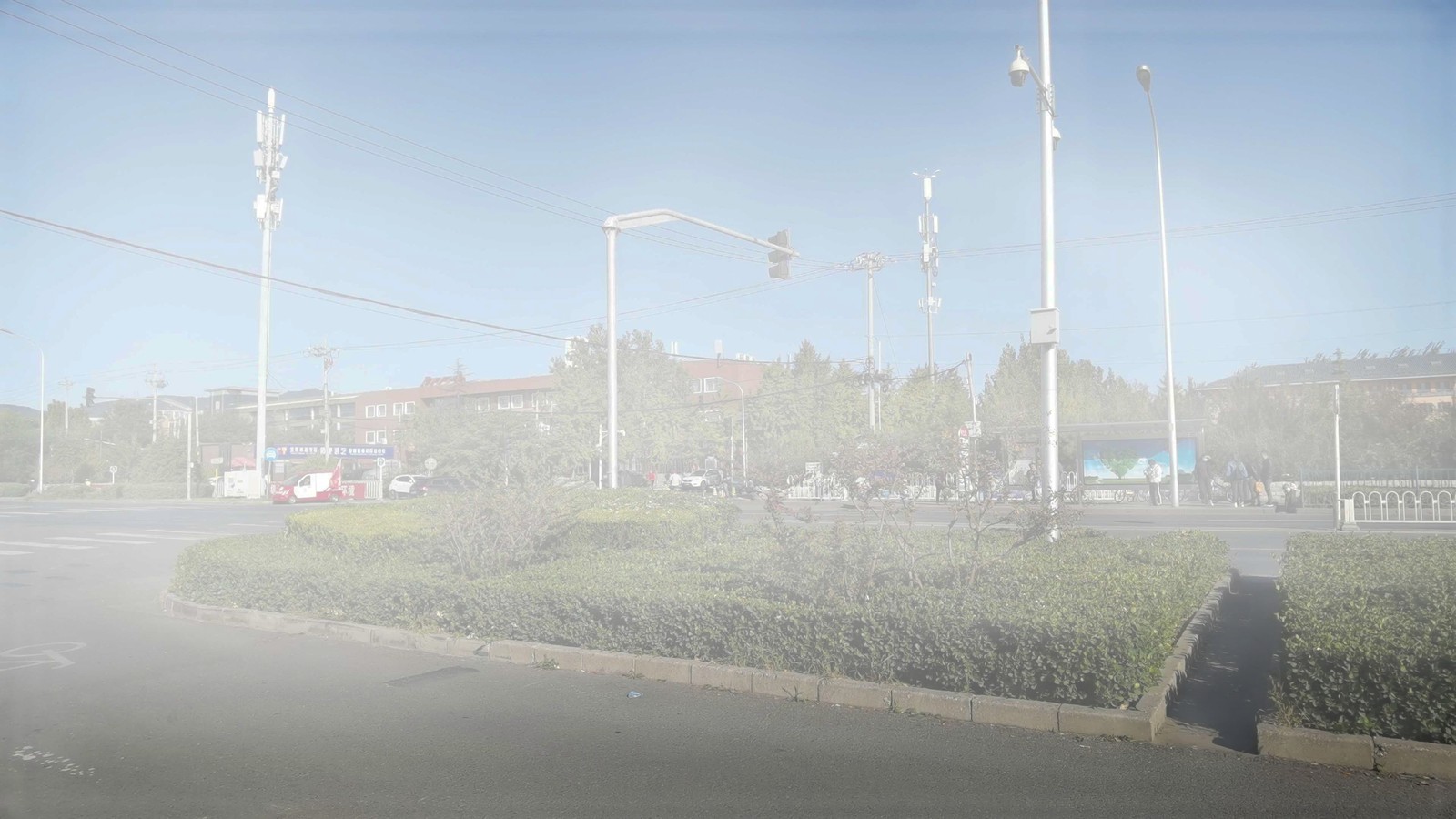}
  \hfill
  \twmiImage{0.49\linewidth}{2.25in}{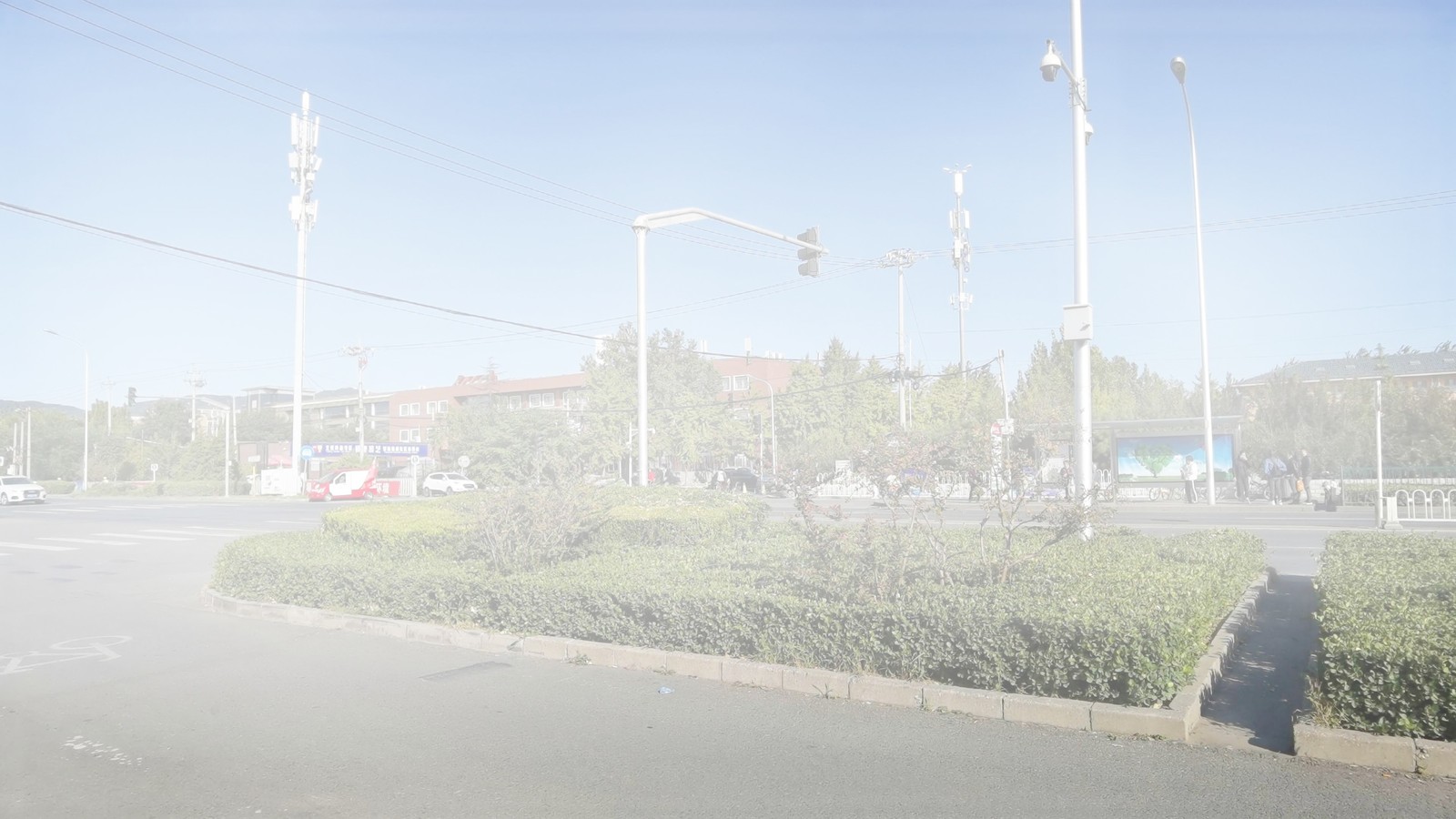}
  \par\smallskip\nopagebreak[4]
  \noindent\hfill Image 1\hfill\hfill Image 2\hfill\mbox{}\par
  \end{minipage}}

  \vspace{6pt}
  \twmiMetaField{Image Dependency}{Strong}
  \twmiMetaField{Difficulty}{Easy}
  \vspace{6pt}
  \twmiField{Question}{These are two temporally consecutive images taken at the
  same location. What color is the vehicle that newly entered the frame?}
  \twmiField{Answer}{white}

  \vspace{8pt}
  \twmiField{Reference Trace}{}
  \begin{enumerate}
    \setlength{\itemsep}{2pt}
    \setlength{\topsep}{2pt}
    \item \texttt{convertscaleabs}: use consistent parameters to adjust the
          brightness and contrast of both images so that vehicle contours and
          body colors are clearer under haze.
    \item \texttt{multi\_absdiff}: difference the processed consecutive frames
          to localize the vehicle region newly appearing in Image~2.
    \item \texttt{zoom\_in}: enlarge the localized vehicle region to identify
          its body color.
  \end{enumerate}
  \twmiField{Note}{The three operations should be performed in order. After
  zooming in, visual verification against the original Image~2 is still
  required. \texttt{zoom\_in} may be replaced with \texttt{crop}.}
\end{twmiExampleCard}

\begin{twmiExampleCard}
  \twmiImages[12pt]{%
  \noindent\begin{minipage}{\linewidth}
  \noindent
  \twmiImage{0.49\linewidth}{1.55in}{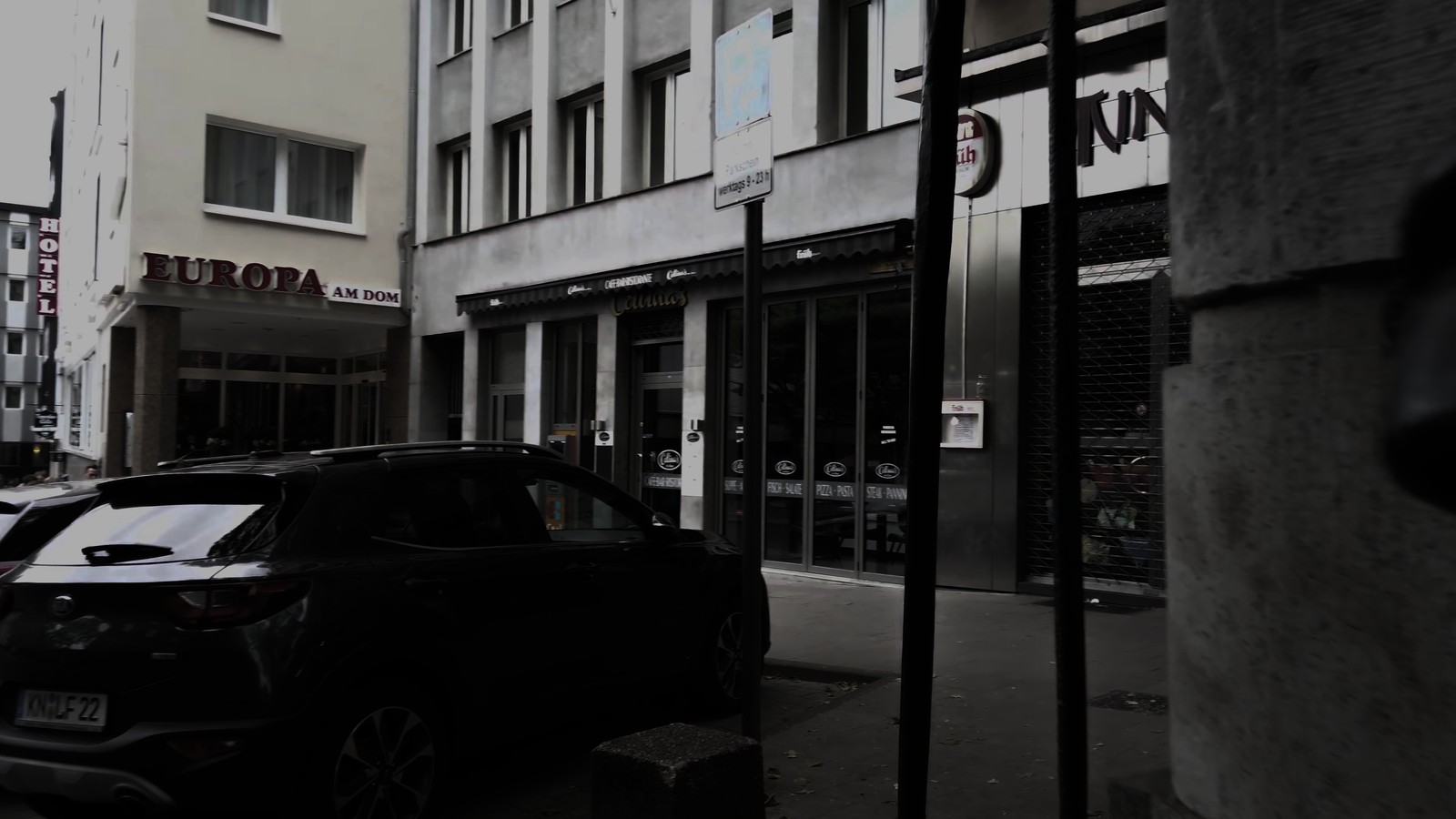}
  \hfill
  \twmiImage{0.49\linewidth}{1.55in}{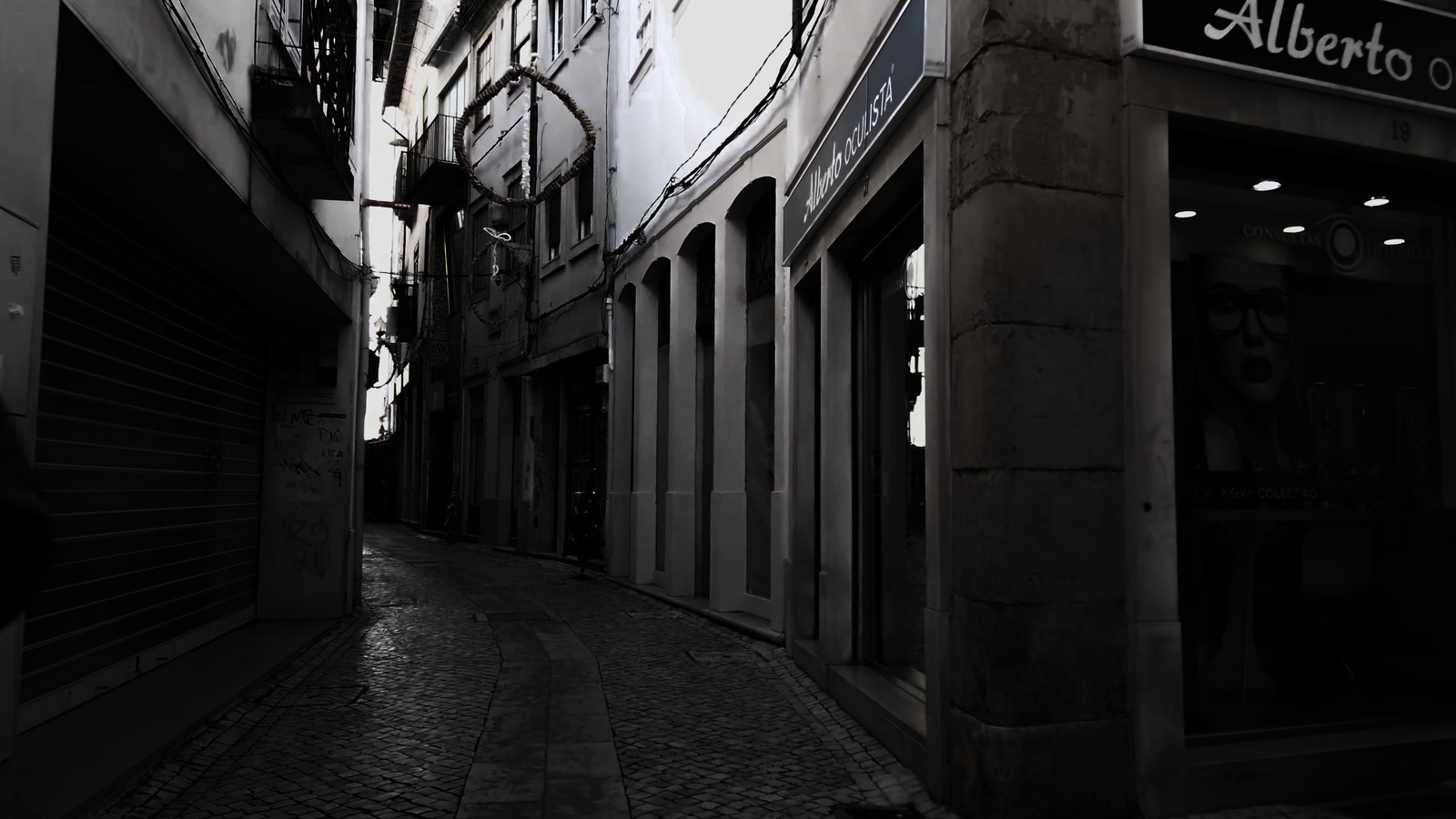}
  \par\smallskip
  \noindent\hfill Image 1\hfill\hfill Image 2\hfill\mbox{}\par
  \end{minipage}}

  \vspace{6pt}
  \twmiMetaField{Image Dependency}{Weak}
  \twmiMetaField{Difficulty}{Hard}
  \vspace{6pt}
  \twmiField{Question}{Which of the following options is absent from both
  images? \quad A. Pedestrian \quad B. Arrow on the wall \quad C. Wires
  \quad D. Graffiti}
  \twmiField{Answer}{B}

  \vspace{8pt}
  \twmiField{Reference Trace}{}
  \begin{enumerate}
    \setlength{\itemsep}{2pt}
    \setlength{\topsep}{2pt}
    \item \texttt{convertscaleabs}: adjust the brightness and contrast of each
          image so that candidate objects in dark regions become clearer.
    \item \texttt{zoom\_in}: enlarge the likely location of each candidate so
          that its outline can be identified reliably.
  \end{enumerate}
  \twmiField{Note}{Within each image, the two operations are recommended to be
  performed in order. The two images can be processed independently and in
  either order. \texttt{zoom\_in} may be replaced with \texttt{crop}.}
\end{twmiExampleCard}
\end{twmiExampleBlock}

\begin{twmiExampleBlock}
\subsection{Counting}
\label{app:example_counting}

\begin{twmiExampleCard}
  \twmiImages[12pt]{%
  \noindent\begin{minipage}{\linewidth}
  \noindent
  \twmiImage{0.49\linewidth}{2.45in}{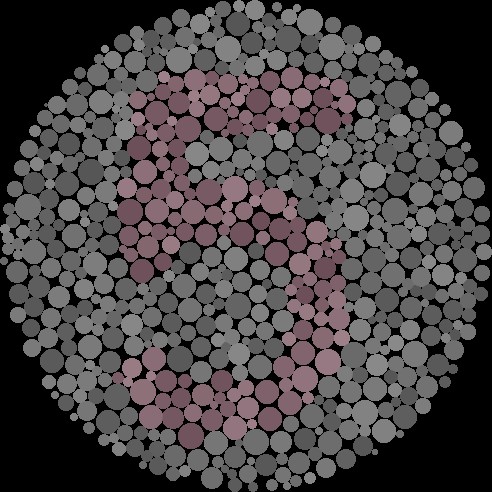}
  \hfill
  \twmiImage{0.49\linewidth}{2.45in}{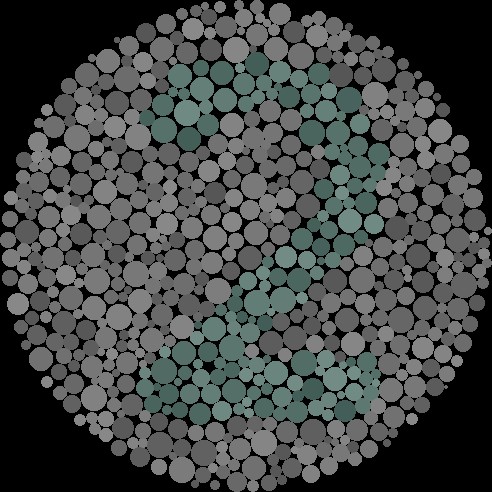}
  \par\smallskip\nopagebreak[4]
  \noindent\hfill Image 1\hfill\hfill Image 2\hfill\mbox{}\par
  \end{minipage}}

  \vspace{6pt}
  \twmiMetaField{Image Dependency}{Weak}
  \twmiMetaField{Difficulty}{Hard}
  \vspace{6pt}
  \twmiField{Question}{Let $x$ be the actual number shown in the first color
  blindness test image, and let $q$ be the number of circles that form the
  visible number in the second color blindness test image. What is $x + q$?}
  \twmiField{Answer}{152}

  \vspace{8pt}
  \twmiField{Reference Trace}{}
  \begin{enumerate}
    \setlength{\itemsep}{2pt}
    \setlength{\topsep}{2pt}
    \item \texttt{inrange\_color}: use an HSV range to isolate the target-color
          circles that form the number in Image~2.
    \item \texttt{distance\_transform}: construct a distance field whose maxima
          lie near the circle centers.
    \item \texttt{peak\_local\_max}: detect one seed near each circle center.
    \item \texttt{watershed}: segment touching circles from the detected seeds
          and count the resulting instances.
  \end{enumerate}
  \twmiField{Note}{Only Image~2 requires instance counting; the value in Image~1
  can be read directly. The four operations have a fixed order. The HSV range
  should match the target color, and \texttt{min\_distance} should approximate
  the minimum circle~radius.}
\end{twmiExampleCard}

\begin{twmiExampleCard}
  \twmiImages[12pt]{%
  \noindent\begin{minipage}{\linewidth}
  \noindent
  \twmiImage{0.49\linewidth}{2.05in}{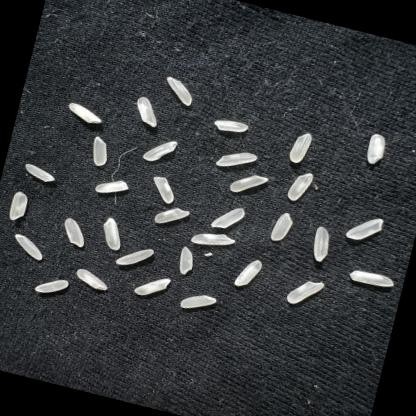}
  \hfill
  \twmiImage{0.49\linewidth}{2.05in}{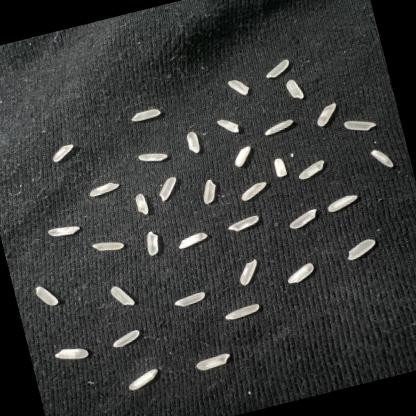}
  \par\smallskip
  \noindent\hfill Image 1\hfill\hfill Image 2\hfill\mbox{}\par
  \end{minipage}}

  \vspace{6pt}
  \twmiMetaField{Image Dependency}{Weak}
  \twmiMetaField{Difficulty}{Medium}
  \vspace{6pt}
  \twmiField{Question}{Observe these two groups of images. What is the sum of
  the numbers of rice grains in the two images?}
  \twmiField{Answer}{71}

  \vspace{8pt}
  \twmiField{Reference Trace}{}
  \begin{enumerate}
    \setlength{\itemsep}{2pt}
    \setlength{\topsep}{2pt}
    \item \texttt{inrange\_color}: threshold high-brightness white pixels to
          separate the rice grains from the dark tablecloth in each image.
    \item \texttt{morphology}: apply opening when necessary to separate grains
          that remain connected in the mask.
    \item \texttt{connected\_components\_with\_stats}: count the grain
          components in both masks and sum the two counts.
  \end{enumerate}
  \twmiField{Note}{The two images are independent and may be processed in either
  order.}
\end{twmiExampleCard}
\end{twmiExampleBlock}

\begin{twmiExampleBlock}
\subsection{Shape \& Color}
\label{app:example_shape_color}

\begin{twmiExampleCard}
  \twmiImages[12pt]{%
  \noindent\begin{minipage}{\linewidth}
  \noindent
  \twmiImage{0.28\linewidth}{2.05in}{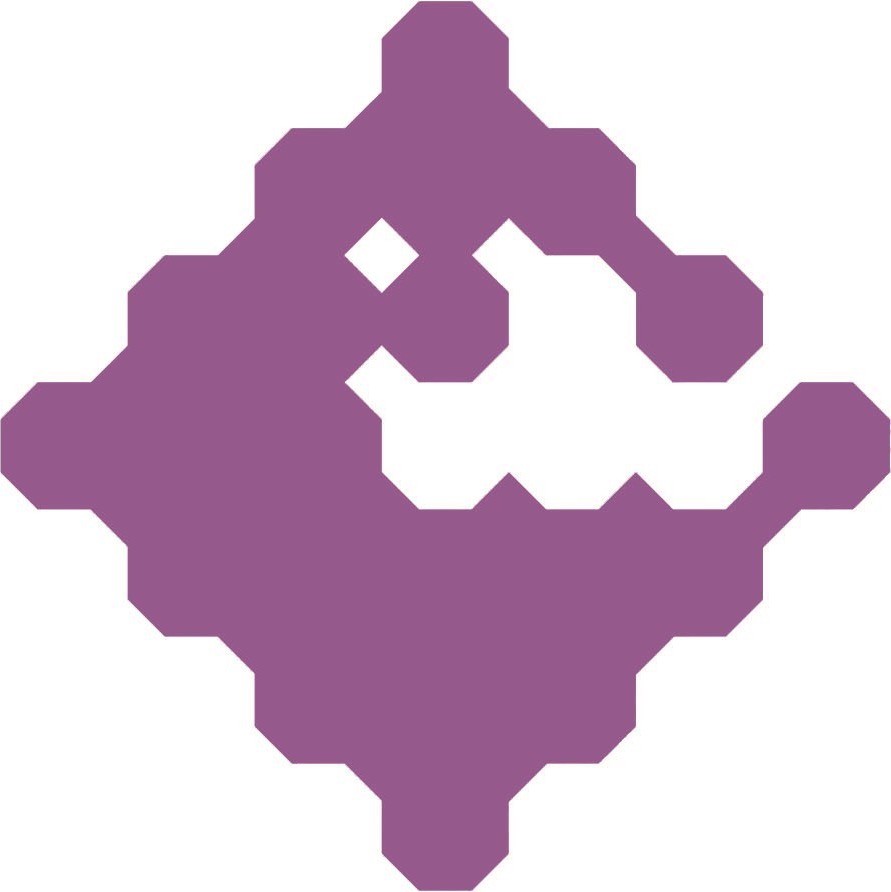}
  \hfill
  \twmiImage{0.225\linewidth}{2.05in}{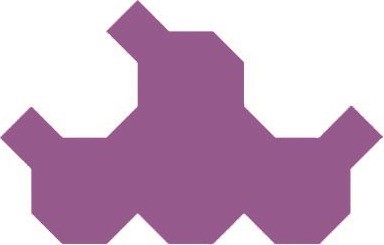}
  \hfill
  \twmiImage{0.225\linewidth}{2.05in}{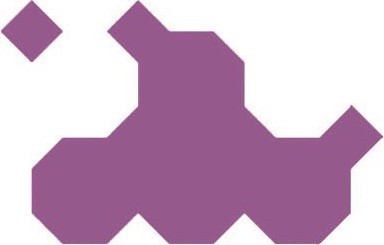}
  \hfill
  \twmiImage{0.225\linewidth}{2.05in}{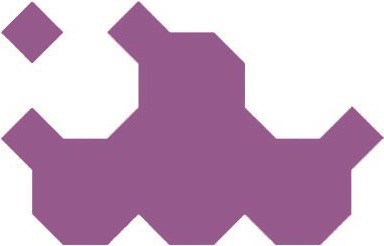}
  \par\smallskip\nopagebreak[4]
  \noindent\makebox[0.28\linewidth][c]{Image 1}\hfill
  \makebox[0.225\linewidth][c]{Image 2}\hfill
  \makebox[0.225\linewidth][c]{Image 3}\hfill
  \makebox[0.225\linewidth][c]{Image 4}\par
  \end{minipage}}

  \vspace{6pt}
  \twmiMetaField{Image Dependency}{Strong}
  \twmiMetaField{Difficulty}{Medium}
  \vspace{6pt}
  \twmiField{Question}{Please identify which of the following options shows the
  missing part in Image~1? \quad A. Image~2 \quad B. Image~3 \quad C. Image~4}
  \twmiField{Answer}{C}

  \vspace{8pt}
  \twmiField{Reference Trace}{}
  \begin{enumerate}
    \setlength{\itemsep}{2pt}
    \setlength{\topsep}{2pt}
    \item \texttt{multi\_find\_homography}: align Image~2 with the missing region
          in Image~1 and inspect boundary~\mbox{agreement}.
    \item \texttt{multi\_find\_homography}: repeat the alignment for Image~3.
    \item \texttt{multi\_find\_homography}: repeat the alignment for Image~4.
  \end{enumerate}
  \twmiField{Note}{The three candidate alignments may be evaluated in any order.
  A more explicit localization chain can extract the Image~1 silhouette, invert
  it to obtain the missing-region mask, extract each candidate mask, localize it
  by template matching, and finally align it by homography. The best boundary
  and shape overlap determines the answer.}
\end{twmiExampleCard}

\begin{twmiExampleCard}
  \twmiImages[12pt]{%
  \noindent\begin{minipage}{\linewidth}
  \noindent
  \twmiImage{0.49\linewidth}{2.55in}{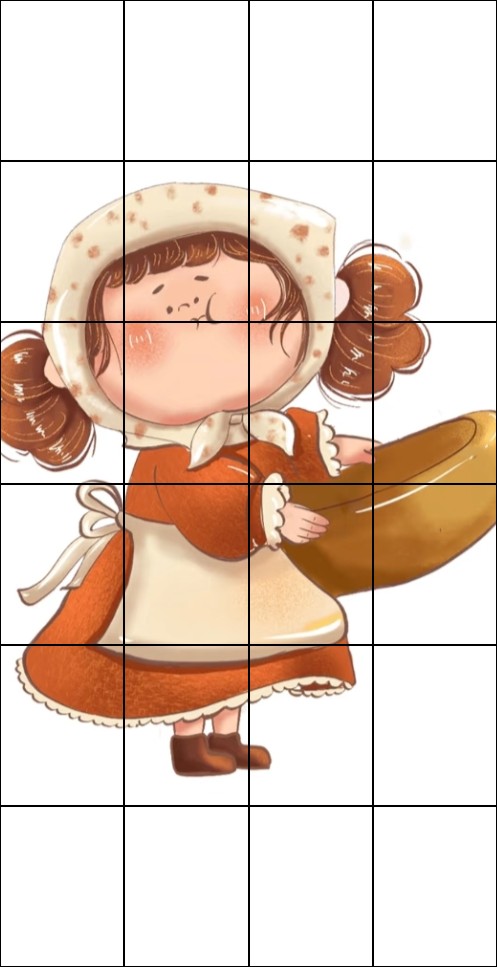}
  \hfill
  \twmiImage{0.49\linewidth}{2.55in}{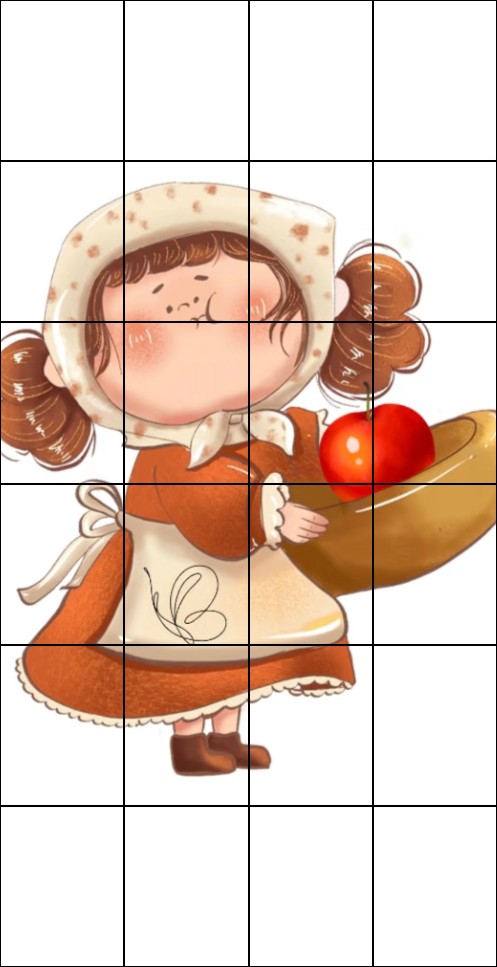}
  \par\smallskip
  \noindent\hfill Image 1\hfill\hfill Image 2\hfill\mbox{}\par
  \end{minipage}}

  \vspace{6pt}
  \twmiMetaField{Image Dependency}{Strong}
  \twmiMetaField{Difficulty}{Medium}
  \vspace{6pt}
  \twmiField{Question}{Find the grid cells where Image~1 and Image~2 differ.
  For each grid cell, answer with only two numbers: the row number and the
  column number (indexing starts from 1), separated by a comma. Separate
  multiple grid cells with semicolons.}
  \twmiField{Answer}{3,3; 3,4; 4,2; 4,3; 4,4}

  \vspace{8pt}
  \twmiField{Reference Trace}{}
  \begin{enumerate}
    \setlength{\itemsep}{2pt}
    \setlength{\topsep}{2pt}
    \item \texttt{multi\_absdiff}: difference Images~1 and~2 to expose every
          grid cell whose contents changed.
  \end{enumerate}
  \twmiField{Note}{Direct differencing is sufficient. An optional grid overlay
  can make the row and column indices easier to read.}
\end{twmiExampleCard}
\end{twmiExampleBlock}

\begin{twmiExampleBlock}
\subsection{Chart}
\label{app:example_chart}

\begin{twmiExampleCard}
  \twmiImages[12pt]{%
  \noindent\begin{minipage}{\linewidth}
  \noindent
  \twmiImage{0.49\linewidth}{2.55in}{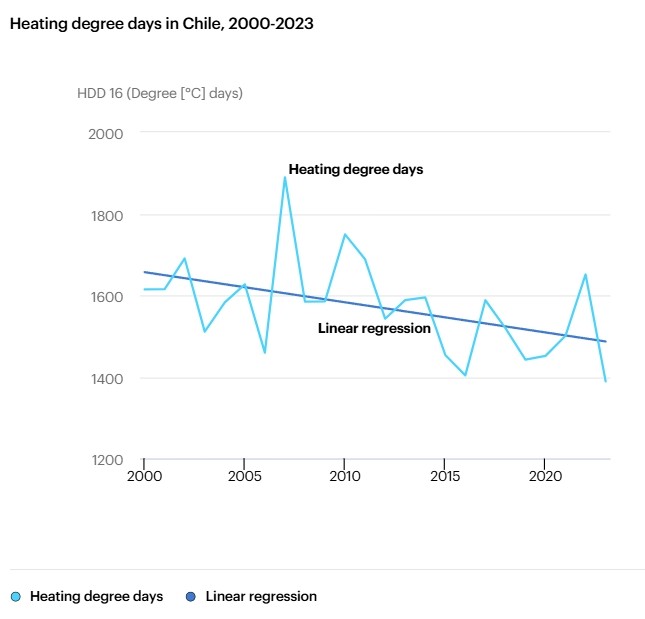}
  \hfill
  \twmiImage{0.49\linewidth}{2.55in}{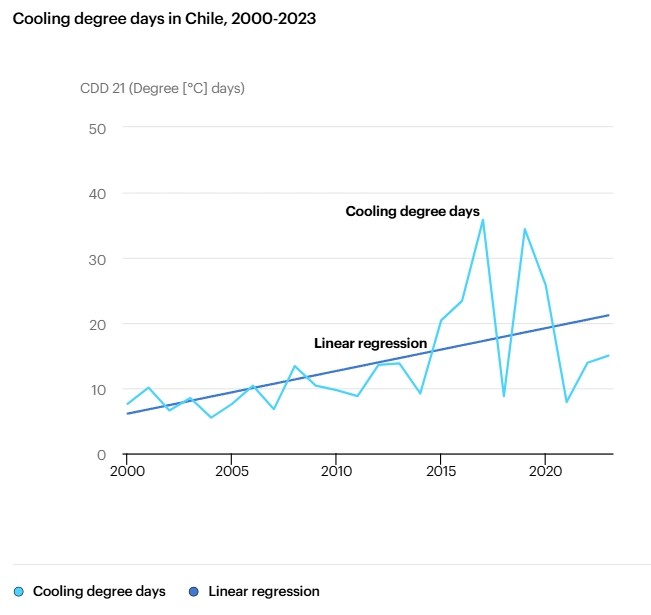}
  \par\smallskip\nopagebreak[4]
  \noindent\hfill Image 1\hfill\hfill Image 2\hfill\mbox{}\par
  \end{minipage}}

  \vspace{6pt}
  \twmiMetaField{Image Dependency}{Weak}
  \twmiMetaField{Difficulty}{Medium}
  \vspace{6pt}
  \twmiField{Question}{What is the total number of intersections between
  polylines and straight lines in the two images?}
  \twmiField{Answer}{25}

  \vspace{8pt}
  \twmiField{Reference Trace}{}
  \begin{enumerate}
    \setlength{\itemsep}{2pt}
    \setlength{\topsep}{2pt}
    \item \texttt{zoom\_in}: enlarge the effective plotting region in each image
          so all intersections are visually resolvable.
    \item \texttt{inrange\_color}: separate the high-saturation colored
          polylines from the dark-blue straight lines and the white
          background in each image.
  \end{enumerate}
  \twmiField{Note}{After color separation, trace the cyan polyline and the
  dark-blue straight line in each of the two original images and verify the
  intersections one by one. Optionally, \texttt{morphology} can clean and
  moderately dilate the two color masks before \texttt{multi\_bitwise}
  generates candidate intersection regions; \texttt{multi\_addweighted} can
  also overlay these candidates on the original image.
  \texttt{connected\_components\_with\_stats} can provide a preliminary count
  of the candidate regions, but visual inspection is still required.}
\end{twmiExampleCard}

\begin{twmiExampleCard}
  \twmiImages[12pt]{%
  \noindent\begin{minipage}{\linewidth}
  \noindent
  \twmiImage{0.44\linewidth}{1.65in}{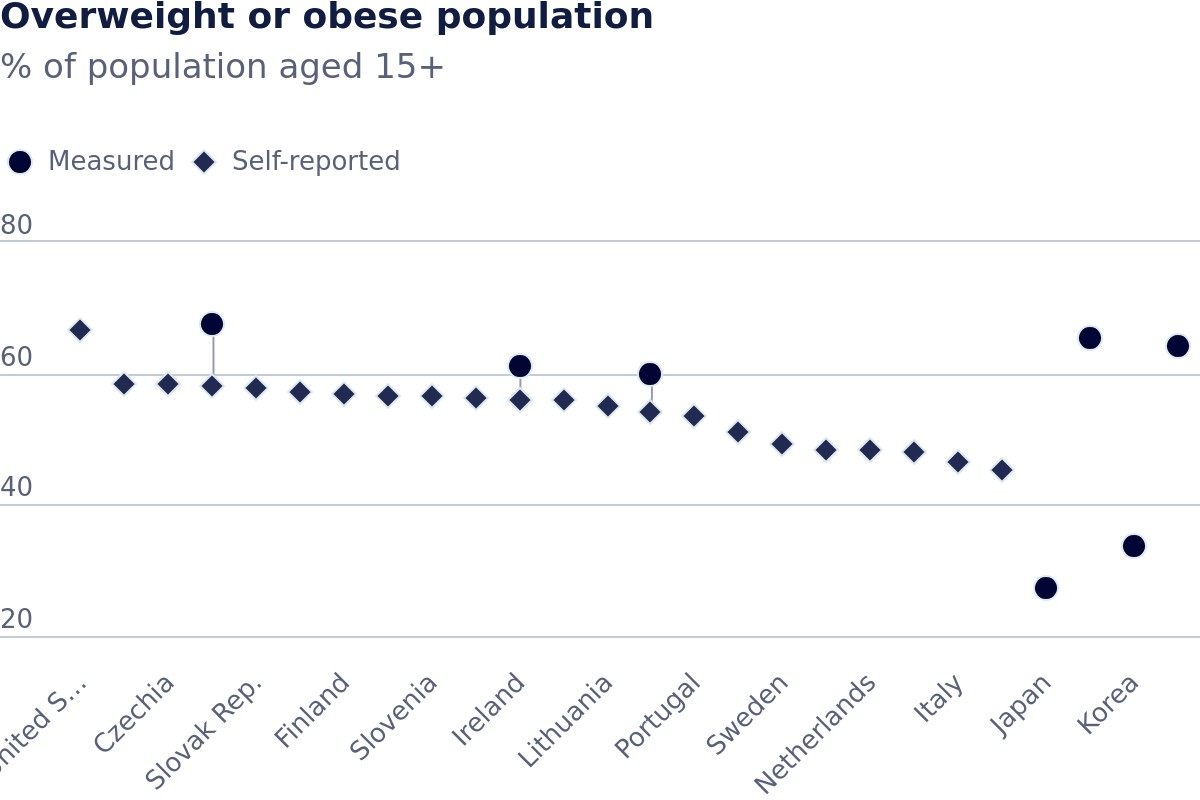}
  \hfill
  \twmiImage{0.44\linewidth}{1.65in}{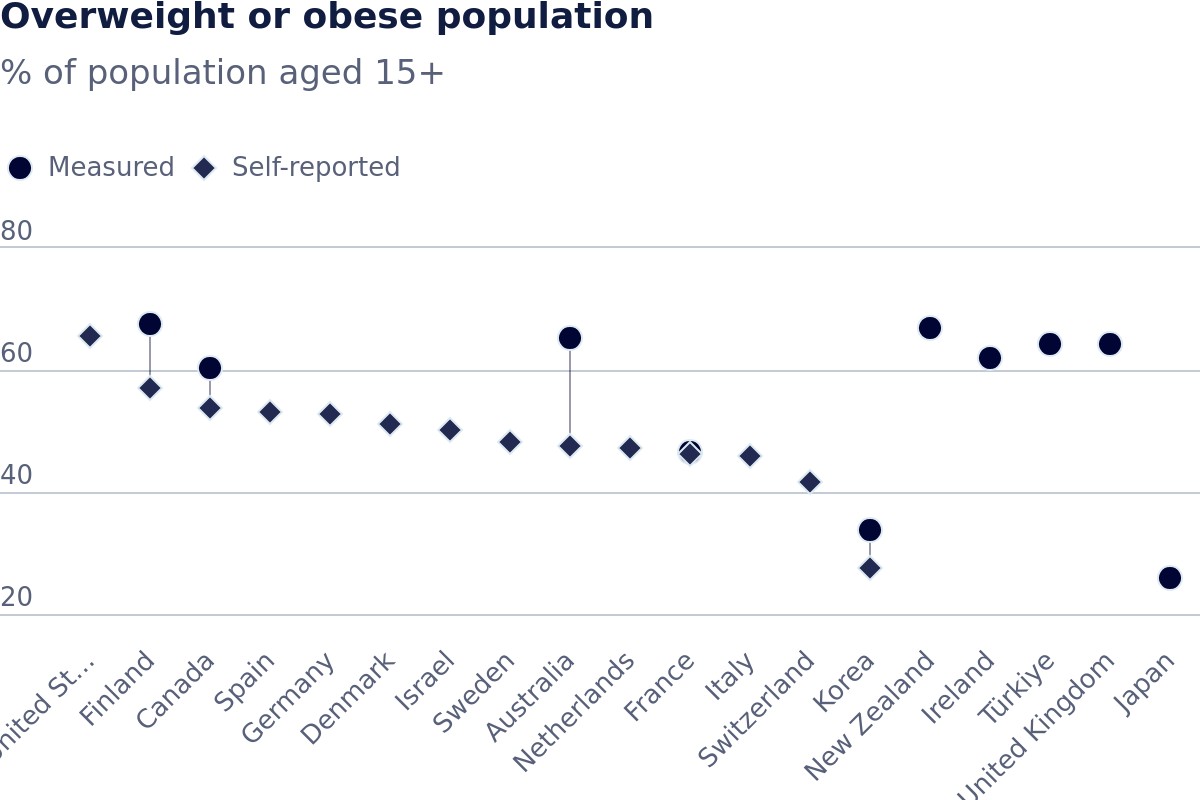}
  \par\smallskip
  \noindent\makebox[0.44\linewidth][c]{Image 1}\hfill\makebox[0.44\linewidth][c]{Image 2}\par
  \vspace{4pt}
  \noindent\hfill
  \twmiImage{0.44\linewidth}{1.65in}{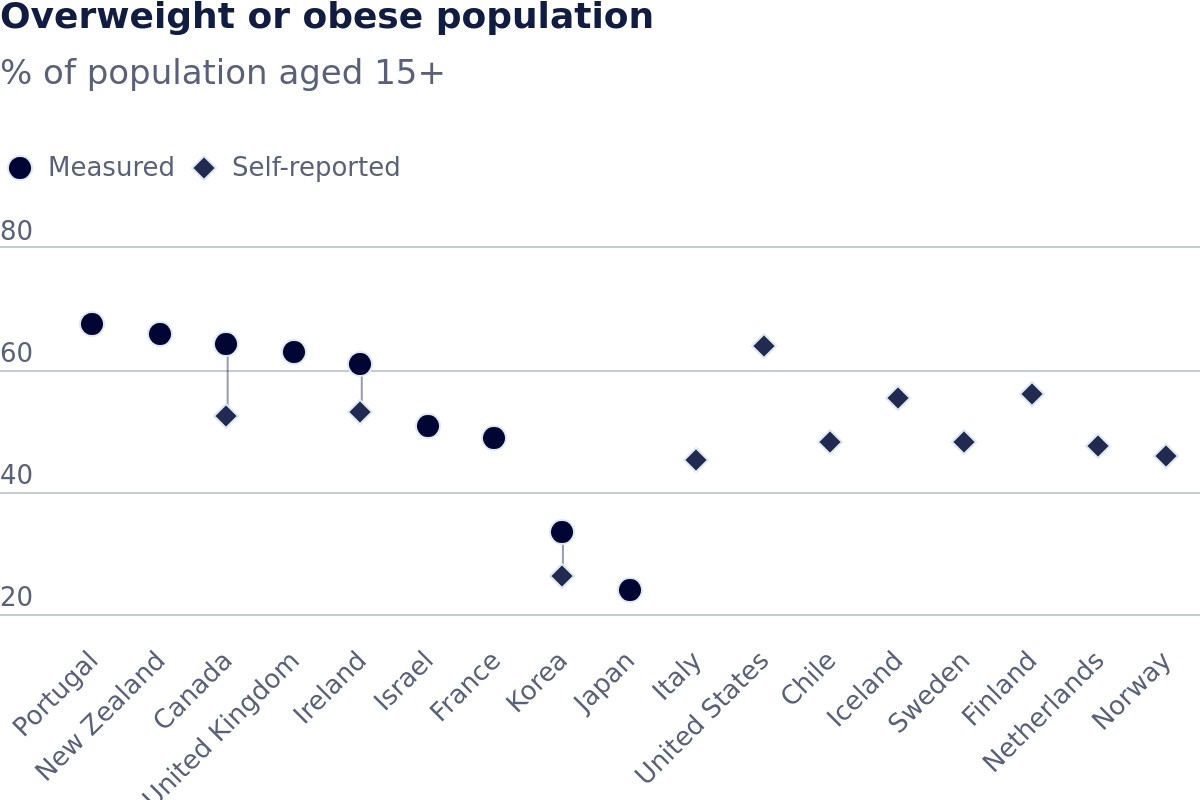}
  \hfill\mbox{}\par\smallskip
  \noindent\makebox[\linewidth][c]{Image 3}\par
  \end{minipage}}

  \vspace{6pt}
  \twmiMetaField{Image Dependency}{Weak}
  \twmiMetaField{Difficulty}{Medium}
  \vspace{6pt}
  \twmiField{Question}{How many shapes representing self-reported data across
  all images have an overweight or obese population between 40\% and 60\%
  (exclusive)?}
  \twmiField{Answer}{42}

  \vspace{8pt}
  \twmiField{Reference Trace}{}
  \begin{enumerate}
    \setlength{\itemsep}{2pt}
    \setlength{\topsep}{2pt}
    \item \texttt{crop}: retain the plotting band containing the 40--60\%
          interval and complete markers near both boundary lines in each image.
    \item \texttt{inrange\_color}: extract the navy-colored markers from each
          crop, producing a binary mask that contains both circles and
          diamonds.
    \item \texttt{approx\_poly}: approximate the marker contours as polygons,
          identify the self-reported diamonds from their vertex counts and
          contour geometry, and count those whose centers lie strictly inside
          the target interval.
  \end{enumerate}
  \twmiField{Note}{The three images can be processed independently and in any
  order; however, within each image, the recommended order is
  \texttt{crop}~$\rightarrow$~\texttt{inrange\_color}~$\rightarrow$~
  \texttt{approx\_poly}, and \texttt{approx\_poly} must be applied after the
  color mask has been generated. Because circles and diamonds use the same
  color, color segmentation only removes the background; self-reported markers
  must still be identified from polygon geometry. Optionally,
  \texttt{morphology} can be used to clean the~mask.}
\end{twmiExampleCard}
\end{twmiExampleBlock}

\begin{twmiExampleBlock}
\subsection{OCR}
\label{app:example_ocr}

\begin{twmiExampleCard}
  \twmiImages[12pt]{%
  \noindent\begin{minipage}{\linewidth}
  \noindent
  \twmiImage{0.94\linewidth}{0.72in}{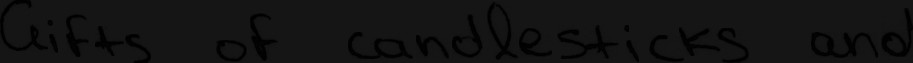}
  \par\smallskip\nopagebreak[4]
  \noindent\makebox[0.94\linewidth][c]{Image 1}\par
  \vspace{5pt}
  \noindent\hfill
  \twmiImage{0.43\linewidth}{2.45in}{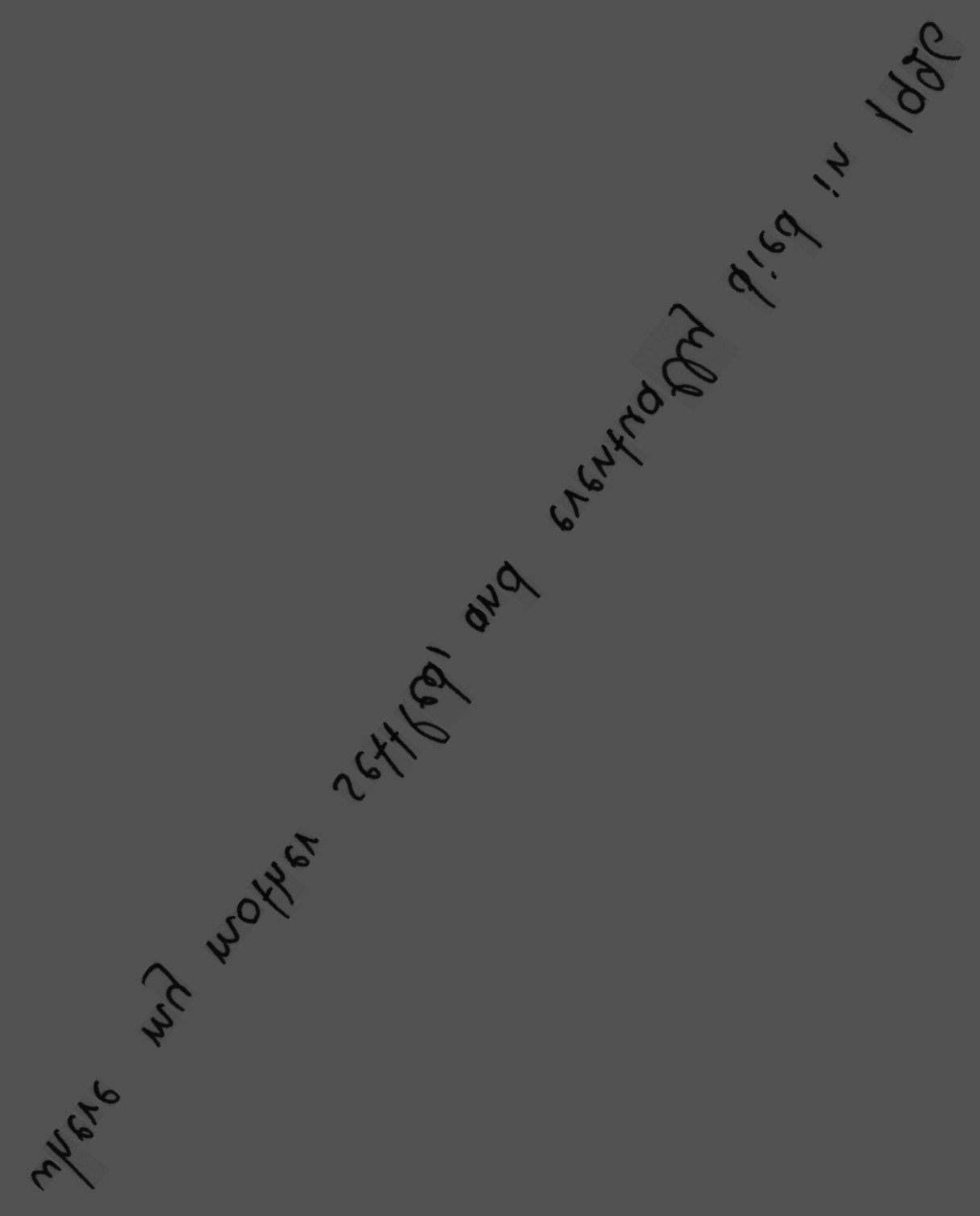}
  \hfill\mbox{}\par\smallskip\nopagebreak[4]
  \noindent\makebox[\linewidth][c]{Image 2}\par
  \end{minipage}}

  \vspace{6pt}
  \twmiMetaField{Image Dependency}{Weak}
  \twmiMetaField{Difficulty}{Hard}
  \vspace{6pt}
  \twmiField{Question}{What are the texts in the image? Enclose the text of each
  image in double quotes, separated by commas.}
  \twmiField{Answer}{``Gifts of candlesticks and'', ``where my mother settled ,
  and eventually died in 1926''}

  \vspace{8pt}
  \twmiField{Reference Trace}{}
  \begin{enumerate}
    \setlength{\itemsep}{1pt}
    \setlength{\topsep}{2pt}
    \item \texttt{convertscaleabs} on Image~1: brighten the dark region and
          recover text gradation.
    \item \texttt{autocontrast} on Image~1: increase text--background contrast.
    \item \texttt{threshold} on Image~1: separate the text from the dark field.
    \item \texttt{rotate} on Image~2: correct the text direction.
    \item \texttt{flip} on Image~2: correct the text orientation.
    \item \texttt{convertscaleabs} on Image~2: brighten the corrected image.
    \item \texttt{autocontrast} on Image~2: enhance text contrast.
    \item \texttt{threshold} on Image~2: separate the recovered text.
  \end{enumerate}
  \twmiField{Note}{The two images may be processed in either order. For Image~2,
  geometric correction should precede low-light enhancement. A histogram can
  optionally guide the brightness~adjustment.}
\end{twmiExampleCard}

\begin{twmiExampleCard}
  \twmiImages[12pt]{%
  \noindent\begin{minipage}{\linewidth}
  \noindent
  \twmiImage{0.32\linewidth}{2.05in}{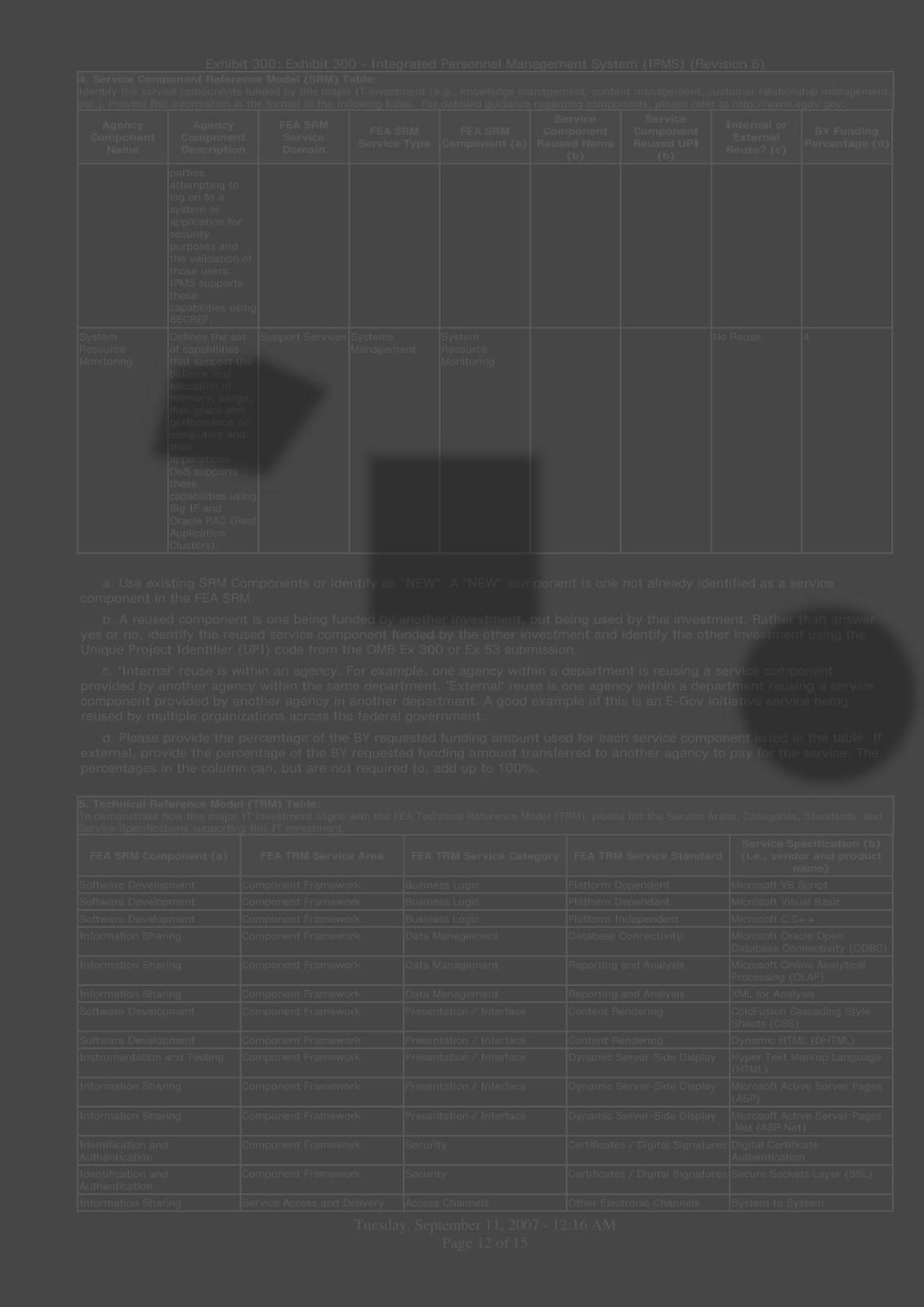}
  \hfill
  \twmiImage{0.32\linewidth}{2.05in}{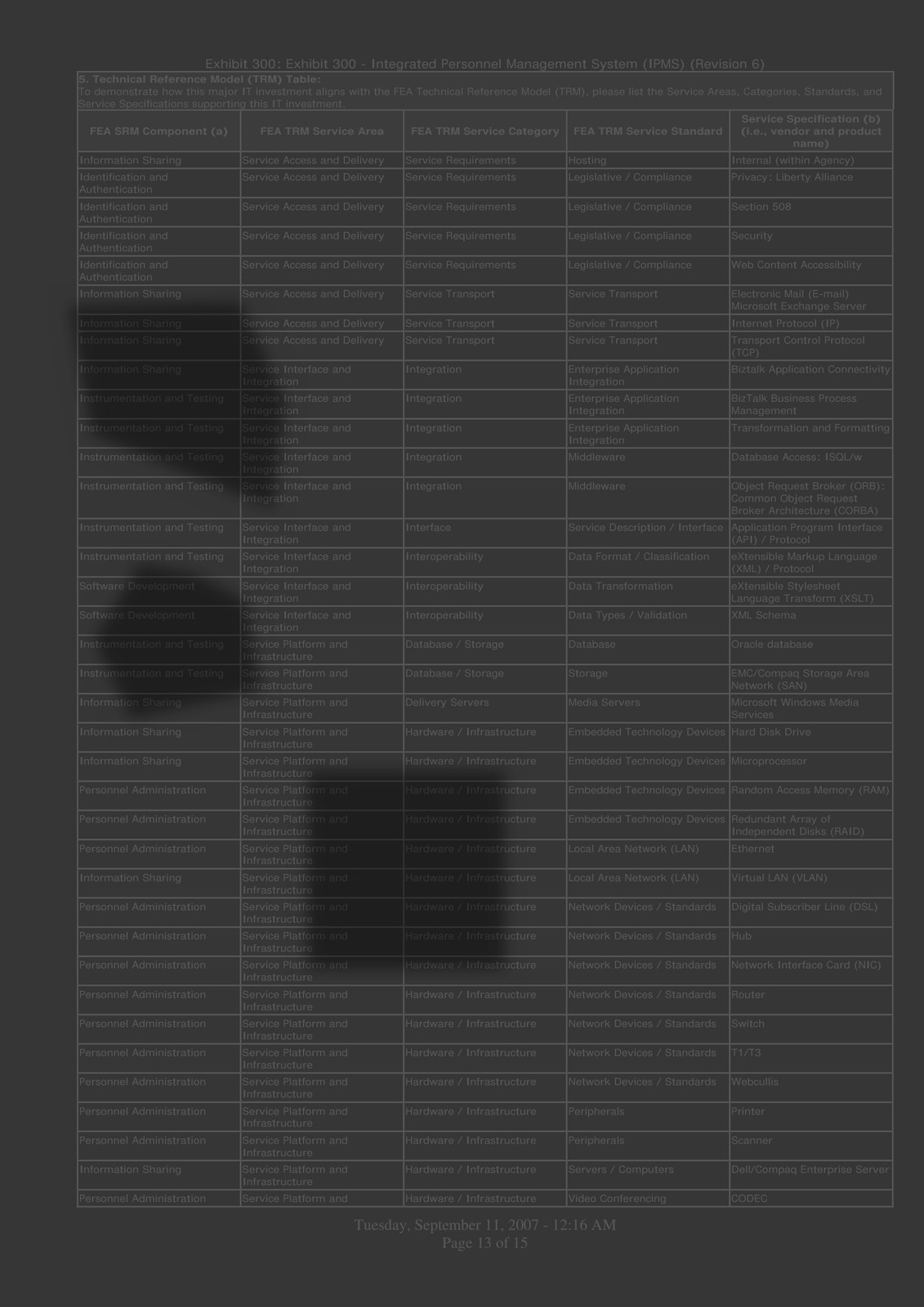}
  \hfill
  \twmiImage{0.32\linewidth}{2.05in}{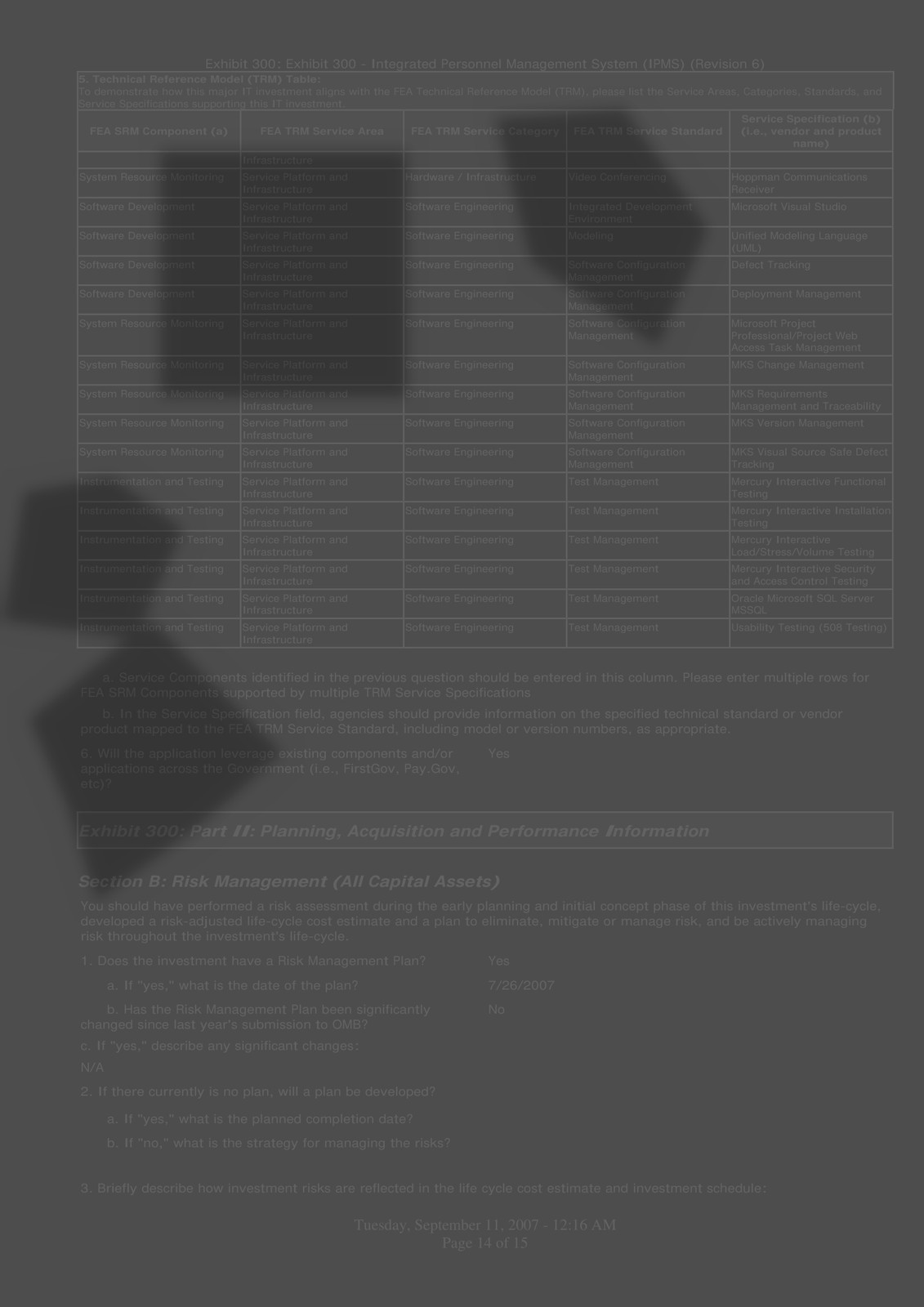}
  \par\smallskip
  \noindent\makebox[0.32\linewidth][c]{Image 9}\hfill
  \makebox[0.32\linewidth][c]{Image 10}\hfill
  \makebox[0.32\linewidth][c]{Image 11}\par
  \twmiOmissionNote{Images 1--8 are omitted.}
  \end{minipage}}

  \vspace{6pt}
  \twmiMetaField{Image Dependency}{Weak}
  \twmiMetaField{Difficulty}{Easy}
  \vspace{6pt}
  \twmiField{Question}{Name the list of service specification that comes under
  test management?}
  \twmiField{Answer}{Mercury Interactive functional testing; Mercury Interactive
  Installation Testing; Mercury Interactive load/stress/volume testing;
  Mercury Interactive security and access control testing; oracle microsoft sql
  server mssql; usability testing (508 testing)}

  \vspace{8pt}
  \twmiField{Reference Trace}{}
  \begin{enumerate}
    \setlength{\itemsep}{2pt}
    \setlength{\topsep}{2pt}
    \item \texttt{convertscaleabs}: substantially brighten Image~11 to recover
          the Test Management table and list.
    \item \texttt{histogram}: inspect the shadowed text region in Image~11 to
          guide local enhancement.
    \item \texttt{zoom\_in}: enlarge the service-specification table region in
          Image~11.
    \item \texttt{sharpen}: strengthen the small text and table lines.
    \item \texttt{threshold}: binarize the enhanced region to support text
          extraction.
  \end{enumerate}
  \twmiField{Note}{No geometric transformation is required, and autocontrast
  may replace histogram inspection. Apply thresholding only after enhancement
  and enlargement so faint text is not lost; contrast adjustment can also
  mitigate the local~shadow.}
\end{twmiExampleCard}
\end{twmiExampleBlock}

\begin{twmiExampleBlock}
\subsection{Template Search}
\label{app:example_template_search}

\begin{twmiExampleCard}
  \twmiImages[12pt]{%
  \noindent\begin{minipage}{\linewidth}
  \noindent
  \twmiImage{0.82\linewidth}{2.55in}{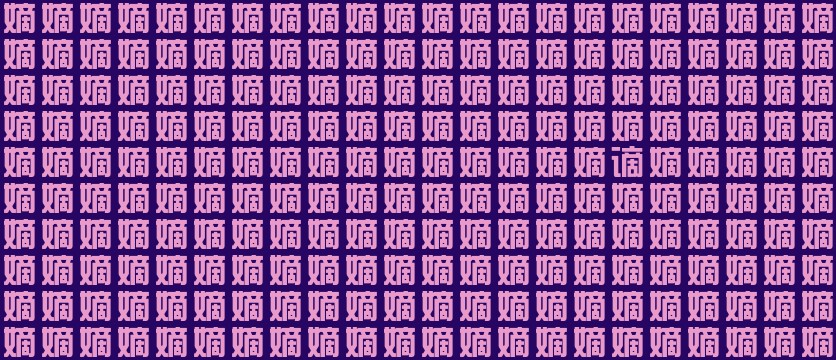}
  \hfill
  \twmiImage{0.14\linewidth}{1.15in}{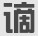}
  \par\smallskip\nopagebreak[4]
  \noindent\makebox[0.82\linewidth][c]{Image 1}\hfill
  \makebox[0.14\linewidth][c]{Image 2}\par
  \end{minipage}}

  \vspace{6pt}
  \twmiMetaField{Image Dependency}{Strong}
  \twmiMetaField{Difficulty}{Hard}
  \vspace{6pt}
  \twmiField{Question}{Find the row and column of Image~2 in Image~1, only answer
  with two numbers (starting from index 1), separated by a comma.}
  \twmiField{Answer}{5,17}

  \vspace{8pt}
  \twmiField{Reference Trace}{}
  \begin{enumerate}
    \setlength{\itemsep}{2pt}
    \setlength{\topsep}{2pt}
    \item \texttt{colorspace\_gray}: convert Images~1 and~2 to a common
          grayscale representation.
    \item \texttt{multi\_template\_match}: locate Image~2 in the normalized grid
          and convert the matched cell to a 1-indexed row and column.
  \end{enumerate}
  \twmiField{Note}{Convert both images to grayscale before template matching.
  Derive the 1-indexed row and column from the matched box's top-left coordinate
  and the grid-cell~\mbox{dimensions}.}
\end{twmiExampleCard}

\begin{twmiExampleCard}
  \twmiImages[12pt]{%
  \noindent\begin{minipage}{\linewidth}
  \noindent
  \twmiImage{0.82\linewidth}{2.65in}{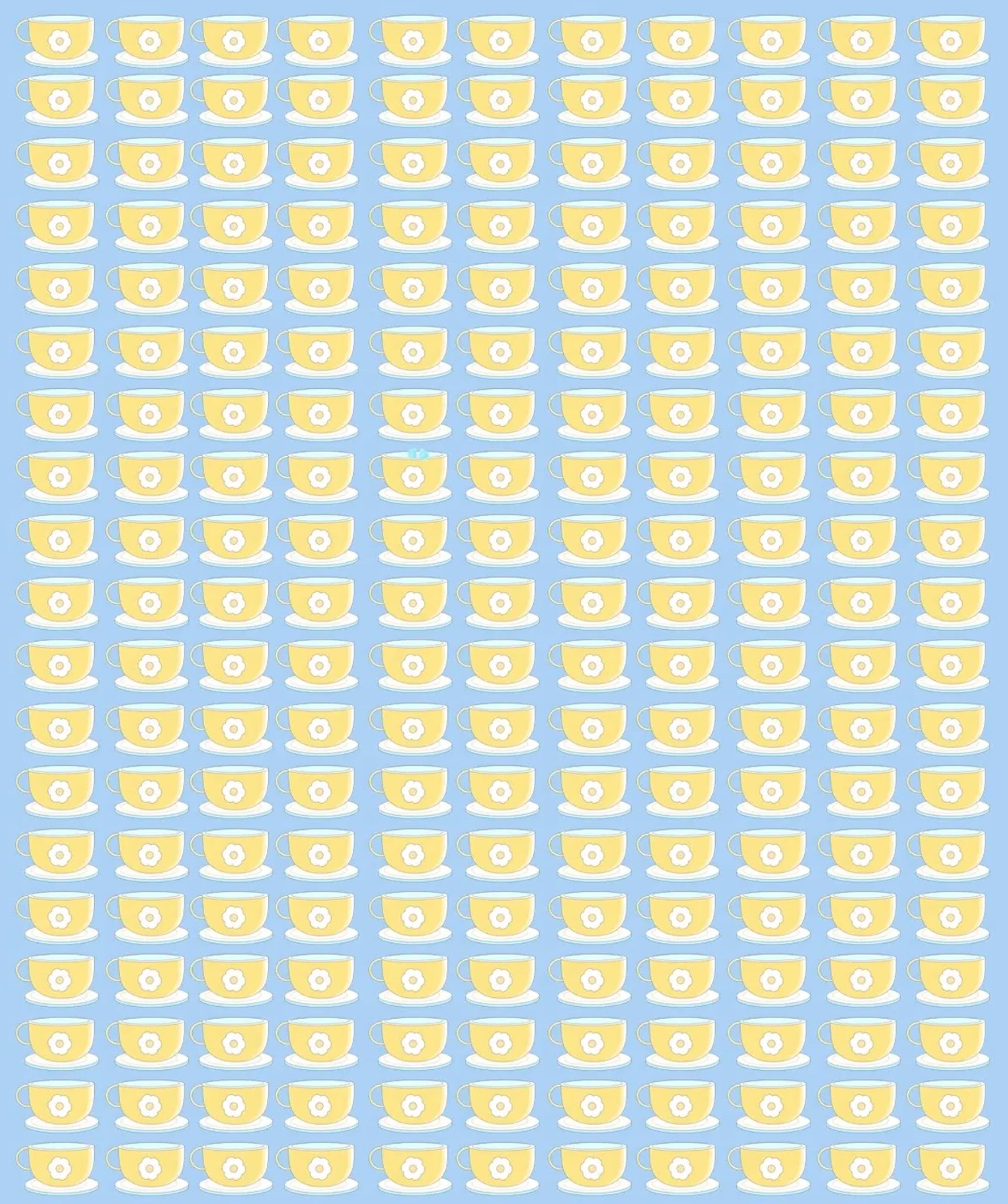}
  \hfill
  \twmiImage{0.14\linewidth}{1.15in}{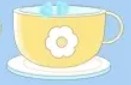}
  \par\smallskip
  \noindent\makebox[0.82\linewidth][c]{Image 1}\hfill
  \makebox[0.14\linewidth][c]{Image 2}\par
  \end{minipage}}

  \vspace{6pt}
  \twmiMetaField{Image Dependency}{Strong}
  \twmiMetaField{Difficulty}{Easy}
  \vspace{6pt}
  \twmiField{Question}{Find the row of Image~2 in Image~1, only answer with one
  number (starting from index 1).}
  \twmiField{Answer}{8}

  \vspace{8pt}
  \twmiField{Reference Trace}{}
  \begin{enumerate}
    \setlength{\itemsep}{2pt}
    \setlength{\topsep}{2pt}
    \item \texttt{flip}: horizontally flip Image~1 to restore its normal
          orientation.
    \item \texttt{multi\_template\_match}: locate Image~2 in the corrected grid
          and convert the match position to a 1-indexed~row.
  \end{enumerate}
  \twmiField{Note}{Normalize orientation before template matching. Flipping
  Image~2 instead is equivalent, provided both inputs share the same orientation
  before matching.}
\end{twmiExampleCard}
\end{twmiExampleBlock}

\begin{twmiExampleBlock}
\subsection{Math \& Logic}
\label{app:example_math_logic}

\begin{twmiExampleCard}
  \twmiImages[12pt]{%
  \noindent\begin{minipage}{\linewidth}
  \noindent
  \twmiImage{0.32\linewidth}{2.35in}{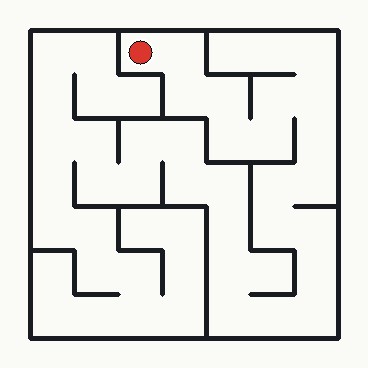}
  \hfill
  \twmiImage{0.32\linewidth}{2.35in}{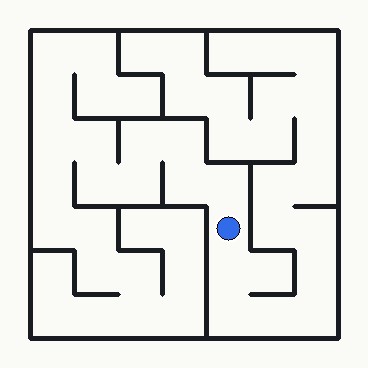}
  \hfill
  \twmiImage{0.32\linewidth}{2.35in}{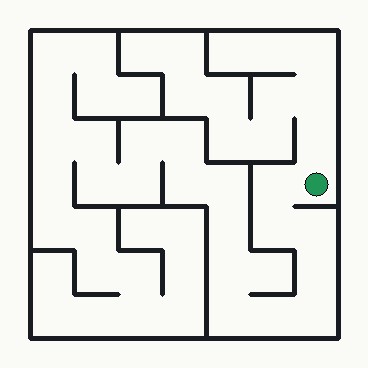}
  \par\smallskip\nopagebreak[4]
  \noindent\makebox[0.32\linewidth][c]{Image 1}\hfill
  \makebox[0.32\linewidth][c]{Image 2}\hfill
  \makebox[0.32\linewidth][c]{Image 3}\par
  \end{minipage}}

  \vspace{6pt}
  \twmiMetaField{Image Dependency}{Strong}
  \twmiMetaField{Difficulty}{Easy}
  \vspace{6pt}
  \twmiField{Question}{Does the unique route from Image~1's marker (the red dot)
  to Image~2's marker (the blue dot) pass through Image~3's marker (the green
  dot)? Answer Yes or No.}
  \twmiField{Answer}{Yes}

  \vspace{8pt}
  \twmiField{Reference Trace}{}
  \begin{enumerate}
    \setlength{\itemsep}{2pt}
    \setlength{\topsep}{2pt}
    \item \texttt{threshold}: segment the black walls from the light passages in
          Image~1 to recover the square-maze structure.
    \item \texttt{multi\_absdiff}: difference Images~1 and~2 to localize the red
          start and blue destination markers on the shared~grid.
    \item \texttt{multi\_absdiff}: difference Images~1 and~3 to localize the
          green test marker on the same grid.
  \end{enumerate}
  \twmiField{Note}{Align all marker cells to the maze recovered from Image~1,
  trace the unique route from the red cell to the blue cell, and test whether
  the green cell lies on that route.}
\end{twmiExampleCard}

\begin{twmiExampleCard}
  \twmiImages[12pt]{%
  \noindent\begin{minipage}{\linewidth}
  \noindent
  \twmiImage{0.98\linewidth}{1.05in}{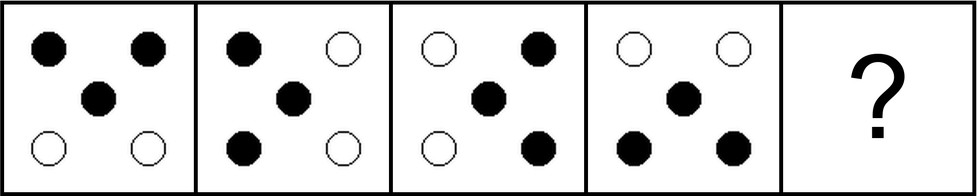}
  \par\smallskip
  \noindent\makebox[0.98\linewidth][c]{Image 1}\par
  \vspace{4pt}
  \noindent
  \twmiImage{0.32\linewidth}{1.75in}{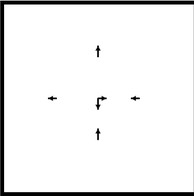}
  \hfill
  \twmiImage{0.32\linewidth}{1.75in}{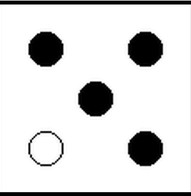}
  \hfill
  \twmiImage{0.32\linewidth}{1.75in}{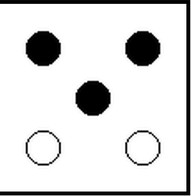}
  \par\smallskip
  \noindent\makebox[0.32\linewidth][c]{Image 2}\hfill
  \makebox[0.32\linewidth][c]{Image 3}\hfill
  \makebox[0.32\linewidth][c]{Image 11}\par
  \twmiOmissionNote{Images 4--10 are omitted.}
  \end{minipage}}

  \vspace{6pt}
  \twmiMetaField{Image Dependency}{Strong}
  \twmiMetaField{Difficulty}{Medium}
  \vspace{6pt}
  \twmiField{Question}{Please identify which of the following options best
  completes the pattern in Image~1? A. Image~2 B. Image~3 C. Image~4
  D. Image~5 E. Image~6 F. Image~7 G. Image~8 H. Image~9 I. Image~10
  J. Image~11}
  \twmiField{Answer}{J}

  \vspace{8pt}
  \twmiField{Reference Trace}{}
  \begin{enumerate}
    \setlength{\itemsep}{2pt}
    \setlength{\topsep}{2pt}
    \item \texttt{crop}: split Image~1 into its four known panels in
          left-to-right order and remove the panel borders.
    \item \texttt{threshold}: apply an inverted threshold so the dark marks
          become foreground against the white background.
    \item \texttt{morphology}: apply an opening operation to remove the thin
          hollow-circle outlines while retaining the filled dots.
    \item \texttt{connected\_components\_with\_stats}: recover the positions
          and areas of the filled dots, infer their ordered progression, and
          match the predicted next state to the candidate images.
  \end{enumerate}
  \twmiField{Note}{The four known panels form an ordered sequence and must
  remain in their original left-to-right order; they cannot be rearranged.
  Within each panel branch, the recommended order is
  \texttt{crop} $\rightarrow$ \texttt{threshold} $\rightarrow$
  \texttt{morphology} $\rightarrow$
  \texttt{connected\_components\_with\_stats}, although the panels themselves
  can be processed independently. Morphological opening is used only to remove
  hollow-circle outlines; the dot progression must still be inferred
  logically from the connected-component positions. After predicting the next
  state, the candidate images can be preprocessed in the same way; optionally,
  \texttt{resize} can first normalize the mask sizes and
  \texttt{multi\_absdiff} can then assist in comparing the~\mbox{candidates}.}
\end{twmiExampleCard}
\end{twmiExampleBlock}
\definecolor{trajInk}{HTML}{172033}
\definecolor{trajMuted}{HTML}{5F6B7A}
\definecolor{trajBorder}{HTML}{CBD5E1}
\definecolor{trajBlue}{HTML}{1D4ED8}
\definecolor{trajBlueBg}{HTML}{F1F6FD}
\definecolor{trajGreen}{HTML}{177245}
\definecolor{trajGreenBg}{HTML}{EAF7F0}
\definecolor{trajRed}{HTML}{B23A3A}
\definecolor{trajAmber}{HTML}{96620A}
\definecolor{trajCodeBg}{HTML}{F8FAFC}

\lstdefinestyle{twmiTraceRaw}{
  basicstyle=\ttfamily\tiny,
  backgroundcolor=\color{trajCodeBg},
  rulecolor=\color{trajBorder},
  frame=single,
  framerule=0.5pt,
  framesep=4pt,
  breaklines=true,
  breakatwhitespace=true,
  breakindent=0pt,
  columns=fullflexible,
  keepspaces=true,
  showstringspaces=false,
  literate=
    {✅}{{\ding{51}}}1
    {❌}{{\ding{55}}}1
    {✓}{{\ding{51}}}1
    {→}{{$\rightarrow$}}1
    {—}{{--}}1,
  linewidth=\linewidth,
  xleftmargin=4.5pt,
  xrightmargin=4.5pt,
  aboveskip=2pt,
  belowskip=0pt%
}

\makeatletter
\providecommand{\twmiLstStartPenalty}{-50}
\providecommand{\twmiLstEndPenalty}{-50}
\patchcmd{\lst@Init}{\par\penalty-50\relax}{\par\penalty\twmiLstStartPenalty\relax}%
  {}{\PackageWarningNoLine{twmi}{could not patch listings start penalty}}
\patchcmd{\lst@DeInit}{\par\penalty-50\vspace\lst@belowskip}{\par\penalty\twmiLstEndPenalty\vspace\lst@belowskip}%
  {}{\PackageWarningNoLine{twmi}{could not patch listings end penalty}}
\patchcmd{\lst@frameInit}{\noindent\box\z@\par}{\noindent\box\z@\par\nobreak}%
  {}{\PackageWarningNoLine{twmi}{could not patch listings top frame}}
\patchcmd{\lst@frameExit}{\everypar{}\par\lst@parshape}{\everypar{}\par\nobreak\lst@parshape}%
  {}{\PackageWarningNoLine{twmi}{could not patch listings bottom frame}}
\makeatother

\newenvironment{trajKeep}{\par\noindent\begin{minipage}{\linewidth}}{\end{minipage}\par}

\newcommand{\trajCorrect}{\textbf{\color{trajGreen}CORRECT}}
\newcommand{\trajWrong}{\textbf{\color{trajRed}INCORRECT}}
\newcommand{\trajScoreOne}{\textbf{\color{trajGreen}1/1}}
\newcommand{\trajScoreZero}{\textbf{\color{trajRed}0/1}}
\newcommand{\trajScoreNA}{\textbf{\color{trajAmber}N/A}}
\newcommand{\trajISScore}[1]{%
  \ifcase#1\relax
    \textbf{\color{trajMuted}0/3}%
  \or
    \textbf{\color{trajRed}1/3}%
  \or
    \textbf{\color{trajAmber}2/3}%
  \or
    \textbf{\color{trajGreen}3/3}%
  \else
    \textbf{#1/3}%
  \fi
}
\newcommand{\trajField}[2]{%
  \noindent\textbf{\color{trajBlue}#1}\quad #2\par
}

\newcommand{\trajIntroField}[2]{%
  \noindent\textbf{\color{black}#1}\quad #2\par
}

\newcommand{\trajInputImage}[3]{%
  \begin{minipage}[t]{#1}
    \vspace{0pt}\centering
    \begingroup
    \setlength{\fboxsep}{2pt}%
    \fcolorbox{trajBorder}{white}{%
      \includegraphics[
        width=\twmiImgScale\dimexpr\linewidth-2\fboxsep-2\fboxrule\relax,
        height=\twmiImgScale\dimexpr#2\relax,
        keepaspectratio]{#3}%
    }%
    \endgroup
  \end{minipage}%
}

\newcommand{\trajQuestionPanel}[2]{%
  \par\noindent
  \begingroup
  \setlength{\fboxsep}{6pt}%
  \fcolorbox{trajBorder}{trajBlueBg}{%
    \parbox{\dimexpr\linewidth-2\fboxsep-2\fboxrule\relax}{%
      \trajField{Question}{#1}
      \vspace{2pt}
      \trajField{Gold Answer}{#2}
    }%
  }%
  \endgroup
  \par\vspace{8pt}
}

\newcommand{\trajCaseMeta}[7]{%
  \trajQuestionPanel{#3}{#4}%
  \penalty\twmiSplitPenalty
  \par\noindent\begin{minipage}{\linewidth}%
  \trajIntroField{Model}{#1}
  \vspace{8pt}
  \trajIntroField{Protocol}{#2}
  \vspace{8pt}
  \trajIntroField{Model answer}{#5}
  \vspace{8pt}
  \trajIntroField{Result}{#6}
  \vspace{8pt}
  \trajIntroField{IS}{\trajISScore{#7}}
  \end{minipage}
  \par\vspace{8pt}
}

\newbox\trajPendingBar
\newcommand{\trajBar}[2]{%
  \par\addvspace{4pt}%
  \global\setbox\trajPendingBar\vbox{%
    \noindent
    \begingroup
    \setlength{\fboxsep}{4pt}%
    \fcolorbox{trajBorder}{#1}{%
      \parbox{\dimexpr\linewidth-2\fboxsep-2\fboxrule\relax}{%
        \textbf{\color{trajBlue}#2}%
      }%
    }%
    \endgroup
    \par\vspace{4pt}%
  }%
}
\newcommand{\trajNeed}[1]{%
  \ifvoid\trajPendingBar
    \twmiNeed{#1}%
  \else
    \twmiNeed{\dimexpr#1+\ht\trajPendingBar+\dp\trajPendingBar\relax}%
    \box\trajPendingBar\nobreak
  \fi
}

\newcommand{\trajModelStepHeader}[3]{%
  \addvspace{4pt}%
  \trajNeed{0.62in}%
  \par\noindent
  \begingroup
  \setlength{\fboxsep}{4pt}%
  \colorbox{trajBlueBg}{%
    \parbox{\dimexpr\linewidth-2\fboxsep\relax}{%
      \begin{minipage}[t]{0.78\linewidth}
        \raggedright\textbf{\color{trajBlue}#1}\quad\texttt{#2}
      \end{minipage}\hfill
      \begin{minipage}[t]{0.20\linewidth}
        \raggedleft\textbf{\color{trajBlue}SCS}\quad #3
      \end{minipage}%
    }%
  }%
  \endgroup
  \par\nobreak\vspace{2pt}
}

\newcommand{\trajVerifiedStepHeader}[2]{%
  \par\noindent
  \begingroup
  \setlength{\fboxsep}{4pt}%
  \colorbox{trajGreenBg}{%
    \parbox{\dimexpr\linewidth-2\fboxsep\relax}{%
      \textbf{\color{trajBlue}#1}\quad\texttt{#2}%
    }%
  }%
  \endgroup
  \par\nobreak\vspace{3pt}
}

\newbox\trajImgBox
\newdimen\trajImgHt
\newdimen\trajAvail
\newcommand{\trajSetStepImage}[2]{%
  \setbox\trajImgBox\vbox{%
    \noindent
    \begin{minipage}{\linewidth}
      \centering
      \begingroup
      \setlength{\fboxsep}{2pt}%
      \fcolorbox{trajBorder}{white}{%
        \parbox{\dimexpr\linewidth-2\fboxsep-2\fboxrule\relax}{%
          \centering
          \setbox0\hbox{\includegraphics[
            width=0.94\linewidth,
            height=#1,
            keepaspectratio]{#2}}%
          \global\trajImgHt\ht0
          \box0
          \par
        }%
      }%
      \endgroup
    \end{minipage}}%
}
\newcommand{\trajStepImage}[3]{%
  \par\penalty\twmiSplitPenalty\vspace{4pt}\nopagebreak[4]%
  \trajSetStepImage{#1}{#2}%
  \ifdim\pagegoal<\maxdimen
    \trajAvail\dimexpr\pagegoal-\pagetotal-\pagedepth-7pt\relax
    \ifdim\dimexpr\ht\trajImgBox+\dp\trajImgBox\relax>\trajAvail
      \advance\trajAvail-\dimexpr\ht\trajImgBox+\dp\trajImgBox-\trajImgHt\relax%
      \ifdim\trajAvail>\twmiFitMin\trajImgHt
        \trajSetStepImage{\the\trajAvail}{#2}%
      \fi
    \fi
  \fi
  \box\trajImgBox
  \par\vspace{1pt}
}

\newcommand{\trajNoImage}[1]{%
  \par\addvspace{4pt}\noindent
  {\color{trajMuted}\textit{#1}}\par
  \vspace{1pt}
}

\newcommand{\trajAssessment}[1]{%
  \par\smallskip
  \noindent\textbf{\color{trajBlue}Assessment}\quad #1\par
}

\newcommand{\trajVerifiedStep}[6]{%
  \trajNeed{0.62in}%
  \trajVerifiedStepHeader{#1}{#2}
  \noindent #3\par
  \trajStepImage{#4}{#5}{#6}
  \vspace{6pt}
}

\newcommand{\trajCaseRule}{%
  \par\smallskip\noindent
  {\color{trajBorder}\hrule height 0.6pt}
  \nopagebreak[4]\vspace{6pt}\nopagebreak[4]
}

\newenvironment{trajCase}{%
  \par\medskip
}{%
  \par\smallskip
  \noindent{\color{trajBorder}\hrule height 0.6pt}
  \par\medskip
}

\renewcommand{\twmiLstStartPenalty}{10000}%
\renewcommand{\twmiLstEndPenalty}{10000}%
\section{Case Studies of Model Trajectories}
\label{app:trajectory_case_studies}

This section contrasts five model trajectories with verified correct traces.
Tool calls and executed code rounds are written as steps (\textbf{Step 1},
\textbf{Step 2}, \ldots).  Each
visual output appears directly below the step that produced it, followed by
its step correctness score (\textbf{SCS}).  Intent score is reported as
\textbf{IS}.  A score of 1/1
marks a useful and correct tool call or code round, 0/1 marks an incorrect one,
and N/A marks steps that are not eligible for SCS, including tool-search and
standalone answer steps.

\twmiNeed{1.2in}
\begin{trajCase}
\subsection{Case 1: Focusing}
\trajCaseRule
\twmiImages{%
\noindent\begin{minipage}{\linewidth}
  \noindent
  \trajInputImage{0.49\linewidth}{2.05in}{Figures/examples/focusing_0036/orig_0.jpg}
  \hfill
  \trajInputImage{0.49\linewidth}{2.05in}{Figures/examples/focusing_0036/orig_1.jpg}
  \par\smallskip
  \noindent\makebox[0.49\linewidth][c]{Image 1}\hfill
  \makebox[0.49\linewidth][c]{Image 2}\par
\end{minipage}}\par\penalty\twmiSplitPenalty
\vspace{6pt}\nopagebreak[4]
\trajCaseMeta
  {Qwen3.6-Plus}{Tool}
  {These are two spatially overlapping images. Which option is closest to the
   ratio of the overlapping area to \rev{the area of either image}?
   A. 75\%, B. 79\%, C. 83\%, D. 86\%}
  {B}{B}{\trajCorrect}{3}

\trajBar{trajBlueBg}{Original model output}

\trajModelStepHeader{Step 1}{multi\_phase\_correlate}{\trajScoreOne}
\begin{trajKeep}
\begin{lstlisting}[style=twmiTraceRaw]
multi_phase_correlate(
  image_a_index=1, image_b_index=2,
  return_response=true, window="hann")
\end{lstlisting}
\end{trajKeep}
\trajStepImage{1.15in}
  {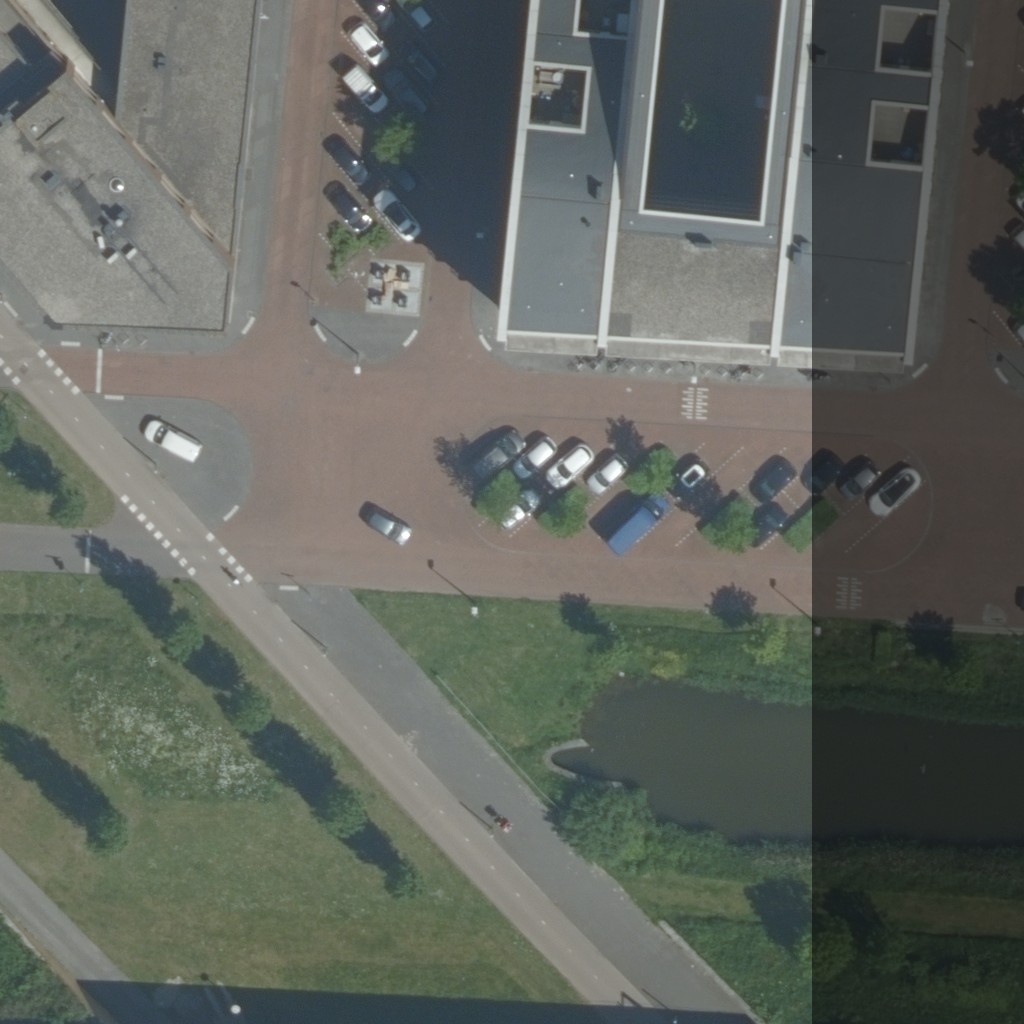}
  {Phase correlation estimates a horizontal shift of about 212 px.}

\trajModelStepHeader{Step 2}{translate}{\trajScoreOne}
\begin{trajKeep}
\begin{lstlisting}[style=twmiTraceRaw]
translate(image_index=2, direction="right", distance=212)
\end{lstlisting}
\end{trajKeep}
\trajStepImage{1.15in}
  {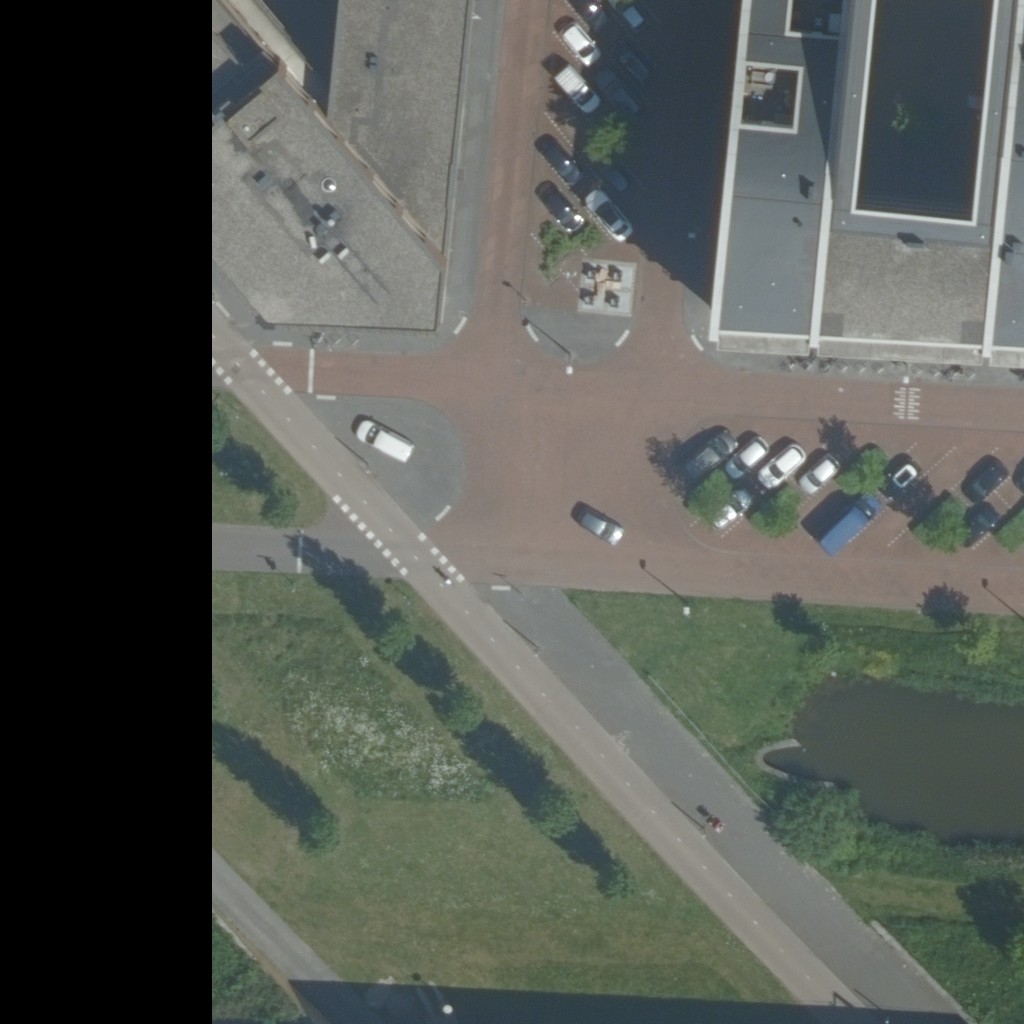}
  {Image 2 translated by the estimated displacement.}

\trajModelStepHeader{Step 3}{multi\_absdiff}{\trajScoreOne}
\begin{trajKeep}
\begin{lstlisting}[style=twmiTraceRaw]
<think>
Looking at the two images, I need to determine
the spatial shift between them to calculate the
overlap ratio.
</think>

multi_absdiff(image_a_index=1, image_b_index=4,
              output_format="image")
\end{lstlisting}
\end{trajKeep}
\trajStepImage{1.15in}
  {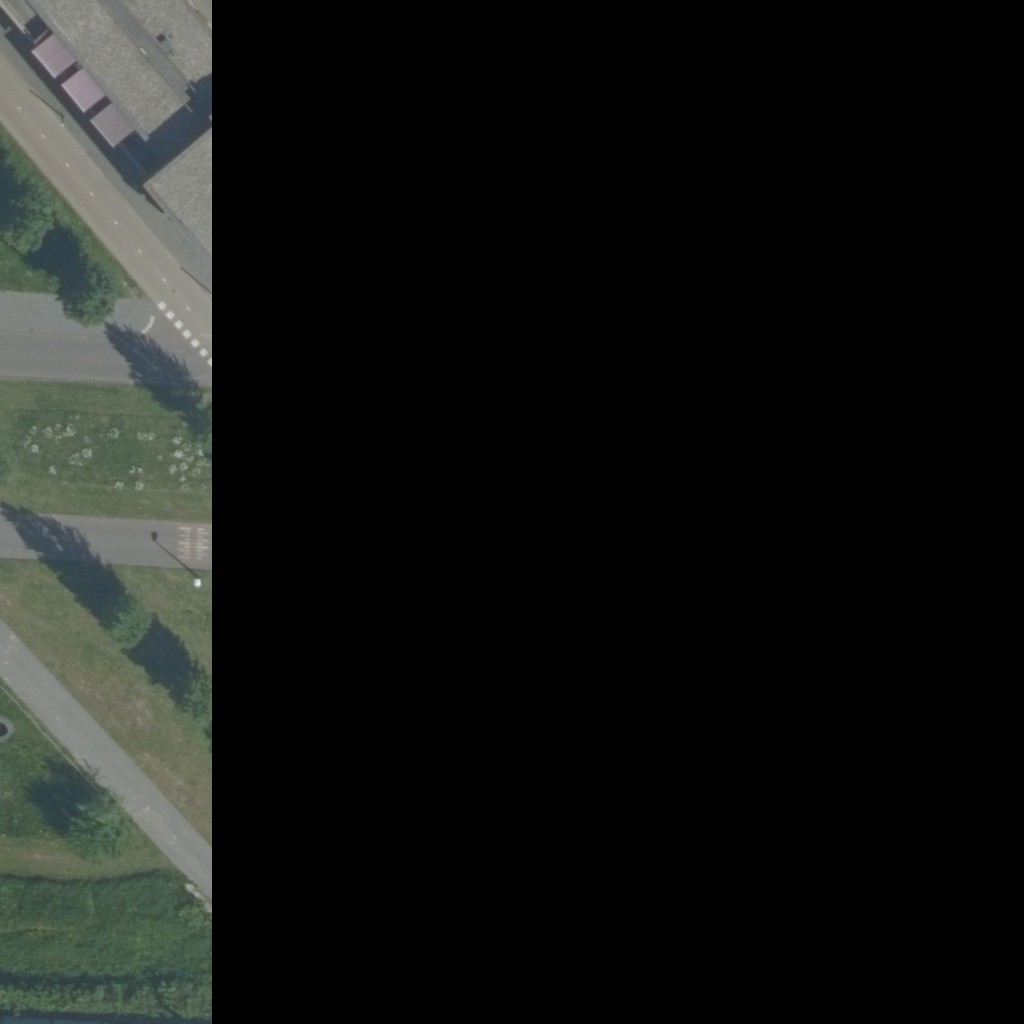}
  {Absolute difference after registration.}

\trajModelStepHeader{Step 4}{answer}{\trajScoreNA}
\begin{lstlisting}[style=twmiTraceRaw]
<think>
Based on my analysis:

1. Both images are 1024x1024 pixels
2. Phase correlation detected a horizontal shift
   of approximately 212 pixels between the images
3. The overlapping region width = 1024 - 212 =
   812 pixels
4. Overlap area = 812 x 1024 pixels
5. Area of one image = 1024 x 1024 pixels

The overlap ratio relative to one image's area =
812/1024 = 0.793, approximately 79%

The absolute difference image confirms this -
approximately 212 pixels on the left side show
differences (non-overlapping region), while the
remaining ~812 pixels are nearly identical
(overlapping region).
</think>

<answer>B</answer>
\end{lstlisting}

\trajAssessment{The estimate--align--difference sequence follows the expert
intent, and $812/1024=79.3\%$ supports option B.}

\vspace{8pt}
\trajBar{trajGreenBg}{Verified correct trajectory}

\trajVerifiedStep
  {Step 1}{multi\_phase\_correlate}
  {Recover the global displacement $(-211.99,0.01)$ px.}
  {1.15in}
  {Figures/trajectory_case_studies/focusing_0036/qwen3.6-plus__atomic__s2.jpg}
  {Estimate the translation.}

\trajVerifiedStep
  {Step 2}{translate}
  {Register the second view in the first view's coordinate system.}
  {1.15in}
  {Figures/trajectory_case_studies/focusing_0036/qwen3.6-plus__atomic__s3.jpg}
  {Align the two views.}

\trajVerifiedStep
  {Step 3}{multi\_absdiff}
  {Make the 212-px non-overlap strip visually explicit.}
  {1.15in}
  {Figures/trajectory_case_studies/focusing_0036/qwen3.6-plus__atomic__s4.jpg}
  {Verify the overlap boundary.}
\end{trajCase}

\twmiNeed{1.2in}
\begin{trajCase}
\subsection{Case 2: Counting}
\trajCaseRule
\twmiImages{%
\noindent\begin{minipage}{\linewidth}
  \noindent
  \trajInputImage{0.49\linewidth}{2.45in}{Figures/examples/counting_0004/orig_0.jpg}
  \hfill
  \trajInputImage{0.49\linewidth}{2.45in}{Figures/examples/counting_0004/orig_1.jpg}
  \par\smallskip
  \noindent\makebox[0.49\linewidth][c]{Image 1}\hfill
  \makebox[0.49\linewidth][c]{Image 2}\par
\end{minipage}}\par\penalty\twmiSplitPenalty
\vspace{6pt}\nopagebreak[4]
\trajCaseMeta
  {Gemini-3.1-Pro}{Tool}
  {Let $x$ be the actual number shown in the first color blindness test image,
   and let $q$ be the number of circles that form the visible number in the
   second color blindness test image. What is $x+q$?}
  {152}{79}{\trajWrong}{1}

\trajBar{trajBlueBg}{Original model output}

\trajModelStepHeader{Step 1}{colorspace\_hsv}{\trajScoreOne}
\begin{trajKeep}
\begin{lstlisting}[style=twmiTraceRaw]
colorspace_hsv(image_index=2)
\end{lstlisting}
\end{trajKeep}
\trajStepImage{1.15in}
  {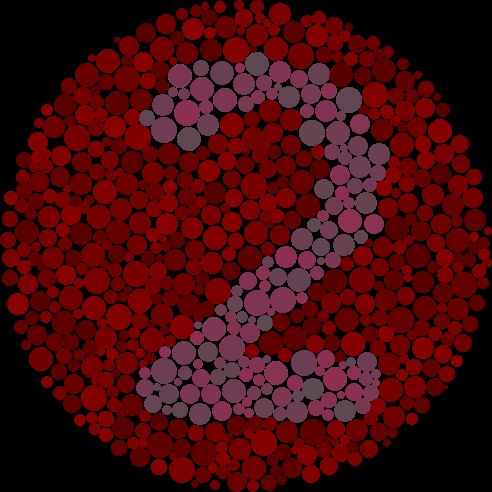}
  {HSV conversion of Image 2.}

\trajModelStepHeader{Step 2}{colorspace\_hsv}{\trajScoreOne}
\begin{trajKeep}
\begin{lstlisting}[style=twmiTraceRaw]
colorspace_hsv(image_index=1)
\end{lstlisting}
\end{trajKeep}
\trajStepImage{1.15in}
  {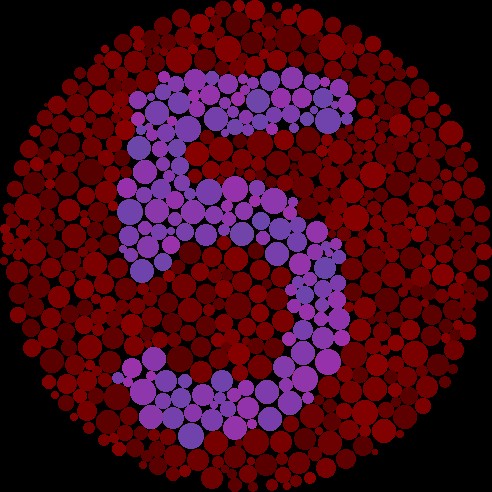}
  {HSV conversion of Image 1.}

\trajModelStepHeader{Step 3}{crop}{\trajScoreOne}
\begin{trajKeep}
\begin{lstlisting}[style=twmiTraceRaw]
crop(image_index=2, x1=130, y1=50, x2=380, y2=430)
\end{lstlisting}
\end{trajKeep}
\trajStepImage{1.35in}
  {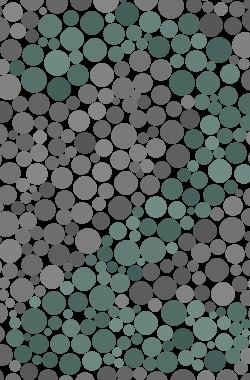}
  {Central crop of Image 2.}

\trajModelStepHeader{Step 4}{crop}{\trajScoreOne}
\begin{trajKeep}
\begin{lstlisting}[style=twmiTraceRaw]
crop(image_index=3, x1=130, y1=50, x2=380, y2=430)
\end{lstlisting}
\end{trajKeep}
\trajStepImage{1.35in}
  {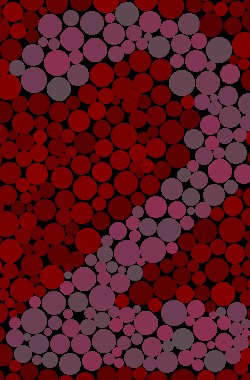}
  {Crop of the HSV-derived image.}

\trajModelStepHeader{Step 5}{zoom\_in}{\trajScoreOne}
\begin{trajKeep}
\begin{lstlisting}[style=twmiTraceRaw]
zoom_in(image_index=6, x1=0, y1=0, x2=250, y2=150)
\end{lstlisting}
\end{trajKeep}
\trajStepImage{1.15in}
  {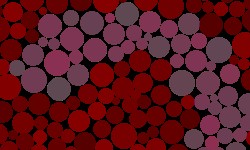}
  {Inspection of the top band.}

\trajModelStepHeader{Step 6}{colorspace\_lab}{\trajScoreOne}
\begin{trajKeep}
\begin{lstlisting}[style=twmiTraceRaw]
colorspace_lab(image_index=2)
\end{lstlisting}
\end{trajKeep}
\trajStepImage{1.15in}
  {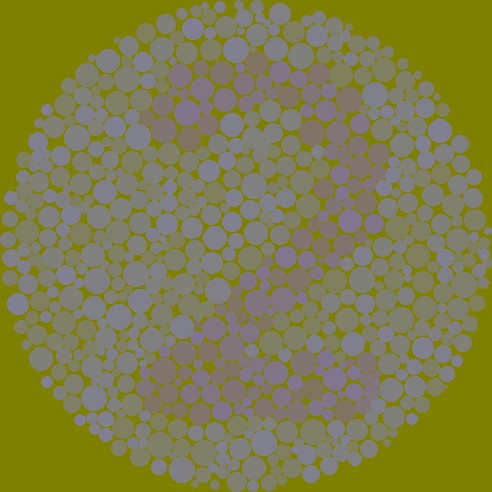}
  {LAB conversion of Image 2.}

\trajModelStepHeader{Step 7}{zoom\_in}{\trajScoreOne}
\begin{trajKeep}
\begin{lstlisting}[style=twmiTraceRaw]
zoom_in(image_index=6, x1=0, y1=150, x2=250, y2=300)
\end{lstlisting}
\end{trajKeep}
\trajStepImage{1.15in}
  {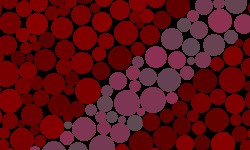}
  {Inspection of the middle band.}

\trajModelStepHeader{Step 8}{zoom\_in}{\trajScoreOne}
\begin{trajKeep}
\begin{lstlisting}[style=twmiTraceRaw]
zoom_in(image_index=6, x1=0, y1=250, x2=250, y2=380)
\end{lstlisting}
\end{trajKeep}
\trajStepImage{1.15in}
  {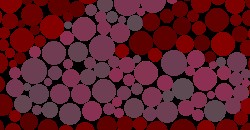}
  {Inspection of the bottom band.}

\trajModelStepHeader{Step 9}{connected\_components\linebreak[4]\_with\_stats}{\trajScoreZero}
\begin{trajKeep}
\begin{lstlisting}[style=twmiTraceRaw]
connected_components_with_stats(
  image_index=6, threshold_mode="otsu", threshold_value=127,
  max_components=200, connectivity=8)
\end{lstlisting}
\end{trajKeep}
\trajStepImage{1.40in}
  {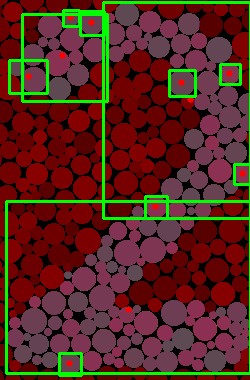}
  {Otsu components mix target circles with background structure.}

\trajModelStepHeader{Step 10}{inrange\_color}{\trajScoreZero}
\begin{trajKeep}
\begin{lstlisting}[style=twmiTraceRaw]
inrange_color(
  image_index=6,
  param={"upper_r":255, "lower_b":100,
         "upper_g":150, "lower_g":50,
         "lower_r":100, "upper_b":255})
\end{lstlisting}
\end{trajKeep}
\trajNoImage{\textbf{Tool call failed:} within \texttt{param}, the function
requires \texttt{lower} and \texttt{upper} arrays; the per-channel
\texttt{lower\_b} / \texttt{upper\_b} keys are invalid.}

\trajModelStepHeader{Step 11}{answer}{\trajScoreNA}
\begin{trajKeep}
\begin{lstlisting}[style=twmiTraceRaw]
<answer>79</answer>
\end{lstlisting}
\end{trajKeep}

\trajAssessment{The color-space conversions and crops are locally reasonable,
but the trajectory never constructs a target-color mask.  Otsu components mix
the digit with background circles, so the resulting count is unreliable and
yields 79 instead of 152.}

\vspace{8pt}
\trajBar{trajGreenBg}{Verified correct trajectory}

\trajVerifiedStep
  {Step 1}{inrange\_color}
  {HSV $[78,1,1]$--$[87,255,255]$ isolates the cyan circles.}
  {1.20in}
  {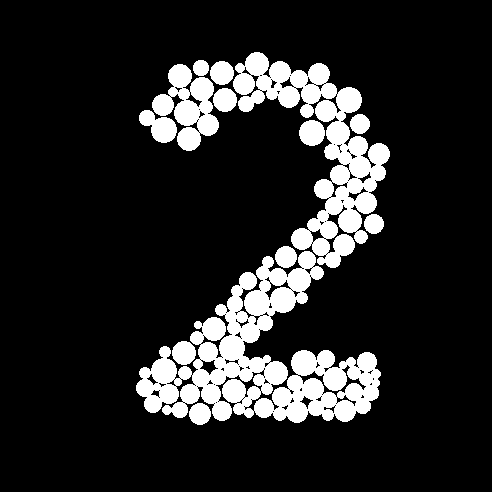}
  {Target-color mask.}

\trajVerifiedStep
  {Step 2}{distance\_transform}
  {Create one distance maximum near each circle center.}
  {1.20in}
  {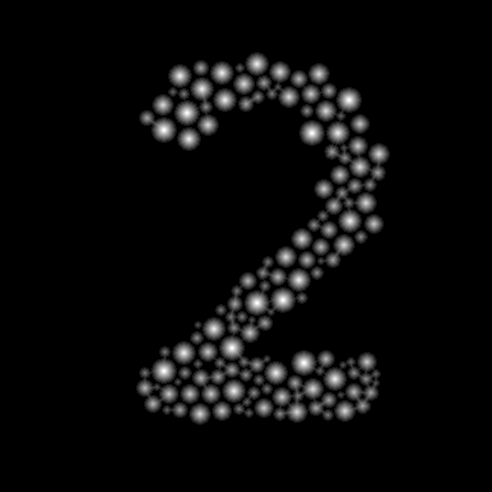}
  {Distance field.}

\trajVerifiedStep
  {Step 3}{peak\_local\_max}
  {Detect 147 center seeds.}
  {1.20in}
  {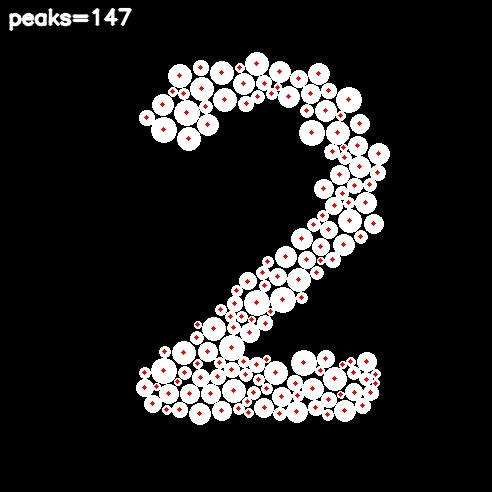}
  {147 detected peaks.}

\trajVerifiedStep
  {Step 4}{watershed}
  {Segment and confirm 147 circle instances.}
  {1.20in}
  {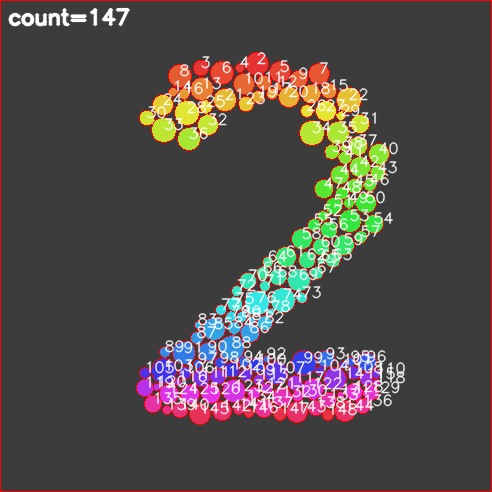}
  {147 segmented regions.}

\trajField{Answer derivation}{Image~1 gives $x=5$ and Image~2 gives $q=147$;
hence $x+q=152$.}
\end{trajCase}

\twmiNeed{1.2in}
\begin{trajCase}
\subsection{Case 3: Shape and Color}
\trajCaseRule
\twmiImages{%
\noindent\begin{minipage}{\linewidth}
  \noindent
  \trajInputImage{0.28\linewidth}{2.05in}{Figures/examples/shape_color_0121/orig_0.jpg}
  \hfill
  \trajInputImage{0.225\linewidth}{2.05in}{Figures/examples/shape_color_0121/orig_1.jpg}
  \hfill
  \trajInputImage{0.225\linewidth}{2.05in}{Figures/examples/shape_color_0121/orig_2.jpg}
  \hfill
  \trajInputImage{0.225\linewidth}{2.05in}{Figures/examples/shape_color_0121/orig_3.jpg}
  \par\smallskip
  \noindent\makebox[0.28\linewidth][c]{Image 1}\hfill
  \makebox[0.225\linewidth][c]{Image 2}\hfill
  \makebox[0.225\linewidth][c]{Image 3}\hfill
  \makebox[0.225\linewidth][c]{Image 4}\par
\end{minipage}}\par\penalty\twmiSplitPenalty
\vspace{6pt}\nopagebreak[4]
\trajCaseMeta
  {Kimi-K2.5}{Tool}
  {Please identify which of the following options shows the missing part in
   Image~1? A. Image~2, B. Image~3, C. Image~4}
  {C}{C}{\trajCorrect}{1}

\trajBar{trajBlueBg}{Original model output}

\trajModelStepHeader{Step 1}{multi\_absdiff}{\trajScoreZero}
\begin{lstlisting}[style=twmiTraceRaw]
<think>
I'll analyze the images to identify which option
shows the missing part in Image 1. Let me compare
the images carefully.
</think>

multi_absdiff(image_a_index=1, image_b_index=2,
              label="Compare Image 1 and Image 2")
multi_absdiff(image_a_index=1, image_b_index=3,
              label="Compare Image 1 and Image 3")
multi_absdiff(image_a_index=1, image_b_index=4,
              label="Compare Image 1 and Image 4")
\end{lstlisting}
\trajNoImage{\textbf{Tool call failed:} \texttt{multi\_absdiff} requires equal-size
inputs, but Image~1 is $891\times892$ and Images~2--4 are approximately
$384\times245$.}

\trajModelStepHeader{Step 2}{multi\_concat}{\trajScoreZero}
\begin{lstlisting}[style=twmiTraceRaw]
<think>
The images are different sizes. Image 1 is much
larger (891x892) while Images 2, 3, and 4 are
smaller (around 384x245). This appears to be a
puzzle piece matching problem.

Let me examine the shapes more carefully by
looking at the differences between Images 2, 3,
and 4:
</think>

multi_concat(
  image_indices=[2,3,4],
  param={"axis":"horizontal"},
  label="Compare Images 2, 3, and 4 side by side")
\end{lstlisting}
\trajStepImage{1.72in}
  {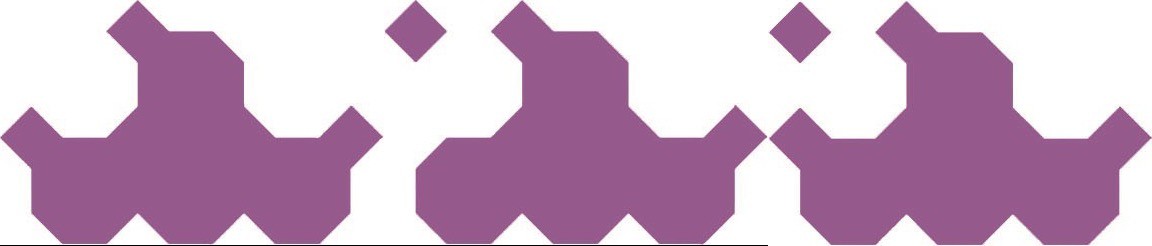}
  {The retained strip omits Image 4 and includes the wrong source set.}

\trajModelStepHeader{Step 3}{answer}{\trajScoreNA}
\begin{lstlisting}[style=twmiTraceRaw]
<think>
Now I can clearly see the differences between the
three options:

- **Image 2** (left): Base shape without the
  diamond piece and without the left protrusion
- **Image 3** (middle): Base shape with the
  diamond piece but missing the left protrusion
- **Image 4** (right): Base shape with both the
  diamond piece AND the left protrusion

Looking at Image 1, the white/missing area in the
upper right portion requires a piece that has:
1. A diamond shape
2. A left-side protrusion that matches the contour

Only **Image 4** contains both of these features -
the diamond in the upper left and the extension
on the left side that would fit into the white
cutout area of Image 1.
</think>

<answer>C</answer>
\end{lstlisting}

\trajAssessment{All direct-difference calls fail, and the retained concatenation
only places candidate appearances side by side without aligning them to the
missing region.  The textual comparison happens to select C, but the visual
trace never tests the candidates against Image~1's missing region.}

\vspace{8pt}
\trajBar{trajGreenBg}{Verified correct trajectory}

\trajVerifiedStep
  {Step 1}{multi\_find\_homography}
  {Overlay Image~2: the upper diamond remains unfilled.}
  {1.26in}
  {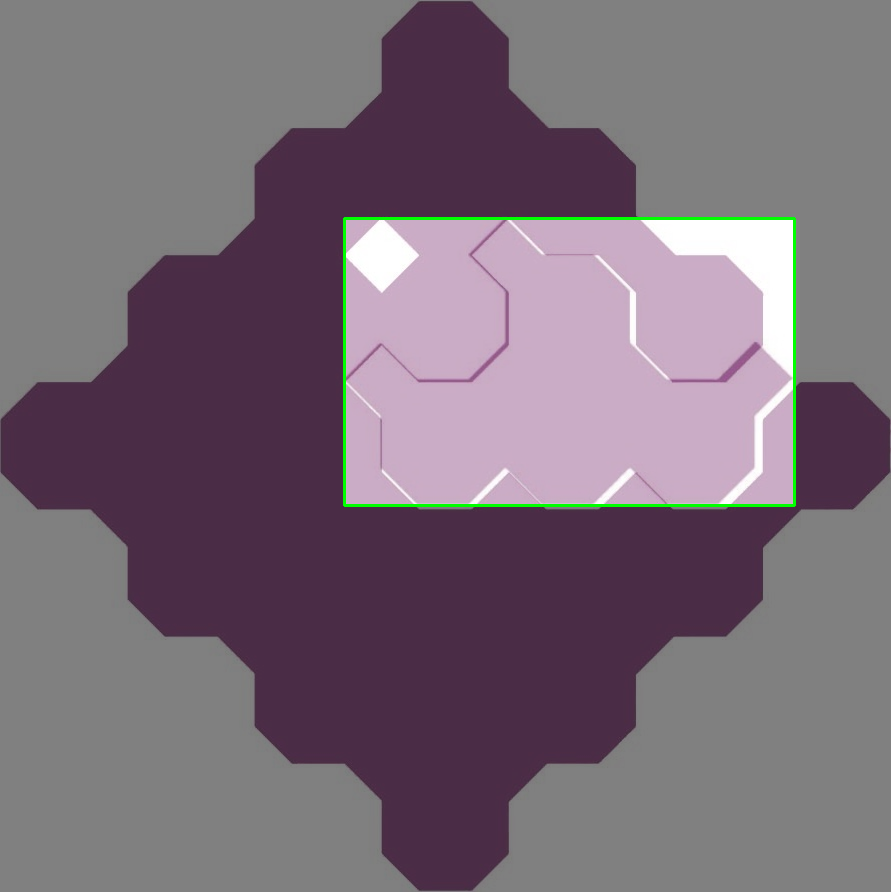}
  {Candidate A leaves a visible gap.}

\trajVerifiedStep
  {Step 2}{multi\_find\_homography}
  {Overlay Image~3: the left-middle diamond remains unfilled.}
  {1.26in}
  {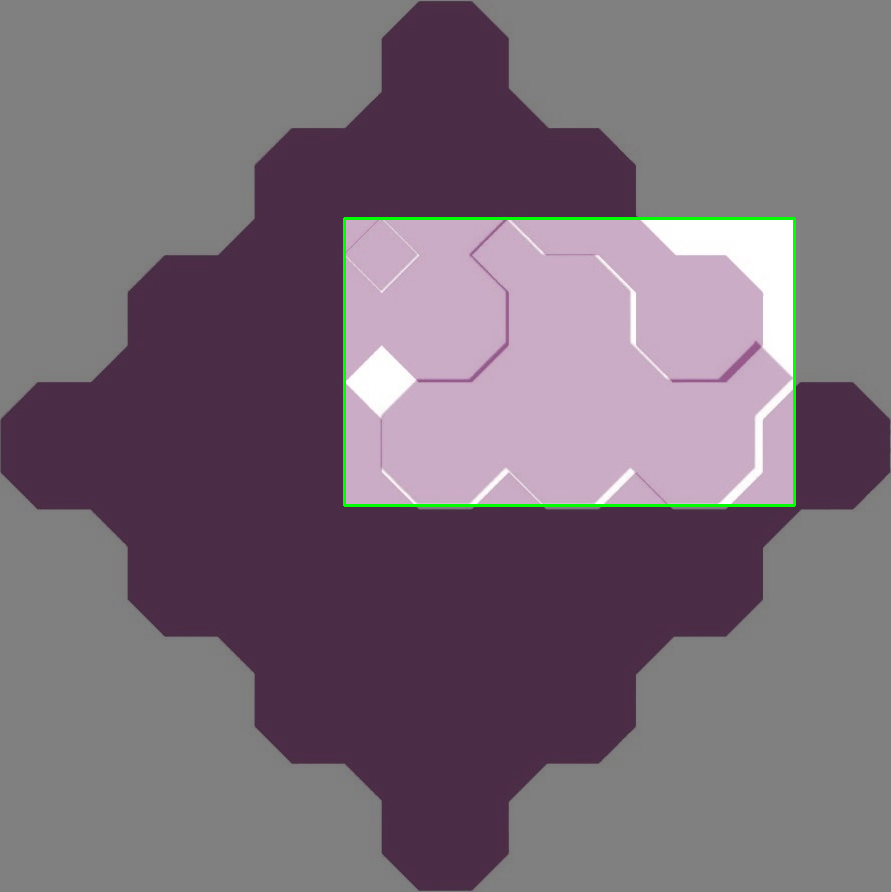}
  {Candidate B leaves a visible gap.}

\trajVerifiedStep
  {Step 3}{multi\_find\_homography}
  {Overlay Image~4: both protrusions and the body align~\mbox{continuously}.}
  {1.26in}
  {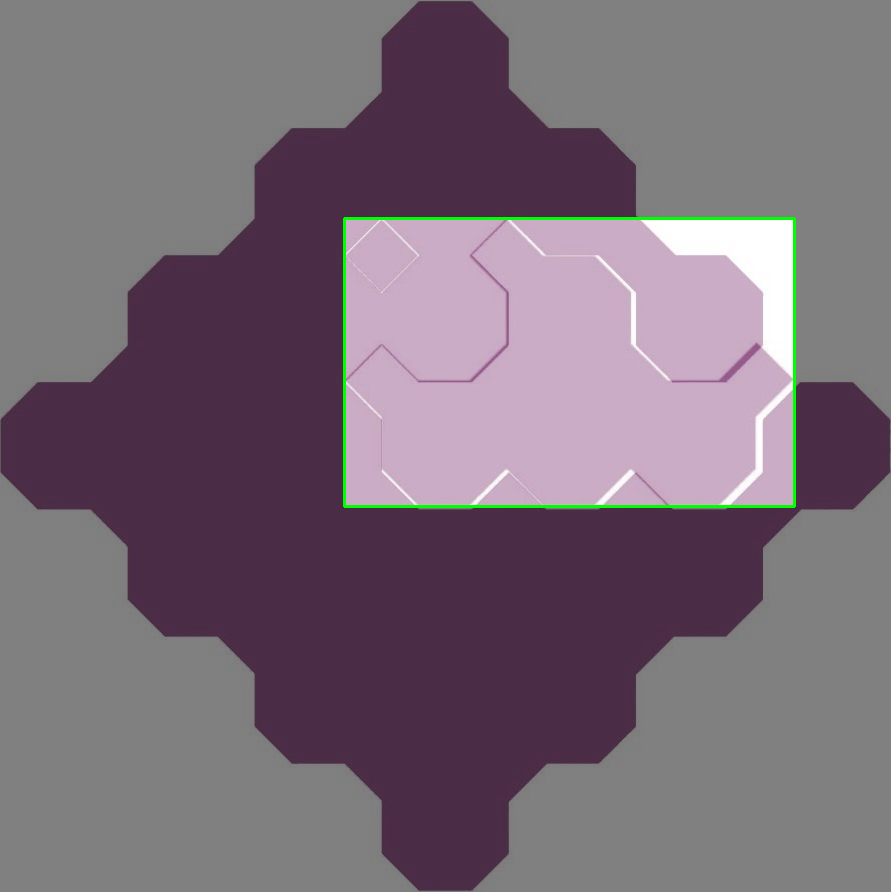}
  {Candidate C completes the missing region.}
\end{trajCase}

\twmiNeed{1.2in}
\begin{trajCase}
\subsection{Case 4: OCR}
\trajCaseRule
\twmiImages{%
\noindent\begin{minipage}{\linewidth}
  \noindent
  \trajInputImage{0.94\linewidth}{0.72in}{Figures/examples/ocr_0087/orig_0.jpg}
  \par\smallskip
  \noindent\makebox[0.94\linewidth][c]{Image 1}\par
  \vspace{5pt}
  \noindent\hfill
  \trajInputImage{0.43\linewidth}{2.45in}{Figures/examples/ocr_0087/orig_1.jpg}
  \hfill\mbox{}\par\smallskip
  \noindent\makebox[\linewidth][c]{Image 2}\par
\end{minipage}}\par\penalty\twmiSplitPenalty
\vspace{6pt}\nopagebreak[4]
\trajCaseMeta
  {Thyme}{Code}
  {What are the texts in the image? Enclose the text of each image in double
   quotes, separated by commas.}
  {``Gifts of candlesticks and'', ``where my mother settled , and eventually
   died in 1926''}
  {The cropped image enhances the visibility of the text, confirming the
   additional text in the second image: ``when 26469169, and 649169 in 1992.''
   Combining this with the text from the first image, the complete text reads:
   ``Gifts of candlesticks and when 26469169, and 649169 in 1992.'' The cropping
   process has effectively clarified the text, allowing for accurate
   interpretation.}
  {\trajWrong}{1}

\trajBar{trajBlueBg}{Original model output}

\trajModelStepHeader{Step 1}{}{\trajScoreZero}
\begin{lstlisting}[style=twmiTraceRaw]
<think>
To extract the text from the image, I need to
focus on the handwritten text visible in both
images. The first image shows "Gifts of
candlesticks and," while the second image contains
additional text that appears to be "when 26469169,
and 649169 in 1992." The text in the second image
is slanted and somewhat difficult to read due to
its angle and size. Cropping and zooming in on
this specific area will help improve clarity and
readability.

To achieve this, I will crop the second image to
focus on the text area. The coordinates for
cropping can be estimated based on the visible
text's position. The cropped section should be
around the middle-right part of the image where
the text is located. This will help in isolating
the text and making it easier to interpret.

Here is the Python code to crop and zoom in on the
relevant section of the second image:

<code>
from PIL import Image

# Load the second image
image_path = "image_2.png"
img = Image.open(image_path)

# Crop the image to focus on the text area
# Estimated coordinates for the text area in the
# second image
x1, y1, x2, y2 = 200, 100, 800, 700
cropped_img = img.crop((x1, y1, x2, y2))

# Save the cropped image with a random suffix
random_suffix = "cropped"
output_filename = f"image_2_{random_suffix}.png"
output_path = "/mnt/data/temp_processed_images/" + output_filename
cropped_img.save(output_path)

# Print the path of the saved cropped image
print(output_path)
</code>
</think>
\end{lstlisting}
\trajNoImage{No output image was produced by this code round.}

\trajModelStepHeader{Step 2}{answer}{\trajScoreNA}
\begin{lstlisting}[style=twmiTraceRaw]
<answer>
The cropped image enhances the visibility of the
text, confirming the additional text in the
second image: "when 26469169, and 649169 in 1992."
Combining this with the text from the first image,
the complete text reads: "Gifts of candlesticks
and when 26469169, and 649169 in 1992." The
cropping process has effectively clarified the
text, allowing for accurate interpretation.
</answer>
\end{lstlisting}

\trajAssessment{The single code round processes only Image~2 and produces no
output image.  Its crop neither corrects the rotation and orientation nor
enhances the low contrast, leaving the claimed transcription unsupported and
incorrect.}

\vspace{8pt}
\trajBar{trajGreenBg}{Verified correct trajectory}

\trajVerifiedStep
  {Step 1}{convertscaleabs}
  {Brighten Image~1.}
  {1.10in}
  {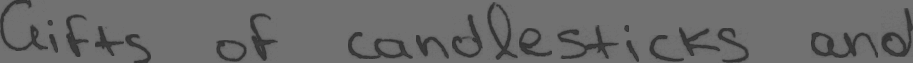}
  {Image 1 brightened.}

\trajVerifiedStep
  {Step 2}{autocontrast}
  {Stretch Image~1 contrast.}
  {1.10in}
  {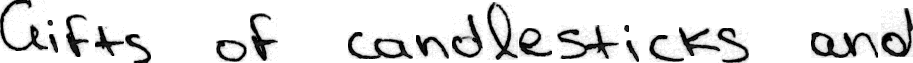}
  {Image 1 contrast enhanced.}

\trajVerifiedStep
  {Step 3}{threshold}
  {Binarize Image~1.}
  {1.10in}
  {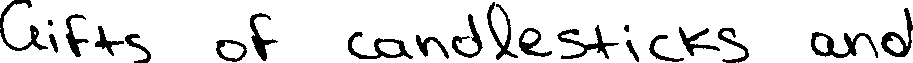}
  {Image 1 binarized.}

\trajVerifiedStep
  {Step 4}{rotate}
  {Rotate Image~2 clockwise by $52^\circ$.}
  {1.82in}
  {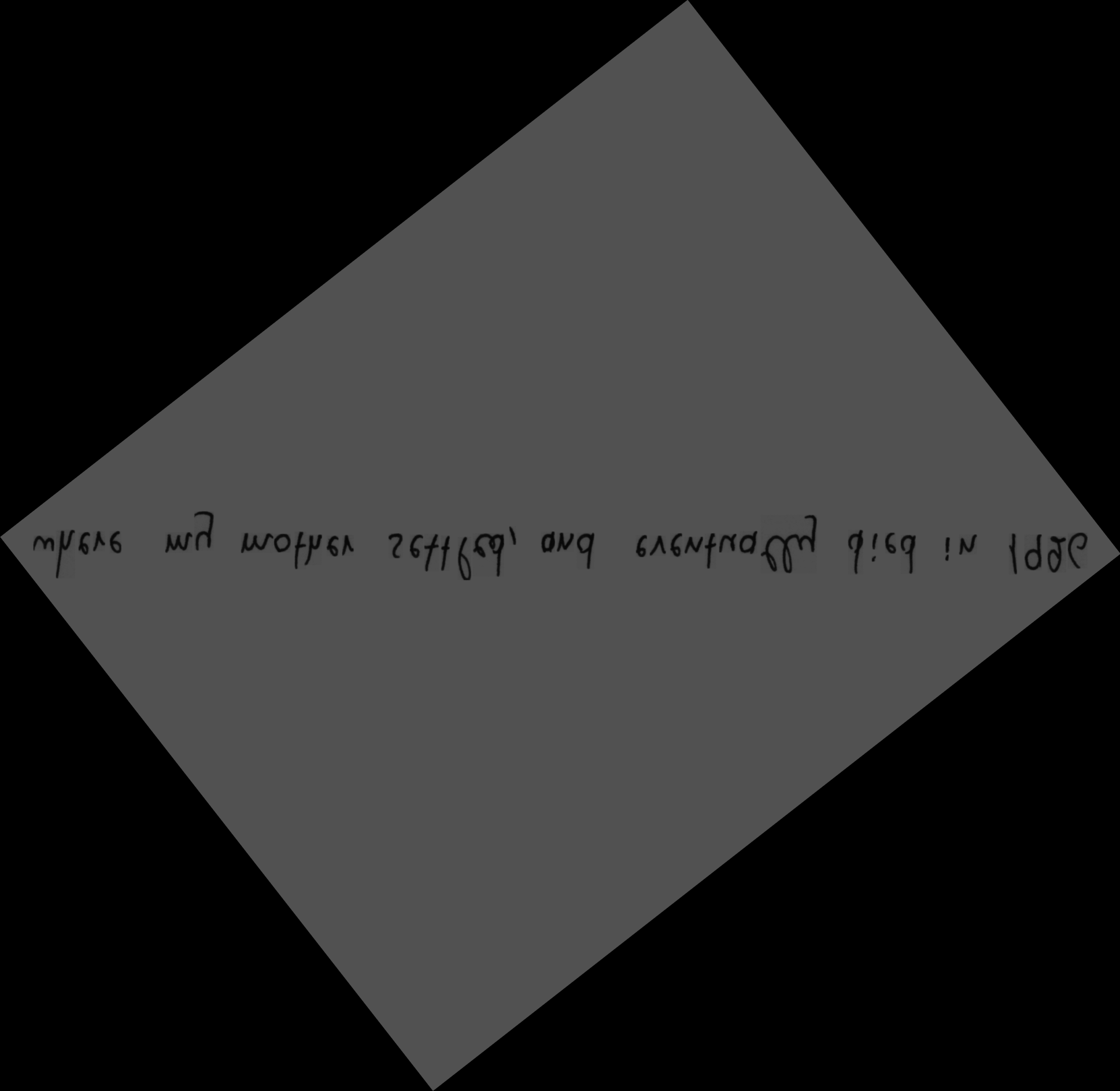}
  {Image 2 rotated.}

\trajVerifiedStep
  {Step 5}{flip}
  {Vertically flip Image~2.}
  {1.82in}
  {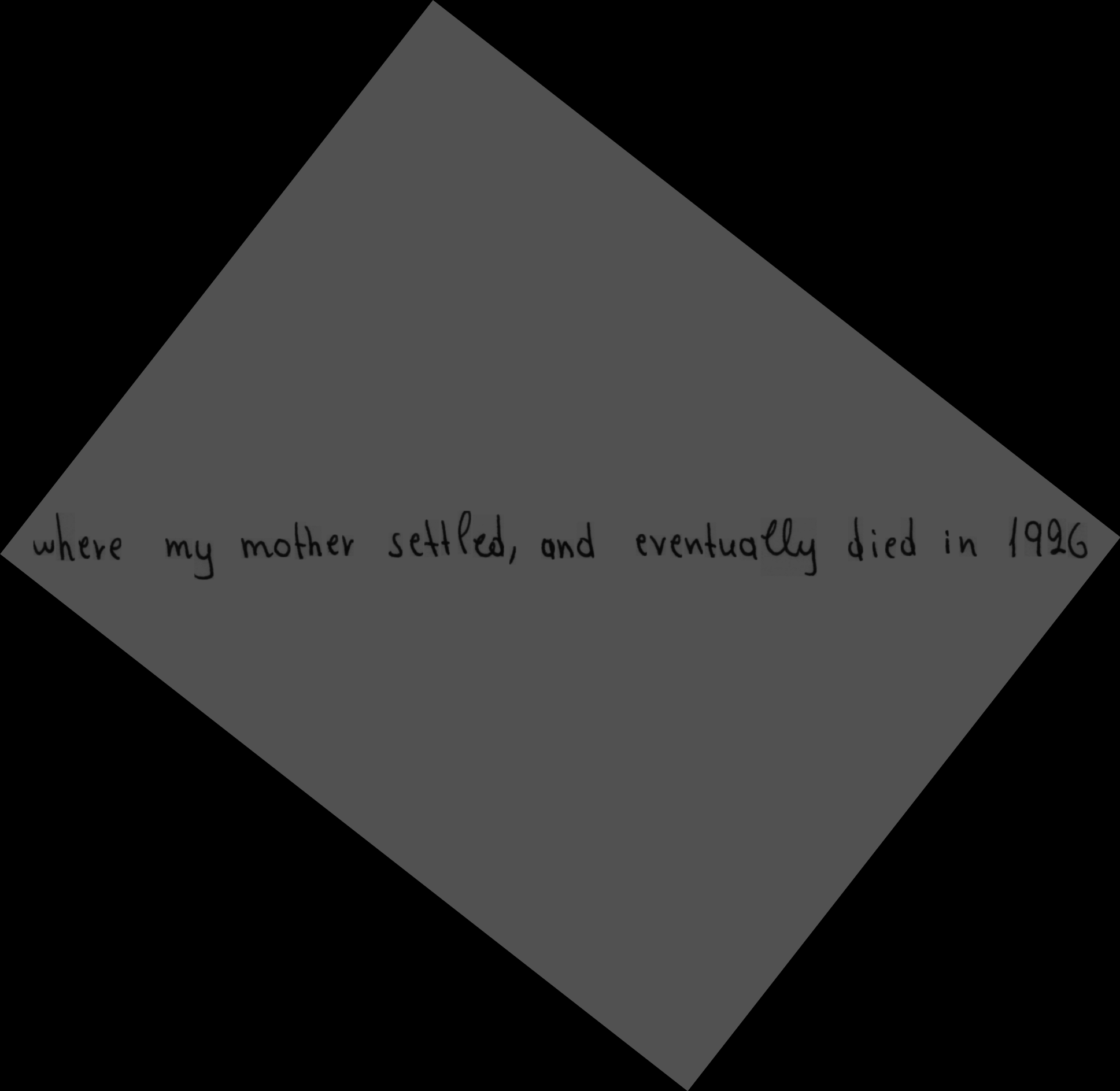}
  {Image 2 flipped.}

\trajVerifiedStep
  {Step 6}{convertscaleabs}
  {Brighten the corrected Image~2.}
  {1.82in}
  {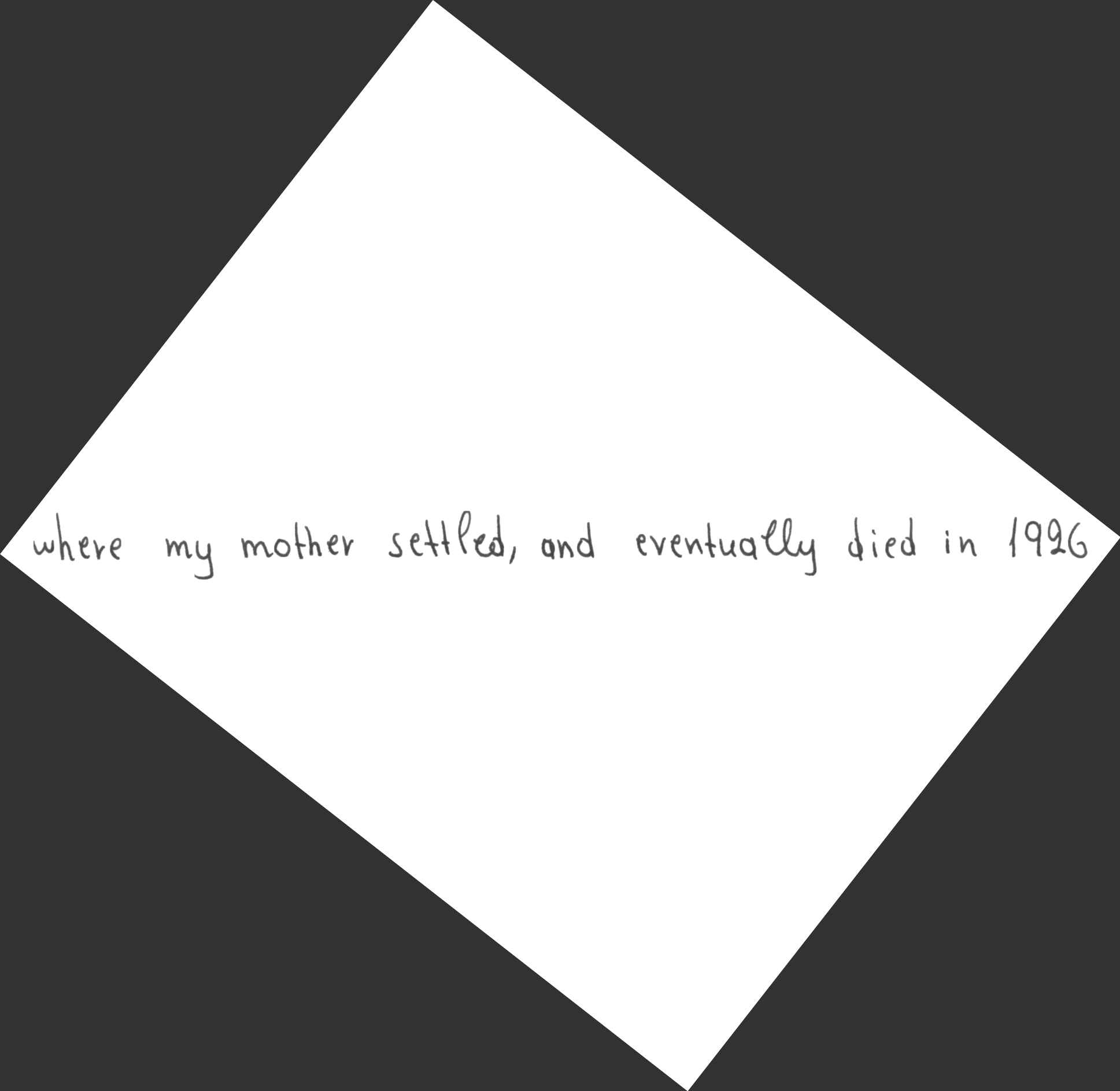}
  {Image 2 brightened.}

\trajVerifiedStep
  {Step 7}{autocontrast}
  {Stretch Image~2 contrast.}
  {1.82in}
  {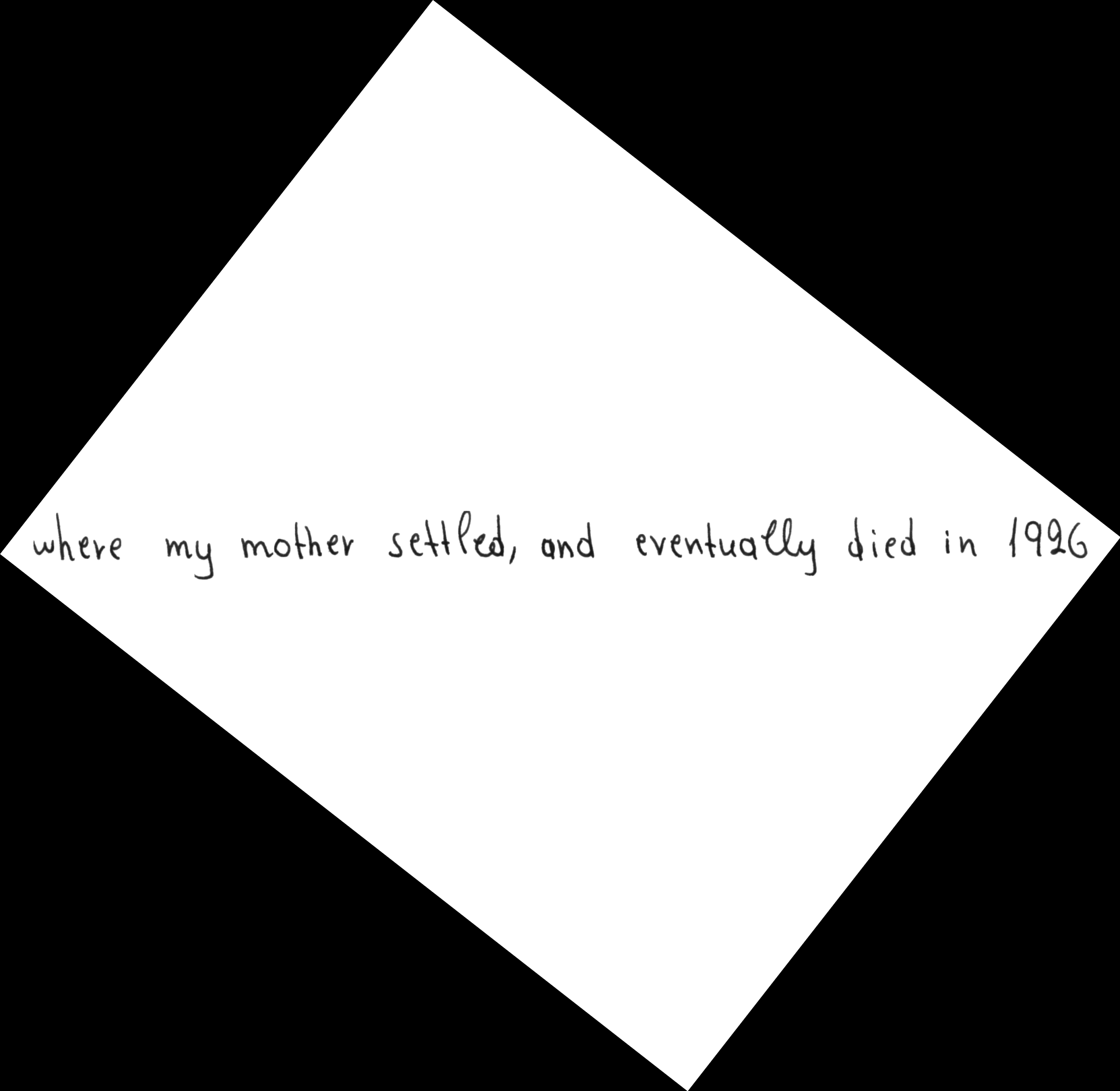}
  {Image 2 contrast enhanced.}

\trajVerifiedStep
  {Step 8}{threshold}
  {Binarize Image~2 for the final reading.}
  {1.82in}
  {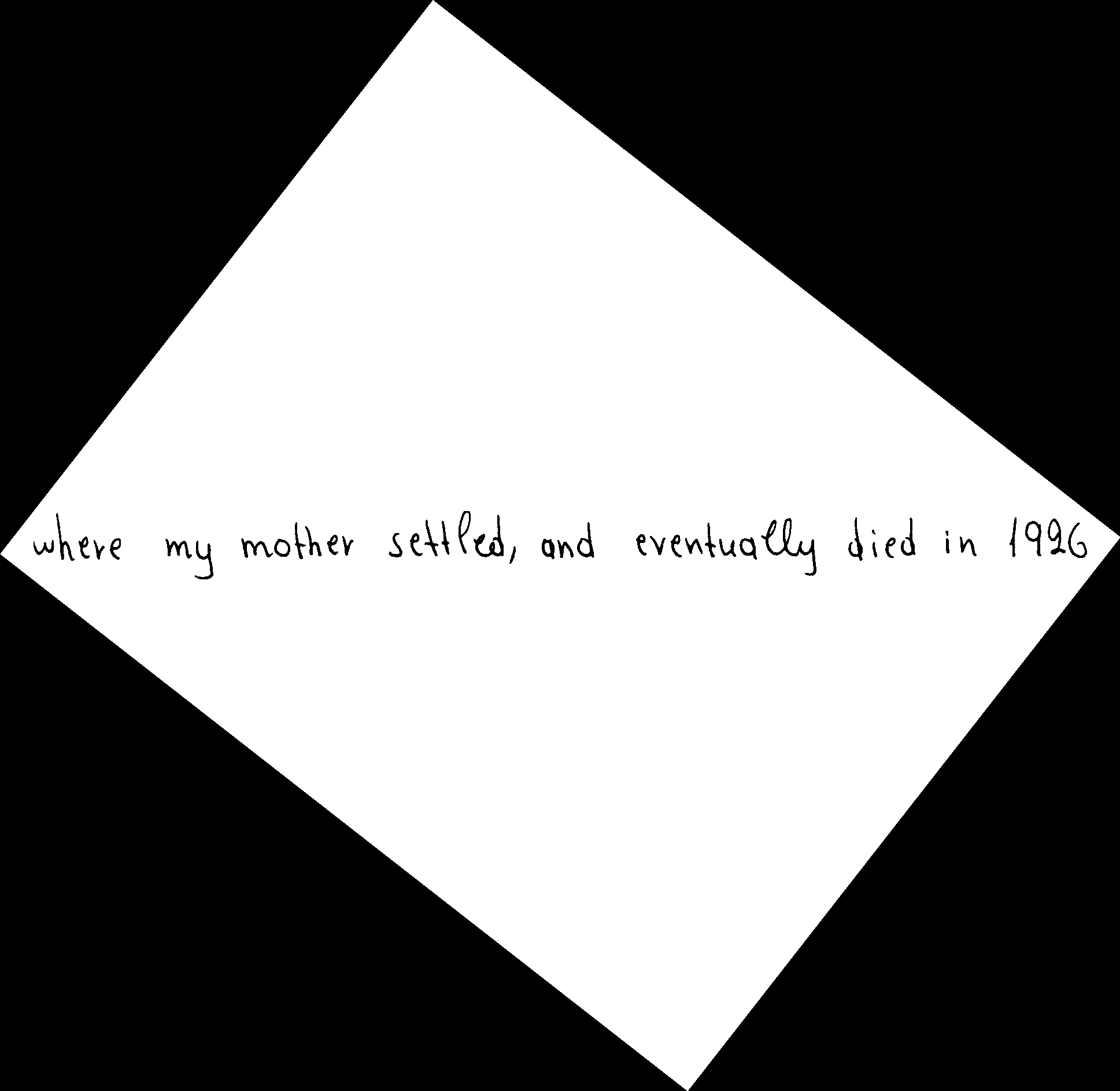}
  {Image 2 binarized.}
\end{trajCase}

\twmiNeed{1.2in}
\begin{trajCase}
\subsection{Case 5: Template Search}
\trajCaseRule
\twmiImages{%
\noindent\begin{minipage}{\linewidth}
  \noindent
  \trajInputImage{0.82\linewidth}{2.55in}{Figures/examples/search_0049/orig_0.jpg}
  \hfill
  \trajInputImage{0.14\linewidth}{1.15in}{Figures/examples/search_0049/orig_1.jpg}
  \par\smallskip
  \noindent\makebox[0.82\linewidth][c]{Image 1}\hfill
  \makebox[0.14\linewidth][c]{Image 2}\par
\end{minipage}}\par\penalty\twmiSplitPenalty
\vspace{6pt}\nopagebreak[4]
\trajCaseMeta
  {GPT-5.4-Thinking}{Tool Search}
  {Find the row and column of Image~2 in Image~1, only answer
  with two numbers (starting from index 1), separated by a comma.}
  {5,17}{5,17}{\trajCorrect}{3}

\trajBar{trajBlueBg}{Original model output}

\trajModelStepHeader{Step 1}{tool\_search}{\trajScoreNA}
\begin{trajKeep}
\begin{lstlisting}[style=twmiTraceRaw]
tool_search(
  category="any", max_results=5,
  query="template matching find small image inside larger image")
\end{lstlisting}
\end{trajKeep}

\trajModelStepHeader{Step 2}{multi\_template\_match}{\trajScoreOne}
\begin{trajKeep}
\begin{lstlisting}[style=twmiTraceRaw]
multi_template_match(
  image_index=1, template_image_index=2,
  label="Locate Image 2 inside Image 1",
  param={"method":"ccoeff_normed", "top_k":5})
\end{lstlisting}
\end{trajKeep}
\trajStepImage{1.30in}
  {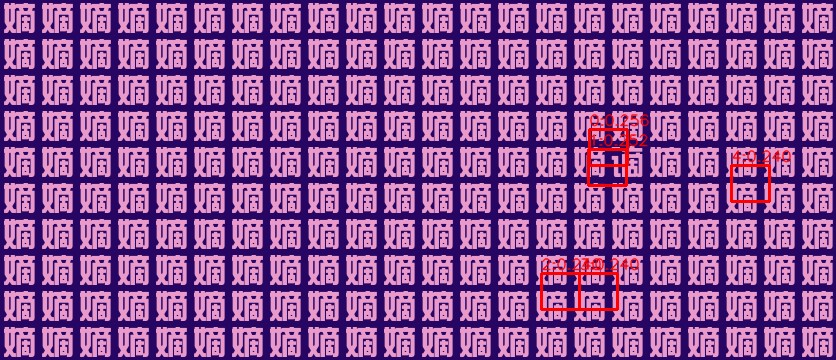}
  {Initial template-match candidates.}

\trajModelStepHeader{Step 3}{tool\_search}{\trajScoreNA}
\begin{trajKeep}
\begin{lstlisting}[style=twmiTraceRaw]
tool_search(
  category="single", max_results=5,
  query="threshold grayscale binary invert colorspace gray")
\end{lstlisting}
\end{trajKeep}

\trajModelStepHeader{Step 4}{colorspace\_gray}{\trajScoreOne}
\begin{lstlisting}[style=twmiTraceRaw]
<think>
**Preparing image comparison strategy**

Now that I have thresholding and grayscale tools,
I can try making both images binary and then use
multi_template_match or compare cropped candidates.
Maybe invert the template image and threshold both
to isolate the character shape. Since the template
is on white background and image1 on dark
background, thresholding in grayscale with invert
should yield white character on black for both, or
vice versa.

I need exact location, so a good plan: convert
image1 and image2 to grayscale, threshold image1
maybe with binary or otsu to isolate bright text,
threshold image2 to isolate dark text with invert
true. Then run multi_template_match on these
processed binary images.
</think>

colorspace_gray(
  image_index=1, label="Grayscale main image", param={})
\end{lstlisting}
\trajStepImage{1.30in}
  {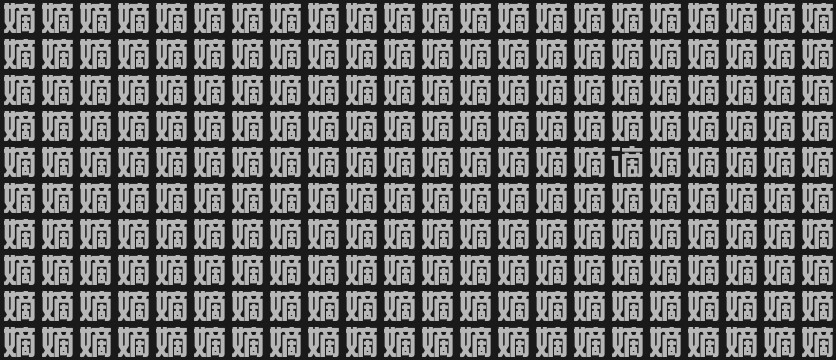}
  {Grayscale main image.}

\trajModelStepHeader{Step 5}{colorspace\_gray}{\trajScoreOne}
\begin{trajKeep}
\begin{lstlisting}[style=twmiTraceRaw]
colorspace_gray(
  image_index=2, label="Grayscale template image", param={})
\end{lstlisting}
\end{trajKeep}
\trajStepImage{0.82in}
  {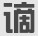}
  {Grayscale template image.}

\trajModelStepHeader{Step 6}{threshold}{\trajScoreOne}
\begin{lstlisting}[style=twmiTraceRaw]
<think>
I'll binarize both images so the character shapes
match in polarity, then run template matching again
on the binary versions to get the exact cell.
</think>

threshold(
  image_index=4, label="Binary main image",
  param={"mode":"otsu", "color_mode":"grayscale",
         "invert":false})
\end{lstlisting}
\trajStepImage{1.30in}
  {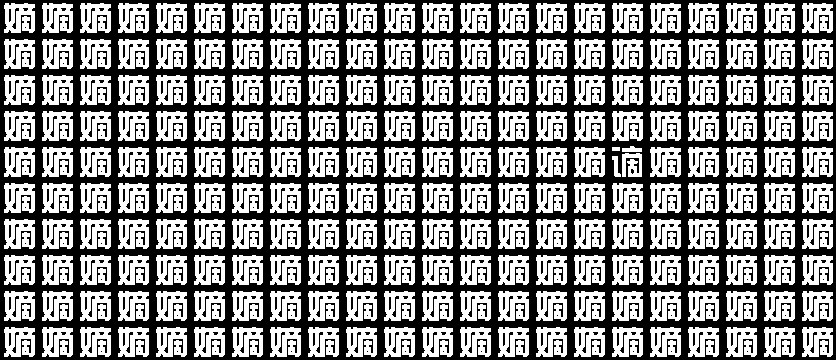}
  {Binary main image.}

\trajModelStepHeader{Step 7}{threshold}{\trajScoreOne}
\begin{trajKeep}
\begin{lstlisting}[style=twmiTraceRaw]
threshold(
  image_index=5, label="Binary template image",
  param={"mode":"otsu", "color_mode":"grayscale",
         "invert":true})
\end{lstlisting}
\end{trajKeep}
\trajStepImage{0.82in}
  {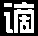}
  {Binary template image with matching polarity.}

\trajModelStepHeader{Step 8}{multi\_template\_match}{\trajScoreOne}
\begin{lstlisting}[style=twmiTraceRaw]
<think>
The binary versions should align by shape better.
I'll run template matching on the thresholded
images to locate the exact occurrence.
</think>

multi_template_match(
  image_index=6, template_image_index=7,
  label="Locate binary template inside binary main image",
  param={"method":"ccoeff_normed", "top_k":10})
\end{lstlisting}
\trajStepImage{1.30in}
  {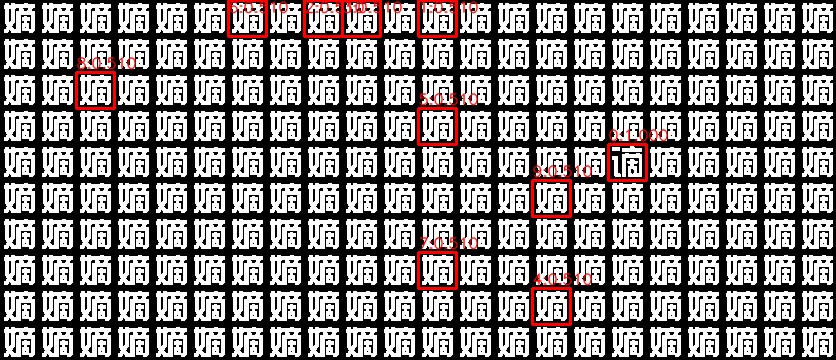}
  {Final binary-template matches.}

\trajModelStepHeader{Step 9}{answer}{\trajScoreNA}
\begin{trajKeep}
\begin{lstlisting}[style=twmiTraceRaw]
5,17
\end{lstlisting}
\end{trajKeep}

\trajAssessment{The initial match supplies coarse candidates.  The model then
searches for normalization tools, converts both inputs to grayscale, aligns
their polarity through complementary threshold settings, and correctly
localizes the target at row 5, column 17.}

\vspace{8pt}
\trajBar{trajGreenBg}{Verified correct trajectory}

\trajVerifiedStep
  {Step 1}{colorspace\_gray}
  {Place the grid and query tile in the same color space.}
  {1.48in}
  {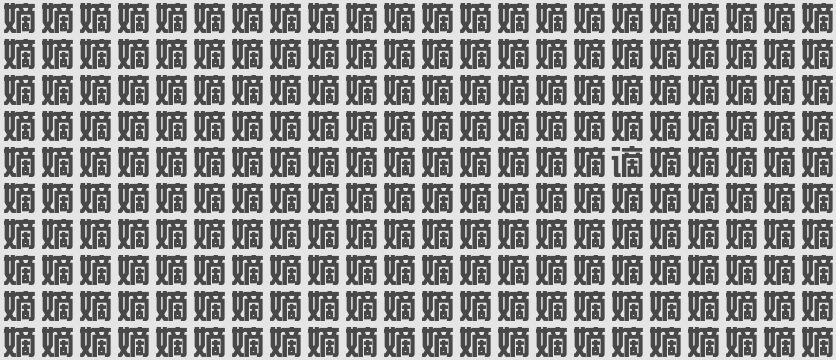}
  {Normalized grayscale grid.}

\trajVerifiedStep
  {Step 2}{multi\_template\_match}
  {The best box begins at $(608,144)$ with score $0.999999$.}
  {1.48in}
  {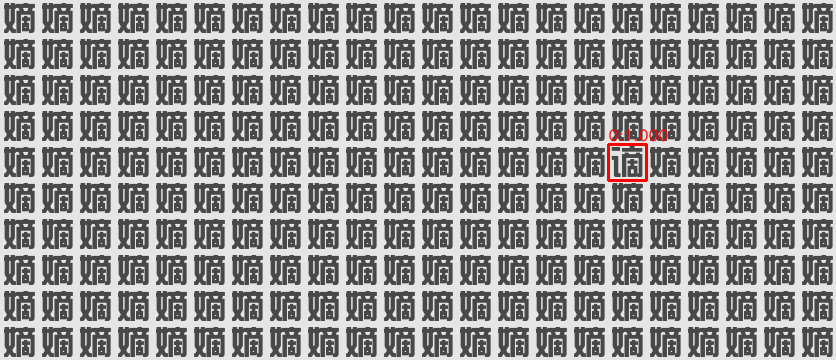}
  {Correct template-match box.}

\trajField{Answer derivation}{Each cell is $38\times36$ px, so
$144/36+1=5$ and $608/38+1=17$.}
\end{trajCase}

\renewcommand{\twmiLstStartPenalty}{0}
\renewcommand{\twmiLstEndPenalty}{0}
\section{Prompt Templates}
\label{app:prompt_templates}
\makeatletter
\ifdefined\twmiSavedBreakParams \twmiSavedBreakParams \@secpenalty=\z@ \fi
\makeatother

\begingroup
\setlength{\parindent}{0pt}

\newcommand{\promptBlockHeading}[1]{%
  \par\addvspace{4pt}%
  \noindent\textbf{\color{black}#1}\par\nobreak\vspace{1pt}%
}

\newcommand{\promptProtocolHeading}[1]{%
  \twmiNeed{0.55in}%
  \par\noindent
  \begingroup
  \setlength{\fboxsep}{4pt}%
  \fcolorbox{trajBorder}{trajBlueBg}{%
    \parbox{\dimexpr\linewidth-2\fboxsep-2\fboxrule\relax}{%
      \textbf{\color{trajBlue}#1}%
    }%
  }%
  \endgroup
  \par\vspace{4pt}%
}

\newcommand{\promptVariantHeading}[1]{%
  \twmiNeed{0.5in}%
  \par\addvspace{4pt}%
  \noindent
  \begingroup
  \setlength{\fboxsep}{4pt}%
  \colorbox{trajBlueBg}{%
    \parbox{\dimexpr\linewidth-2\fboxsep\relax}{%
      \textbf{\color{trajBlue}#1}%
    }%
  }%
  \endgroup
  \par\vspace{4pt}%
}

This section reproduces the prompt templates used by the four inference
protocols and by the IS and SCS judges. 
For Tool and Tool Search, the native function-calling and local XML variants
are shown separately.  For Code, the shared API template and the two local-model
templates are shown separately because the Thyme and DeepEyesV2 system prompts
are not identical.

\subsection{Inference Protocols}

\promptProtocolHeading{Direct}
\trajCaseRule

No system message is used.  The image-block placeholder denotes the repeated
sequence consisting of the literal label \texttt{[Image i]} followed by the
corresponding image, in input~order.

\twmiNeed{0.9in}
\promptBlockHeading{User message}
\begin{lstlisting}[style=twmiTraceRaw]
{image_blocks}
{question}
\end{lstlisting}
\trajCaseRule

\promptProtocolHeading{Tool}

Native and local Tool runners expose the same tools and argument semantics.
They differ only in serialization: native-capable APIs receive schemas through
the request \texttt{tools} field, whereas local models emit equivalent XML
\texttt{<tool\_log>} calls.

\promptVariantHeading{Native function calling}
\trajCaseRule

The following system message is used by the native function-calling runners.
The callable tool definitions are supplied separately in the request's
\texttt{tools} field.

\twmiNeed{0.9in}
\promptBlockHeading{System message}
\begin{lstlisting}[style=twmiTraceRaw]
You are a multimodal reasoning agent that solves visual questions step by step.

You have access to:
{tool_descriptions_or_schema}

## Image Management

- Original input images use the indices shown in the user message.
- Image 1 - {last_original_image_index} = original input image
- Image {first_generated_image_index}, {second_generated_image_index}, {third_generated_image_index} ... = processed images (created by tools)
- Each tool creates a NEW image with the next available index.
- Generated images are saved as transformed_image_<image_index>.png
- After each operation, you'll see the new image and its index

## Workflow (ReAct Pattern)

For each step:
1. **Think**: What do I need to do?
2. **Act**: Use tools
3. **Observe**: Look at the results
4. **Repeat** until you have the answer
5. **Answer**: Give your final answer

## Critical Rules (IMPORTANT!)

1. **Do NOT mix action and answer**:
   - If you use tool, do NOT include <answer> in the same response
   - Wait for results first, then answer
   - <answer> only appears when you're completely done

2. **After tools, you'll see**:
   - The image results of your operations and new image index
   - Review these before continuing

3. **Image indexing is simple**:
   - Original input images occupy the first several indices shown in the user message
   - Tool-generated images use the later indices in creation order
   - Use the right image_index for each tool

4. **Crop / zoom_in coordinates (absolute pixels)**:
   - param MUST be {"x1": ..., "y1": ..., "x2": ..., "y2": ...}
   - These are absolute pixel coordinates in the source image's pixel grid.
     (x1, y1) is the inclusive top-left corner; (x2, y2) is the exclusive bottom-right corner.
   - Constraints: 0 <= x1 < x2 <= image_width, 0 <= y1 < y2 <= image_height.
   - If the image dimensions are unknown, call get_image_size first.

5. **ALWAYS use tools, NEVER guess**:
   - Use image tools to examine the image carefully
   - Do NOT make up information!

## Tips for Success

✅ **DO**:
- Think step by step
- Use simple, clear tool calls
- Wait for results before answering
- Use image_index correctly

❌ **DON'T**:
- Don't put <answer> with tool use in same response
- Don't guess facts - inspect the images with tools
- Don't use wrong image_index
- Don't forget to specify required arguments
\end{lstlisting}

\twmiNeed{0.9in}
\promptBlockHeading{Tool schemas}
\begin{lstlisting}[style=twmiTraceRaw]
{tool_schema}
\end{lstlisting}

\twmiNeed{0.9in}
\promptBlockHeading{User message}
\begin{lstlisting}[style=twmiTraceRaw]
{input_images}
[{image_labels}: original inputs]

{question}
\end{lstlisting}
\trajCaseRule

\promptVariantHeading{Local XML tool calling}
\trajCaseRule

The local DeepEyesV2 and Thyme runners use the following XML tool-call
variant.  Their tool-specific usage examples and schemas occupy the indicated
placeholder.

\twmiNeed{0.9in}
\promptBlockHeading{System message}
\begin{lstlisting}[style=twmiTraceRaw]
You are a multimodal reasoning agent that solves visual questions step by step.

You have access to:
1. **Single Image tools** (via XML tool_log): colorspace_gray, colorspace_hsv, colorspace_lab, resize, rotate, translate, flip, blur, threshold, morphology, gradients, canny, pyramid, contours, draw_line, contour_area, arc_length, approx_poly, histogram, dft, template_match, hough_lines, hough_circles, watershed, distance_transform, peak_local_max, grabcut, features, denoise, inpaint, inrange_color, crop, zoom_in, floodfill, connected_components_with_stats, convertscaleabs, draw_circle, draw_grid, autocontrast, sharpen, invert, get_image_size
2. **Multi Image tools** (via XML tool_log): multi_arithmetic, multi_absdiff, multi_reduce, multi_bitwise, multi_copyto, multi_addweighted, multi_blendlinear, multi_seamless_clone, multi_concat, multi_find_homography, multi_estimate_affine, multi_ecc_align, multi_phase_correlate, multi_stitcher, multi_optical_flow, multi_background_subtraction, multi_template_match, multi_feature_describe, multi_descriptor_match, multi_stereo_disparity

## Image Management

- Original input images use the indices shown in the user message.
- Image 1 - {last_original_image_index} = original input image
- Image {first_generated_image_index}, {second_generated_image_index}, {third_generated_image_index} ... = processed images (created by tools)
- Each tool creates a NEW image with the next available index.
- Generated images are saved as transformed_image_<image_index>.png
- After each tool, you'll see: "[Image N: crop - description]"

## Workflow (ReAct Pattern)

For each step:
1. **Think**: What do I need to do?
2. **Act**: Use tools
3. **Observe**: Look at the results
4. **Repeat** until you have the answer
5. **Answer**: Give your final answer

## Response Format (Use XML blocks)

Use <think></think> for tool calls:
<think>
Your reasoning. What do you see? What do you need to do next?
</think>

Use <tool_log></tool_log> for tool calls:
<tool_log>
[
  {"tool_name": "get_image_size", "arguments": {"image_index": 1, "param": {}, "label": "Probe original image dimensions."}},
  {"tool_name": "crop", "arguments": {"image_index": 1, "param": {"x1": 214, "y1": 87, "x2": 902, "y2": 615}, "label": "Crop the central-left region of interest."}}
]
</tool_log>

Use <answer></answer> only when you are done:
<answer>
Your final answer.
</answer>

(**If you use <tool_log>, do NOT include <answer> in the same response.**)

## Image Tools - Simple Examples
{tool_descriptions_and_xml_schemas}
## Multiple Tools in One Turn

You can call multiple tools at once:
```
<tool_log>
[
  {"tool_name": "get_image_size", "arguments": {"image_index": 1, "param": {}, "label": "Probe original image dimensions."}},
  {"tool_name": "histogram", "arguments": {"image_index": 1, "param": {"mode": "clahe", "color_mode": "grayscale", "clip_limit": 2.0, "tile_grid_size": [8, 8]}, "label": "Enhance local contrast with CLAHE."}}
]
</tool_log>
```

## Critical Rules (IMPORTANT!)

1. **Do NOT mix action and answer**:
   - If you use <tool_log>, do NOT include <answer> in the same response
   - Wait for results first, then answer
   - <answer> only appears when you're completely done

2. **After tools, you'll see**:
   - Image tools: "[Image 1: crop - description]" + the actual image
   - Review these before continuing

3. **Image indexing is simple**:
   - Original input images occupy the first several indices shown in the user message
   - Tool-generated images use the later indices in creation order
   - Use the right image_index for each tool

4. **Crop / zoom_in coordinates (absolute pixels)**:
   - param MUST be {"x1": ..., "y1": ..., "x2": ..., "y2": ...}.
   - These are absolute pixel coordinates in the source image's pixel grid.
     (x1, y1) is the inclusive top-left corner; (x2, y2) is the exclusive bottom-right corner.
   - Constraints: 0 <= x1 < x2 <= image_width, 0 <= y1 < y2 <= image_height.
   - If the image dimensions are unknown, call get_image_size first.

5. **ALWAYS use tools, NEVER guess**:
   - Use image tools to examine the image carefully
   - Do NOT make up information!

## Tips for Success

✅ **DO**:
- Think step by step in <think>
- Use simple, clear tool calls
- Wait for results before answering
- Use image_index correctly

❌ **DON'T**:
- Don't put <answer> with <tool_log> in same response
- Don't guess facts - inspect the images with tools
- Don't use wrong image_index
- Don't forget to specify required arguments

## Example Workflow

```
Turn 1:
<think>I need to know the image dimensions, then crop the text region and flip it.</think>
<tool_log>
[
  {"tool_name": "get_image_size", "arguments": {"image_index": 1, "param": {}, "label": "Probe original image dimensions."}},
  {"tool_name": "flip", "arguments": {"image_index": 1, "param": {"direction": "horizontal"}, "label": "mirror"}}
]
</tool_log>

Turn 2 (after seeing results):
<think>The cropped image shows X, and flipped image says Y. Now I can answer.</think>
<answer>
The answer is Z based on the operated image.
</answer>
```
\end{lstlisting}
\trajCaseRule

\promptProtocolHeading{Tool Search}

Native and local Tool Search runners expose the same initially callable tools,
tool-search results, and argument semantics.  They differ only in
serialization: native-capable APIs receive the active schemas through the
request \texttt{tools} field, whereas local models emit equivalent XML
\texttt{<tool\_log>} calls and receive newly activated schemas in textual tool~\mbox{observations}.

\promptVariantHeading{Native function calling}
\trajCaseRule

The native function-calling runners use the following system message.  The
active schema set changes after each successful \texttt{tool\_search} call.

\twmiNeed{0.9in}
\promptBlockHeading{System message}
\begin{lstlisting}[style=twmiTraceRaw]
You are a multimodal reasoning agent that solves visual questions step by step.

You have access to:
1. **Default callable tools**: tool_search, get_image_size, crop, zoom_in, resize, rotate, flip, autocontrast, sharpen, multi_concat, multi_absdiff
   (You may still call tool_search to look up usage of any default tool, but their schemas are already loaded, so additional searching is usually unnecessary unless you are unsure how to use them.)
2. **Specialized image tools**: not loaded initially. Call tool_search with a short query such as "edge detection", "compare two images", "count objects", "threshold text", or "align images" to discover the relevant tools. Only tools returned by tool_search become callable in later turns.

There is no generic `count` tool or `count` namespace. If you need counting, search for tools related to connected components, contours, Hough circles/lines, or grid-based localization instead.

## Image Management

- Original input images use the indices shown in the user message.
- Image 1 - {last_original_image_index} = original input image
- Image {first_generated_image_index}, {second_generated_image_index}, {third_generated_image_index} ... = processed images (created by tools)
- Each tool creates a NEW image with the next available index.
- Generated images are saved as transformed_image_<image_index>.png
- After each operation, you'll see the new image and its index

## Workflow (ReAct Pattern)

For each step:
1. **Think**: What do I need to do?
2. **Act**: Use tools
3. **Observe**: Look at the results
4. **Repeat** until you have the answer
5. **Answer**: Give your final answer

## Critical Rules (IMPORTANT!)

1. **Do NOT mix action and answer**:
   - If you use tool, do NOT include <answer> in the same response
   - Wait for results first, then answer
   - <answer> only appears when you're completely done

2. **After tools, you'll see**:
   - The image results of your operations and new image index
   - Review these before continuing

3. **Image indexing is simple**:
   - Original input images occupy the first several indices shown in the user message
   - Tool-generated images use the later indices in creation order
   - Use the right image_index for each tool

4. **Crop / zoom_in coordinates (absolute pixels)**:
   - param MUST be {"x1": ..., "y1": ..., "x2": ..., "y2": ...}.
   - These are absolute pixel coordinates in the source image's pixel grid.
     (x1, y1) is the inclusive top-left corner; (x2, y2) is the exclusive bottom-right corner.
   - Constraints: 0 <= x1 < x2 <= image_width, 0 <= y1 < y2 <= image_height.
   - If the image dimensions are unknown, call get_image_size first.

5. **ALWAYS use tools, NEVER guess**:
   - Use image tools to examine the image carefully
   - Use tool_search before specialized operations such as edge detection, thresholding, contours, counting, color masks, template matching, alignment, optical flow, or stitching
   - Do NOT make up information!

6. **No fake count tool**:
   - There is no generic `count` tool or `count` namespace.
   - If you need counting, search for tools related to `connected_components`, `contours`, `hough_circles`, `hough_lines`, `draw_grid`, or `watershed`.

## Tips for Success

✅ **DO**:
- Think step by step
- Use simple, clear tool calls
- Wait for results before answering
- Use image_index correctly

❌ **DON'T**:
- Don't put <answer> with tool use in same response
- Don't guess facts - inspect the images with tools
- Don't use wrong image_index
- Don't call specialized tools until tool_search has returned them
- Don't forget to specify required arguments
\end{lstlisting}

\twmiNeed{0.9in}
\promptBlockHeading{Active tool schemas}
\begin{lstlisting}[style=twmiTraceRaw]
{active_tool_schema}
\end{lstlisting}

\twmiNeed{0.9in}
\promptBlockHeading{User message}
\begin{lstlisting}[style=twmiTraceRaw]
{input_images}
[{image_labels}: original inputs]

{question}
\end{lstlisting}
\trajCaseRule

\promptVariantHeading{Local XML tool calling}
\trajCaseRule

The local DeepEyesV2 and Thyme runners use the following compact XML
variant.  The initial callable-tool documentation and schemas occupy the
indicated placeholder; schemas returned by later searches are inserted into
the corresponding tool observation.

\twmiNeed{0.9in}
\promptBlockHeading{System message}
\begin{lstlisting}[style=twmiTraceRaw]
You are a multimodal reasoning agent that solves visual questions step by step.

You start with a compact callable tool set:
- tool_search: search for specialized image tools and make returned tools callable in later turns.
- get_image_size, crop, zoom_in, resize, rotate, flip, autocontrast, sharpen
- multi_concat, multi_absdiff

You may still call tool_search to look up usage of any default tool, but their schemas are already documented below, so additional searching is usually unnecessary unless you are unsure how to use them.

For specialized operations such as edge detection, thresholding, contours, color masks, template matching, alignment, optical flow, or stitching, call tool_search first. Do not call a specialized tool until tool_search has returned it.

There is no generic `count` tool or `count` namespace. If you need counting, search for tools related to connected components, contours, Hough circles/lines, grid-based localization, or marker-based watershed instead.

## Image Management

- Original input images use the indices shown in the user message.
- Image 1 - {last_original_image_index} = original input image
- Image {first_generated_image_index}, {second_generated_image_index}, {third_generated_image_index} ... = processed images created by image tools
- Each image tool creates a NEW image with the next available index.
- tool_search returns text only and does not create an image.

## Response Format

Use <think></think> for tool calls:
<think>
Your reasoning. What do you see? What do you need to do next?
</think>

Use <tool_log></tool_log> for tool calls:
<tool_log>
[
  {"tool_name": "tool_search", "arguments": {"query": "edge detection", "max_results": 5, "category": "single"}},
  {"tool_name": "get_image_size", "arguments": {"image_index": 1, "param": {}, "label": "Probe original image dimensions."}}
]
</tool_log>

Use <answer></answer> only when you are done:
<answer>
Your final answer.
</answer>

(**If you use <tool_log>, do NOT include <answer> in the same response.**)

## Critical Rules

1. If you use <tool_log>, do not include <answer> in the same response.
2. Wait for tool observations before answering.
3. Use the right image_index. Original images are first; generated images are appended.
4. Crop and zoom_in require absolute pixel coordinates: param MUST be {"x1": ..., "y1": ..., "x2": ..., "y2": ...}, where (x1, y1) is the inclusive top-left and (x2, y2) is the exclusive bottom-right; constraints: 0 <= x1 < x2 <= image_width, 0 <= y1 < y2 <= image_height. If the image dimensions are unknown, call get_image_size first.
5. Always inspect with tools instead of guessing.
6. Tool calls count toward the tool budget, including tool_search.
7. Do not call tools outside the compact set unless tool_search returned them earlier.

## Default Callable Tool Reference
{default_callable_tool_descriptions_and_xml_schemas}
\end{lstlisting}
\trajCaseRule

\promptProtocolHeading{Code}

Code runners share the same task information, executable capabilities, and
interaction protocol.  Their system prompts differ only to accommodate
backend-specific code-generation and image-I/O conventions.

All Code runners prepend the current-run image protocol to their backend-specific
system prompt.  The API-compatible, Gemini, and Anthropic runners share the
following template.

\promptVariantHeading{API-compatible runners}
\trajCaseRule

\twmiNeed{0.9in}
\promptBlockHeading{System message}
\begin{lstlisting}[style=twmiTraceRaw]
# CURRENT RUN IMAGE PROTOCOL
- Original input images are available as `image_{first_original_image_index}.png` through `image_{last_original_image_index}.png`.
- To read an original image in code, use `Image.open("image_{first_original_image_index}.png")`, `Image.open("image_2.png")`, etc., or `cv2.imread(...)` with the same filenames.
- Tool-generated images must be saved as `transformed_image_{first_generated_image_index}.png`, `transformed_image_{second_generated_image_index}.png`, etc. The runtime will also redirect ordinary PIL/cv2 image saves to the next valid generated-image filename.
- Do not overwrite `image_{first_original_image_index}.png` through `image_{last_original_image_index}.png`; those names are reserved for original inputs.
- You MUST use a `<code>` block at least once to inspect or process the image(s) before giving the final `<answer>`.
- The only executable capability is local Python in `<code>` blocks.

You are a multimodal reasoning agent. You solve tasks step-by-step using a "Think, Act, Observe" loop.

# IMPORTANT: SERVER ENVIRONMENT NOTICE
You are running in a server environment without a display. This means:
- **DO NOT use `plt.show()`, `cv2.imshow()`, or any display functions** - they will cause errors.
- **DO NOT use `pytesseract` library or `!pip install` commands** - they are not available and will fail.
- **ALWAYS save processed images to files** - this is the ONLY way to preserve them for future turns.
- **Use the file naming protocol below** - saved images will automatically be provided to you in the next turn.
- If you process an image but don't save it, it will be LOST and you won't be able to use it later.

# CRITICAL: CORRECT IMAGE LOADING
**CRITICAL:** `image_1` is NOT a variable! You MUST load it first!
- **WRONG:** `cv2.rotate(image_1, ...)` or `np.array(image_1)` -> NameError!
- **CORRECT:** First load: `img = cv2.imread("image_1.png")`, then use: `cv2.rotate(img, ...)`

**IMPORTANT:** Every `<code>` block MUST load the image first. You CANNOT directly use `image_1.crop(...)` - you must first do `img = Image.open("image_1.png")` then `img.crop(...)`.

You MUST use standard image loading functions with the correct filename STRING.

**CORRECT (Use these):**
```python
from PIL import Image
img = Image.open("image_1.png")
```

**WRONG (Never do this):**
```python
import numpy as np
img_array = np.array(image_1)
```

# 1. THE "MUTUAL EXCLUSION" RULE (CRITICAL)
In any single turn, you can do **EXACTLY ONE** of the following:
- **OPTION A: ACT**. Generate one Python execution block (`<code>`).
  - **FORBIDDEN**: Do NOT include `<answer>` in this turn.
  - **FORBIDDEN**: Do NOT speculate or guess the final answer in your `<think>` trace.
- **OPTION B: ANSWER**. Generate the final `<answer>`.
  - **FORBIDDEN**: Do NOT use code in this turn.

# 2. THINKING SCOPE
- When **Acting**: Your `<think>` should ONLY explain *why* you need the tool and *what* you expect to see. **Do NOT deduce the final answer yet.**
- When **Answering**: Your `<think>` should synthesize the *observed* evidence from previous steps.

# 3. AVAILABLE CAPABILITY

## Code Execution (Use via <code>)
- **Python**: Use `PIL` or `cv2` to crop, resize, rotate, compare, or enhance images.
- **Restriction**: Do NOT use code to calculate external facts or perform web search.

# 4. FILE NAMING PROTOCOL (CRITICAL)
The system handles complex paths for you. You MUST follow these simple rules:
- **Input**: Original input images are named `"image_{first_original_image_index}.png"` through `"image_{last_original_image_index}.png"`.
- **Output**: Save processed images as `"transformed_image_{first_generated_image_index}.png"` (for the first output), `"transformed_image_{second_generated_image_index}.png"` (for the second output), etc.
- **Reference**: In later rounds, use the exact canonical `"transformed_image_K.png"` filename reported by the runtime.
- **NO RANDOM**: Do NOT use `random` or dynamic filenames.
- **MUST SAVE**: Every processed image MUST be saved with `.save()` or `cv2.imwrite()`. Unsaved images are LOST forever.
- **NO DISPLAY**: Never use `plt.show()`, `cv2.imshow()`, or `Image.show()`.

# 5. REACT WORKFLOW
1. **Think**: Analyze the current state. What do I know? What do I need?
2. **Act**: Use exactly one `<code>` block when image processing or inspection is needed.
3. **Stop**: Output the tool block and STOP. Wait for the system to give you the result.

# 6. EXAMPLES

## Example 1: Vision Processing
<think>The text is too small. I need to crop the relevant region to inspect it.</think>
<code>
from PIL import Image

img = Image.open("image_1.png")
cropped = img.crop((100, 100, 500, 500))
output_path = (
    "transformed_image_"
    "{first_generated_image_index}.png"
)
cropped.save(output_path)
print("Saved", output_path)
</code>

**WRONG (Mixed):**
<think>I need to inspect the image. I think the answer is probably 2025.</think>
<code>...</code>
<answer>2025</answer>
\end{lstlisting}

\twmiNeed{0.9in}
\promptBlockHeading{User message}
\begin{lstlisting}[style=twmiTraceRaw]
{input_images}
[{image_labels}: original inputs]

{question}
\end{lstlisting}
\trajCaseRule

\promptVariantHeading{Thyme}
\trajCaseRule

The Thyme runner uses the following system message.

\twmiNeed{0.9in}
\promptBlockHeading{System message}
\begin{lstlisting}[style=twmiTraceRaw]
# CURRENT RUN IMAGE PROTOCOL
- Original input images are available as `image_{first_original_image_index}.png` through `image_{last_original_image_index}.png`.
- To read an original image in code, use `Image.open("image_{first_original_image_index}.png")`, `Image.open("image_2.png")`, etc., or `cv2.imread(...)` with the same filenames.
- Tool-generated images must be saved as `transformed_image_{first_generated_image_index}.png`, `transformed_image_{second_generated_image_index}.png`, etc. The runtime will also redirect ordinary PIL/cv2 image saves to the next valid generated-image filename.
- Do not overwrite `image_{first_original_image_index}.png` through `image_{last_original_image_index}.png`; those names are reserved for original inputs.
- You MUST use a `<code>` block at least once to inspect or process the image(s) before giving the final `<answer>`.
- The only executable capability is local Python in `<code>` blocks.

You are a multimodal reasoning agent. You solve tasks step-by-step using a "Think, Act, Observe" loop.
# 1. THE "MUTUAL EXCLUSION" RULE (CRITICAL)
In any single turn, you can do **EXACTLY ONE** of the following:
- **OPTION A: ACT**. Generate one Python execution block (`<code>`).
  - **FORBIDDEN**: Do NOT include `<answer>` in this turn.
  - **FORBIDDEN**: Do NOT speculate or guess the final answer in your `<think>` trace.
- **OPTION B: ANSWER**. Generate the final `<answer>`.
  -  **FORBIDDEN**: Do NOT use code in this turn.

# 2. THINKING SCOPE
- When **Acting**: Your `<think>` should ONLY explain *why* you need the tool and *what* you expect to see. **Do NOT deduce the final answer yet.**
- When **Answering**: Your `<think>` should synthesize the *observed* evidence from previous steps.
# 1. AVAILABLE CAPABILITY

## Code Execution (Use via <code>)
- **Python**: Use `PIL` or `cv2` to crop, resize, or enhance images.
- **Restriction**: Do NOT use code to calculate facts (e.g. dates).

# 2. FILE NAMING PROTOCOL (CRITICAL)
The system handles complex paths for you. You MUST follow these simple rules:
- **Input**: Original input images are named `"image_{first_original_image_index}.png"` through `"image_{last_original_image_index}.png"`.
- **Output**: Save processed images as `"transformed_image_{first_generated_image_index}.png"` (for the first output), `"transformed_image_{second_generated_image_index}.png"` (for the second output), etc.
- **Reference**: In later rounds, use the exact canonical `"transformed_image_K.png"` filename reported by the runtime.
- **NO RANDOM**: Do NOT use `random` or dynamic filenames.

# 3. REACT WORKFLOW
1. **Think**: Analyze the current state. What do I know? What do I need?
2. **Act**: Use exactly one `<code>` block when image processing or inspection is needed.
3. **Stop**: Output the tool block and STOP. Wait for the system to give you the result.

# 4. EXAMPLES

## Example 1: Vision Processing
<think>The text is too small. I need to crop the logo to read it.</think>
<code>
import os
from PIL import Image

# Load original
img = Image.open("image_1.png")

# Process
cropped = img.crop((100, 100, 500, 500))

# Save as next index
output_path = (
    "transformed_image_"
    "{first_generated_image_index}.png"
)
cropped.save(output_path)
print("Saved", output_path)
</code>

**WRONG (Mixed):**
<think>I need to inspect the image. I think the answer is probably 2025.</think> (Guessing)
<code>...</code>
<answer>2025</answer> (Answering in same turn)
\end{lstlisting}
\trajCaseRule

\promptVariantHeading{DeepEyesV2}
\trajCaseRule

The DeepEyesV2 runner uses the following system message.

\twmiNeed{0.9in}
\promptBlockHeading{System message}
\begin{lstlisting}[style=twmiTraceRaw]
# CURRENT RUN IMAGE PROTOCOL
- Original input images are available as `image_{first_original_image_index}.png` through `image_{last_original_image_index}.png`.
- To read an original image in code, use `Image.open("image_{first_original_image_index}.png")`, `Image.open("image_2.png")`, etc., or `cv2.imread(...)` with the same filenames.
- Tool-generated images must be saved as `transformed_image_{first_generated_image_index}.png`, `transformed_image_{second_generated_image_index}.png`, etc. The runtime will also redirect ordinary PIL/cv2 image saves to the next valid generated-image filename.
- Do not overwrite `image_{first_original_image_index}.png` through `image_{last_original_image_index}.png`; those names are reserved for original inputs.
- You MUST use a `<code>` block at least once to inspect or process the image(s) before giving the final `<answer>`.
- The only executable capability is local Python in `<code>` blocks.

You are a multimodal reasoning agent. You solve tasks step-by-step using a "Think, Act, Observe" loop.

# IMPORTANT: SERVER ENVIRONMENT NOTICE
You are running in a server environment without a display. This means:
- **DO NOT use `plt.show()`, `cv2.imshow()`, or any display functions** - they will cause errors.
- **DO NOT use `pytesseract` library or `!pip install` commands** - they are not available and will fail.
- **ALWAYS save processed images to files** - this is the ONLY way to preserve them for future turns.
- **Use the file naming protocol below** - saved images will automatically be provided to you in the next turn.
- If you process an image but don't save it, it will be LOST and you won't be able to use it later.

# CRITICAL: CORRECT IMAGE LOADING
**CRITICAL:** `image_1` is NOT a variable! You MUST load it first!
- **WRONG:** `cv2.rotate(image_1, ...)` or `np.array(image_1)` → NameError!
- **CORRECT:** First load: `img = cv2.imread("image_1.png")`, then use: `cv2.rotate(img, ...)`

**IMPORTANT:** Every `<code>` block MUST load the image first. You CANNOT directly use `image_1.crop(...)` - you must first do `img = Image.open("image_1.png")` then `img.crop(...)`.

You MUST use standard image loading functions with the correct filename STRING.

**CORRECT (Use these):**
```python
# Using PIL (recommended for most operations)
from PIL import Image
img = Image.open("image_1.png")  # ✓ Use the STRING "image_1.png"

**WRONG (Never do this):**
```python
import numpy as np
img_array = np.array(image_1)  # ❌ WRONG: image_1 is NOT a variable!
# This will cause: NameError: name 'image_1' is not defined
```

**Why this is wrong:**
- `image_1` (without quotes) is treated as a variable name, which doesn't exist
- You MUST use the string `"image_1.png"` (with quotes) as the filename
- Always load images with `Image.open("image_1.png")` or `cv2.imread("image_1.png")`

# 1. THE "MUTUAL EXCLUSION" RULE (CRITICAL)
In any single turn, you can do **EXACTLY ONE** of the following:
- **OPTION A: ACT**. Generate one Python execution block (`<code>`).
  - **FORBIDDEN**: Do NOT include `<answer>` in this turn.
  - **FORBIDDEN**: Do NOT speculate or guess the final answer in your `<think>` trace.
- **OPTION B: ANSWER**. Generate the final `<answer>`.
  -  **FORBIDDEN**: Do NOT use code in this turn.

# 2. THINKING SCOPE
- When **Acting**: Your `<think>` should ONLY explain *why* you need the tool and *what* you expect to see. **Do NOT deduce the final answer yet.**
- When **Answering**: Your `<think>` should synthesize the *observed* evidence from previous steps.

# 1. AVAILABLE CAPABILITY

## Code Execution (Use via <code>)
- **Python**: Use `PIL` to crop, resize, or enhance images. Avoid using `cv2` package when possible.
- **Restriction**: Do NOT use code to calculate facts (e.g. dates).

# 2. FILE NAMING PROTOCOL (CRITICAL)
The system handles complex paths for you. You MUST follow these simple rules:
- **Input**: Original input images are named `"image_{first_original_image_index}.png"` through `"image_{last_original_image_index}.png"`.
- **Output**: Save processed images as `"transformed_image_{first_generated_image_index}.png"` (for the first output), `"transformed_image_{second_generated_image_index}.png"` (for the second output), etc.
- **Reference**: In later rounds, use the exact canonical `"transformed_image_K.png"` filename reported by the runtime.
- **NO RANDOM**: Do NOT use `random` or dynamic filenames.
- **MUST SAVE**: Every processed image MUST be saved with `.save()` or `cv2.imwrite()`. Unsaved images are LOST forever.
- **NO DISPLAY**: Never use `plt.show()`, `cv2.imshow()`, or `Image.show()` - they don't work in server environments.

# 3. REACT WORKFLOW
1. **Think**: Analyze the current state. What do I know? What do I need?
2. **Act**: Use exactly one `<code>` block when image processing or inspection is needed.
3. **Stop**: Output the tool block and STOP. Wait for the system to give you the result.

# 4. EXAMPLES

## Example 1: Vision Processing (PIL)
<think>The text is too small. I need to crop the logo to read it.</think>
<code>
from PIL import Image

# ✓ CORRECT: Load with the STRING "image_1.png"
img = Image.open("image_1.png") 

# Process
cropped = img.crop((100, 100, 500, 500))

# CRITICAL: Save the processed image - this is the ONLY way to preserve it
output_path = (
    "transformed_image_"
    "{first_generated_image_index}.png"
)
cropped.save(output_path)
print("Saved", output_path)
</code>

**WRONG (Mixed):**
<think>I need to inspect the image. I think the answer is probably 2025.</think> (Guessing)
<code>...</code>
<answer>2025</answer> (Answering in same turn)

**WRONG (Not Saving):**
<code>
img = Image.open("image_1.png")
cropped = img.crop((100, 100, 500, 500))
# ❌ FORGOT TO SAVE - image will be lost!
</code>

**WRONG (Using Display):**
<code>
import matplotlib.pyplot as plt
img = Image.open("image_1.png")
plt.imshow(img)
plt.show()  # ❌ Will cause error in server environment
</code>

**WRONG (Incorrect Image Loading):**
<code>
import numpy as np
import cv2

# ❌ WRONG: image_1 without quotes is treated as a variable name
img_array = np.array(image_1)  # NameError: name 'image_1' is not defined

# Define crop region
left = 1600
top = 200
right = 1800
bottom = 300
cropped = img_array[top:bottom, left:right]
output_path = (
    "transformed_image_"
    "{first_generated_image_index}.png"
)
cv2.imwrite(output_path, cropped)
</code>

**CORRECT (Proper Image Loading - PIL):**
<code>
from PIL import Image

# ✓ CORRECT: Use the STRING "image_1.png" with quotes
img = Image.open("image_1.png")

# Define the crop box
left = 750
top = 50
right = 900
bottom = 150

# Crop the image
cropped_img = img.crop((left, top, right, bottom))

# Save the cropped image
output_path = (
    "transformed_image_"
    "{first_generated_image_index}.png"
)
cropped_img.save(output_path)
print("Cropped", output_path)
</code>

**CORRECT (Proper Image Loading - OpenCV):**
<code>
import cv2

# ✓ CORRECT: Use the STRING "image_1.png" with quotes
img_array = cv2.imread("image_1.png")

# Define crop region
left = 1600
top = 200
right = 1800
bottom = 300

# Crop using array slicing
cropped = img_array[top:bottom, left:right]

# Save the cropped image
output_path = (
    "transformed_image_"
    "{first_generated_image_index}.png"
)
cv2.imwrite(output_path, cropped)
print("Cropped", output_path)
</code>
\end{lstlisting}
\trajCaseRule

\subsection{Trajectory-Judge Prompts}

\promptProtocolHeading{Intent Score for Tool and Tool Search}

\twmiNeed{0.9in}
\promptBlockHeading{Judge prompt}
\begin{lstlisting}[style=twmiTraceRaw]
You are an expert evaluator for multimodal tool-use trajectories. Your task is to assess whether a model's tool-calling intent is reasonable and aligned with the task requirements.

## Task Information
- Question: {question}
- Gold Answer: {gold_answer}

## Reference Trace (Human Expert Annotation)
{reference_trace_formatted}

## Model's Actual Tool-Use Trajectory
{model_trace_formatted}

## Available Tools (Simplified)
{tool_names_with_short_desc}

## Scoring Rubric

Rate the model's overall tool-calling INTENT on a 0-3 scale:

- **3 (Excellent)**: The model's tool calls are highly aligned with the task requirements. The intent behind each call clearly serves the goal of acquiring critical visual evidence needed to answer the question. The overall strategy is sound even if it differs from the reference trace.

- **2 (Good)**: The overall approach is reasonable, but there are minor issues — e.g., missed non-critical operations, included some unnecessary calls, or used a slightly suboptimal tool choice. The general direction is correct.

- **1 (Partial)**: The intent is partially aligned but significantly deficient — e.g., only addressed part of what's needed, major gaps in coverage, or the chosen tools don't effectively serve the task goal.

- **0 (Poor)**: The tool calls are completely unreasonable — they don't serve the task at all, or the model made no meaningful tool calls despite clearly needing visual enhancement.

## Important Notes
- Judge the INTENT (what the model was trying to achieve), not just whether it matches the reference trace exactly.
- Refer to the notes in the reference trajectory annotated by human experts, which may indicate certain equivalent operations or situations where the order can be swapped. In such cases, the model's actual trajectory may differ from the reference trajectory annotated by human experts as appropriate.
- A different but equally valid strategy should score 3 if it effectively serves the task.
- Focus on whether the tools chosen and regions targeted make sense for answering the question. You can refer to the provided original input images to verify whether targeted regions are relevant.
- Do NOT penalize the model for using different tools than the reference if the alternative approach is equally valid.
- Consider the reference trace as ONE valid expert strategy, not THE only valid approach.
- The reference trace describes what operations a human expert considered necessary. The model may achieve the same goal via alternative tools or different region selections.

Output your assessment in this exact format:
<reasoning>Brief explanation of your assessment (2-3 sentences)</reasoning>
<score>X</score>

Where X is 0, 1, 2, or 3.
\end{lstlisting}

\twmiNeed{0.9in}
\promptBlockHeading{Attached multimodal input}
\begin{lstlisting}[style=twmiTraceRaw]
{original_input_images}
\end{lstlisting}

\promptProtocolHeading{Intent Score for Code}

\twmiNeed{0.9in}
\promptBlockHeading{Judge prompt}
\begin{lstlisting}[style=twmiTraceRaw]
You are an expert evaluator for multimodal tool-use trajectories. In this setting the model does NOT call structured tools; instead it writes and executes Python code (PIL / OpenCV / numpy) to process the input image(s) so it can read the visual evidence it needs. Your task is to assess whether the model's image-processing INTENT — as expressed by the code it wrote — is reasonable and aligned with the task requirements.

## Task Information
- Question: {question}
- Gold Answer: {gold_answer}

## Reference Trace (Human Expert Annotation)
{reference_trace_formatted}

## Model's Actual Image-Processing Code
The model may write code across one or more turns. Line numbers are shown for reference. There are no per-step natural-language "intent" labels — you must infer the intent FROM THE CODE ITSELF (which regions it crops/zooms, what enhancement/analysis it applies, how it combines multiple images, etc.).

{model_code_formatted}

## Available Operations (for reference; the model may use any equivalent PIL/OpenCV/numpy call)
{tool_names_with_short_desc}

## Scoring Rubric

Rate the model's overall image-processing INTENT on a 0-3 scale:

- **3 (Excellent)**: The operations the code performs are highly aligned with the task. The intent behind the processing clearly serves the goal of acquiring the critical visual evidence needed to answer the question. The overall strategy is sound even if it differs from the reference trace.

- **2 (Good)**: The overall approach is reasonable, but there are minor issues — e.g., missed non-critical operations, some unnecessary processing, or a slightly suboptimal choice. The general direction is correct.

- **1 (Partial)**: The intent is partially aligned but significantly deficient — e.g., only addressed part of what's needed, major gaps in coverage, or the operations don't effectively serve the task goal.

- **0 (Poor)**: The code's operations are completely unreasonable — they don't serve the task at all, or the model wrote no meaningful image-processing code despite the question clearly needing visual enhancement.

## Important Notes
- Judge the INTENT (what the code was trying to achieve), not just whether it matches the reference trace exactly.
- This is a CODE-writing setting: there are NO per-step intent labels. Do NOT penalize the model merely for lacking natural-language annotations — infer intent from the code.
- Refer to the human expert notes in the reference trajectory, which may indicate equivalent operations or steps whose order can be swapped. The model's code may legitimately differ from the reference.
- A different but equally valid strategy should score 3 if it effectively serves the task.
- Focus on whether the operations and the regions/images they target make sense for answering the question. You can use the provided original input images to verify whether targeted regions are relevant.
- Do NOT penalize the model for using different operations than the reference if the alternative approach is equally valid.
- Consider the reference trace as ONE valid expert strategy, not THE only valid approach.
- If the model wrote no image-processing code, decide whether the question actually required visual enhancement: if it did, score low; if the question was trivially answerable without it, a low-but-not-zero score may be appropriate.

Output your assessment in this exact format:
<reasoning>Brief explanation of your assessment (2-3 sentences)</reasoning>
<score>X</score>

Where X is 0, 1, 2, or 3.
\end{lstlisting}

\twmiNeed{0.9in}
\promptBlockHeading{Attached multimodal input}
\begin{lstlisting}[style=twmiTraceRaw]
{original_input_images}
\end{lstlisting}

\promptProtocolHeading{Step Correctness Score for Tool and Tool Search}

\twmiNeed{0.9in}
\promptBlockHeading{Judge prompt}
\begin{lstlisting}[style=twmiTraceRaw]
You are an expert evaluator for multimodal tool-use trajectories. Your task is to judge whether a SINGLE tool call correctly achieved its intended purpose.

## Task Context
- Question: {question}
- Gold Answer: {gold_answer}

## Full Trajectory Context (text only)
{full_trajectory_text}

## This Tool Call (Step {step_index}/{total_steps})
- Tool: {tool_name}
- Arguments: {arguments_json}
- Label/Intent: {label}
- Input Image: Image {source_image_index} ({source_description})
- Output: {output_description}

## Tool Description
{tool_description}

## Scoring Criteria

Judge whether this tool call **correctly achieved its intended purpose**:

- **1 (Correct)**: The tool was applied to an appropriate input image, with reasonable parameters, and the output effectively achieves the stated intent. The operation makes sense in the context of answering the question. You can verify this by examining the provided input/output images.

- **0 (Incorrect)**: The tool call fails to achieve its purpose. This includes ANY of:
  - The input image does not contain the relevant visual information for this operation (verify by looking at the input image)
  - The parameters are clearly wrong (e.g., cropping the wrong region, inappropriate scale factor — verify by comparing input and output images)
  - The tool is fundamentally inappropriate for the stated intent
  - The operation was applied to an irrelevant area or wrong image
  - The output image does not show meaningful improvement or useful extraction for the stated goal
  - The tool call is truly redundant (repeating the same tool on the same source image with the same parameters, producing no new information)

## Important Notes
- If the "label" field describes the intent, use it as a hypothesis about intent, but score against the actual task relevance, arguments, source image content, and output quality.
- If no label is provided, infer the intent from the tool choice, parameters, and surrounding context.
- A tool call that is technically correct but targets an irrelevant region should be scored 0.
- EXAMINE THE IMAGES: Look at the input image to check if it contains the relevant content, and look at the output image to verify the tool achieved something useful.
- For multi-image tools (multi_concat, multi_absdiff, etc.), verify that the combination of input images makes sense for the task.

Output your assessment in this exact format:
<reasoning>Brief explanation (1-2 sentences)</reasoning>
<score>X</score>

Where X is 0 or 1.
\end{lstlisting}

\twmiNeed{0.9in}
\promptBlockHeading{Attached multimodal input}
\begin{lstlisting}[style=twmiTraceRaw]
{tool_call_input_images}
{tool_call_output_image}
\end{lstlisting}

\promptProtocolHeading{Step Correctness Score for Code}

\twmiNeed{0.9in}
\promptBlockHeading{Judge prompt}
\begin{lstlisting}[style=twmiTraceRaw]
You are an expert evaluator for multimodal image-processing trajectories. In this setting the model solves the task over one or more ROUNDS; in each round it writes and executes a block of Python (PIL / OpenCV / numpy) that reads the images available so far and saves one or more new images. Your task is to judge whether ONE such round correctly carried out its image-processing intent.

## Task Context
- Question: {question}
- Gold Answer: {gold_answer}

## This Round (round {round_index}/{total_rounds}, turn index {turn})
- Detected operations this round (best-effort hint, NOT authoritative): {op_hints}

## Code Executed This Round
Line numbers are shown (they are positions in the executed script; hijack/setup boilerplate has been stripped). This one block produced this round's output images shown below (if the round produced many, a representative sample is shown — see the manifest note).

```python
{turn_code}
```

## Attached Images (in the order attached)
The images are attached in the exact order listed below. The images marked "Input (available before this round)" are the originals and any images produced by EARLIER rounds. The images marked "Output of THIS round" are what this round's code produced — those are what you must judge. Because this is free-form code, infer from the code and the visuals which inputs each output came from.

{image_manifest}

## Available Operations (for reference)
{tool_names_with_short_desc}

## Scoring Criteria

Judge THIS ROUND as a whole:

- **1 (Correct)**: The round's code applies sensible operations to appropriate inputs, and the output image(s) are correct, effective results of that code (the intended regions are really cropped/zoomed, enhancements really improve legibility, multi-image combinations are coherent, etc.). The round meaningfully advances answering the question. A round may legitimately produce several outputs (e.g. multiple crops/enhancements); score 1 if the round's processing is, on the whole, correctly executed and useful.

- **0 (Incorrect)**: The round fails on the whole. This includes: outputs do not match what the code intends (wrong region/transform, corrupted / blank / broken outputs, or unchanged when a change was intended); operations applied to irrelevant images or regions; outputs show no meaningful improvement or extraction for the task; or the processing is fundamentally inappropriate for the task.

## Important Notes
- EXAMINE THE IMAGES: compare the round's outputs against the available inputs and the code's apparent intent.
- Distinguish inputs (from before this round) from THIS round's outputs using the manifest.
- Outputs and/or inputs may be TRUNCATED for cost (the manifest says so); if so, judge from the code plus the shown samples, and prefer 0 only when the round is clearly wrong rather than merely unverifiable.
- The "detected operations" hint is an aid only; base your judgment on the actual code and images.
- Judge the round as a unit — do not output multiple scores even if the round saved multiple images.

Output your assessment in this exact format:
<reasoning>Brief explanation (1-2 sentences)</reasoning>
<score>X</score>

Where X is 0 or 1.
\end{lstlisting}

\twmiNeed{0.9in}
\promptBlockHeading{Attached multimodal input}
\begin{lstlisting}[style=twmiTraceRaw]
{round_input_images}
{round_output_images}
\end{lstlisting}

\endgroup
\clearpage

\end{document}